\ifx\XeTeXversion\undefined\pdfoutput=1\fi
\documentclass[10pt,onecolumn,notoc]{saim-paper}

\newcommand{\ProjectTitle}{LIMUNE: Likelihood-Integrated Multi-Scale Neighbour Embedding for Local and Global Structure}
\newcommand{\ProjectShortTitle}{LIMUNE: Likelihood-Integrated Multi-Scale Neighbour Embedding}
\newcommand{\ProjectSubtitle}{Objective, analysis, algorithm and empirical evaluation}
\newcommand{\ProjectSeriesLabel}{PREPRINT \textbullet\ OPEN-SOURCE RELEASE}
\newcommand{\ProjectDate}{28 December 2026}
\newcommand{\ProjectVersion}{v1.2.0}
\newcommand{\ProjectKeywords}{dimensionality reduction, neighbour embedding, t-SNE, multidimensional scaling, maximum likelihood, conformal inference, LIMUNE}

\makeatletter
\newcounter{AuthorCounter}
\newcounter{AffiliationCounter}

\newcommand{\ProjectMetaSep}{\enspace\textbullet\enspace}

\newcommand{\AuthorEntry}[2]{#1\ifnum\value{AffiliationCounter}>1\relax\textsuperscript{#2}\fi}
\newcommand{\AffiliationEntry}[2]{\ifnum\value{AffiliationCounter}>1\relax\textsuperscript{#1}\fi#2}

\newcommand{\AuthorListTypeset}{}
\newcommand{\AuthorListPlain}{}
\newcommand{\AuthorListPDF}{}
\newcommand{\AuthorListBib}{}
\newcommand{\AffiliationListTypeset}{}
\newcommand{\AffiliationListPlain}{}
\newcommand{\AffiliationListPDF}{}
\newcommand{\EmailListTypeset}{}
\newcommand{\EmailListPlain}{}
\newcommand{\EmailListPDF}{}
\newcommand{\AuthorEmailListTypeset}{}
\newcommand{\AuthorEmailListPlain}{}
\newcommand{\AuthorEmailListPDF}{}
\newcommand{\LeadAuthor}{}
\newcommand{\LeadAuthorEmail}{}
\newcommand{\CorrespondingAuthorName}{}
\newcommand{\CorrespondenceEmail}{}

\newcommand{\ResetPeople}{%
  \setcounter{AuthorCounter}{0}%
  \setcounter{AffiliationCounter}{0}%
  \gdef\AuthorListTypeset{}%
  \gdef\AuthorListPlain{}%
  \gdef\AuthorListPDF{}%
  \gdef\AuthorListBib{}%
  \gdef\AffiliationListTypeset{}%
  \gdef\AffiliationListPlain{}%
  \gdef\AffiliationListPDF{}%
  \gdef\EmailListTypeset{}%
  \gdef\EmailListPlain{}%
  \gdef\EmailListPDF{}%
  \gdef\AuthorEmailListTypeset{}%
  \gdef\AuthorEmailListPlain{}%
  \gdef\AuthorEmailListPDF{}%
  \gdef\LeadAuthor{}%
  \gdef\LeadAuthorEmail{}%
  \gdef\CorrespondingAuthorName{}%
  \gdef\CorrespondenceEmail{}%
}

\newcommand{\Affiliation}[2]{%
  \stepcounter{AffiliationCounter}%
  \expandafter\xdef\csname AffiliationMark@#1\endcsname{\arabic{AffiliationCounter}}%
  \expandafter\gdef\csname AffiliationText@#1\endcsname{#2}%
  \ifnum\value{AffiliationCounter}>1\relax
    \g@addto@macro\AffiliationListTypeset{\ProjectMetaSep}%
    \g@addto@macro\AffiliationListPlain{\ProjectMetaSep}%
    \g@addto@macro\AffiliationListPDF{; }%
  \fi
  \g@addto@macro\AffiliationListTypeset{\AffiliationEntry{\csname AffiliationMark@#1\endcsname}{#2}}%
  \g@addto@macro\AffiliationListPlain{#2}%
  \g@addto@macro\AffiliationListPDF{\csname AffiliationMark@#1\endcsname: #2}%
}

\ExplSyntaxOn
\cs_new_protected:Npn \saim_unknown_affiliation:n #1
  {
    \PackageError{saim-metadata}{Unknown affiliation key `#1'}
      {Declare it first with \string\Affiliation{#1}{Institution name}.}
  }
\cs_new:Npn \saim_affiliation_mark:n #1
  {
    \cs_if_exist_use:cF { AffiliationMark@\tl_trim_spaces:n {#1} }
      { \saim_unknown_affiliation:n {#1} }
  }
\int_new:N \l_saim_affiliation_mark_index_int
\cs_new:Npn \saim_affiliation_marks:n #1
  {
    \int_zero:N \l_saim_affiliation_mark_index_int
    \clist_map_inline:nn {#1}
      {
        \int_incr:N \l_saim_affiliation_mark_index_int
        \int_compare:nNnT {\l_saim_affiliation_mark_index_int} > {1} {,}%
        \saim_affiliation_mark:n {##1}
      }
  }
\NewDocumentCommand{\AffiliationMarks}{m}{\saim_affiliation_marks:n {#1}}
\ExplSyntaxOff

\newcommand{\Author}[3]{%
  \stepcounter{AuthorCounter}%
  \ifnum\value{AuthorCounter}=1\relax
    \gdef\LeadAuthor{#1}%
    \gdef\LeadAuthorEmail{#2}%
    \gdef\CorrespondingAuthorName{#1}%
    \gdef\CorrespondenceEmail{#2}%
  \else
    \g@addto@macro\AuthorListTypeset{\ProjectMetaSep}%
    \g@addto@macro\AuthorListPlain{\ProjectMetaSep}%
    \g@addto@macro\AuthorListPDF{; }%
    \g@addto@macro\AuthorListBib{\ and }%
  \fi
  \g@addto@macro\AuthorListTypeset{\AuthorEntry{#1}{\AffiliationMarks{#3}}}%
  \g@addto@macro\AuthorListPlain{#1}%
  \g@addto@macro\AuthorListPDF{#1}%
  \g@addto@macro\AuthorListBib{#1}%
  \if\relax\detokenize{#2}\relax\else
    \ifx\EmailListPlain\@empty\else
      \g@addto@macro\EmailListTypeset{\ProjectMetaSep}%
      \g@addto@macro\EmailListPlain{\ProjectMetaSep}%
      \g@addto@macro\EmailListPDF{; }%
      \g@addto@macro\AuthorEmailListTypeset{\ProjectMetaSep}%
      \g@addto@macro\AuthorEmailListPlain{\ProjectMetaSep}%
      \g@addto@macro\AuthorEmailListPDF{; }%
    \fi
    \g@addto@macro\EmailListTypeset{\href{mailto:#2}{\nolinkurl{#2}}}%
    \g@addto@macro\EmailListPlain{#2}%
    \g@addto@macro\EmailListPDF{#2}%
    \g@addto@macro\AuthorEmailListTypeset{#1\enspace\href{mailto:#2}{\texttt{<#2>}}}%
    \g@addto@macro\AuthorEmailListPlain{#1\enspace\textless#2\textgreater}%
    \g@addto@macro\AuthorEmailListPDF{#1 <#2>}%
  \fi
}

\makeatother

\newcommand{\ProjectAuthorsDisplay}{\texorpdfstring{\AuthorListTypeset}{\AuthorListPDF}}

\newcommand{\ProjectAuthorsPDF}{\AuthorListPDF}

\newcommand{\ProjectAffiliationsDisplay}{\texorpdfstring{\AffiliationListTypeset}{\AffiliationListPDF}}

\newcommand{\ProjectEmailsDisplay}{\texorpdfstring{\EmailListTypeset}{\EmailListPDF}}

\newcommand{\ProjectContactDisplay}{\ProjectEmailsDisplay}

\ResetPeople

\Affiliation{saim}{sAIm Labs}

\Author{Omid Shams Solari}{}{saim}

\newcommand{\DeclareProjectPaperPeople}{%
  \gdef\authorlist{\ProjectAuthorsDisplay}%
  \gdef\affiliationlist{\ProjectAffiliationsDisplay}%
}

\makeatletter
\newcommand{\ProjectMaybeAddEmailMetadata}{%
  \ifx\EmailListPlain\@empty\else
    \metadata[Emails]{\ProjectContactDisplay}%
  \fi
}
\makeatother

\graphicspath{{figures/}{shared/figures/}{shared/brand/logos/}}

\usepackage{amsmath,amsfonts,amssymb,mathtools}
\usepackage{amsthm}
\usepackage{needspace}
\usepackage{pdflscape}
\usepackage{algorithm}
\usepackage{algpseudocode}
\newcolumntype{Y}{>{\raggedright\arraybackslash}X}
\newcolumntype{Z}{>{\centering\arraybackslash}X}
\newcolumntype{C}[1]{>{\centering\arraybackslash}p{#1}}
\newcolumntype{L}[1]{>{\raggedright\arraybackslash}p{#1}}
\newcommand{\SAIMTableHead}[1]{{\rmfamily\bfseries\color{Ink}#1}}
\newcommand{\SAIMBest}[1]{{\bfseries\color{Positive}#1}}

\providecommand{\R}{\mathbb{R}}

\providecommand{\KL}{\operatorname{KL}}

\providecommand{\Var}{\operatorname{Var}}

\providecommand{\norm}[1]{\left\lVert #1 \right\rVert}
\providecommand{\abs}[1]{\left\lvert #1 \right\rvert}

\providecommand{\paren}[1]{\left( #1 \right)}

\providecommand{\ip}[2]{\left\langle #1, #2 \right\rangle}

\providecommand{\Lobj}{\mathcal{L}}
\providecommand{\lglob}{\ell_{\mathrm{glob}}}

\providecommand{\Ph}[1]{P^{(#1)}}
\providecommand{\Qnu}{Q_{\nu}}
\providecommand{\RNX}{R_{\mathrm{NX}}}
\providecommand{\QNX}{Q_{\mathrm{NX}}}
\providecommand{\AUClog}{\mathrm{AUC}_{\ln K}}
\providecommand{\Pair}{\mathcal{M}}
\providecommand{\Land}{\mathcal{A}}
\providecommand{\SSres}{\mathrm{SS}_{\mathrm{res}}}
\providecommand{\SStot}{\mathrm{SS}_{\mathrm{tot}}}

\providecommand{\Prob}{\mathbb{P}}
\providecommand{\Ind}{\mathbf{1}}
\providecommand{\yv}{\mathbf{y}}
\providecommand{\xv}{\mathbf{x}}

\tikzset{
  lim/base/.style={rounded corners=2pt,align=center,line width=0.7pt,
    font=\rmfamily\small,inner sep=4pt,execute at begin node={\hyphenpenalty=10000\relax}},
  lim/data/.style={lim/base,draw=RuleDark,fill=white,text width=24mm},
  lim/local/.style={lim/base,draw=Secondary,fill=SecondaryPale,text width=44mm},
  lim/global/.style={lim/base,draw=Warning,fill=WarningPale,text width=44mm},
  lim/core/.style={lim/base,draw=Primary,fill=white,line width=1.0pt,text width=34mm},
  lim/out/.style={lim/base,draw=Positive,fill=PositivePale,text width=30mm},
  lim/flow/.style={-{Stealth[length=2.2mm]},draw=Ink,line width=0.75pt},
  lim/dashflow/.style={-{Stealth[length=2.2mm]},draw=Muted,line width=0.7pt,dashed},
  lim/note/.style={font=\rmfamily\scriptsize,text=Muted,align=center},
}

\newtheorem{theorem}{Theorem}[section]
\newtheorem{proposition}[theorem]{Proposition}
\newtheorem{lemma}[theorem]{Lemma}

\theoremstyle{definition}
\newtheorem{definition}[theorem]{Definition}

\theoremstyle{remark}

\SAIMPaperTheoremStyle{theorem}
\SAIMPaperTheoremStyle{proposition}
\SAIMPaperTheoremStyle{lemma}
\SAIMPaperTheoremStyle{corollary}
\SAIMPaperTheoremStyle{definition}
\SAIMPaperTheoremStyle{assumption}

\paperlabel{\ProjectSeriesLabel}
\title{\ProjectTitle}
\shorttitle{\ProjectShortTitle}
\paperversion{\ProjectVersion}
\DeclareProjectPaperPeople
\ProjectMaybeAddEmailMetadata
\metadata[Updated]{\ProjectDate}
\metadata[Version]{\ProjectVersion}
\metadata[Code]{\href{https://github.com/osolari/LIMUNE}{github.com/osolari/LIMUNE}}
\metadata[Docs]{\href{https://osolari.github.io/LIMUNE/}{osolari.github.io/LIMUNE}}
\metadata[Package]{\href{https://pypi.org/project/limune/}{pypi.org/project/limune}}
\metadata[Archive]{\href{https://doi.org/10.5281/zenodo.25730245}{DOI 10.5281/zenodo.25730245}}
\hypersetup{
  pdftitle={\ProjectTitle},
  pdfauthor={\ProjectAuthorsPDF},
  pdfsubject={\ProjectSubtitle},
  pdfkeywords={\ProjectKeywords}
}
\abstract{%
Two-dimensional embeddings of high-dimensional data traditionally prioritise either local
neighbourhood preservation, as in t-SNE and UMAP, or macro-scale metric fidelity, as in
multidimensional scaling and Isomap. Recent hybrid methods, including DREAMS, AnchorMap and
MERIDIAN, combine a t-SNE core with global regularisers or multi-phase correlation schedules,
leaving the local-versus-global trade-off implicit rather than governed by a single stationary
objective. We introduce LIMUNE, which minimises a unified objective coupling two per-pair
log-likelihood terms through one scalar trade-off parameter $\lambda$: (i)~the Kullback--Leibler
divergence from an adaptive multi-scale neighbour distribution to a Student-$t$ kernel on the
embedding, eliminating single-perplexity tuning, and (ii)~a monotone rank-copula distance loss over
a symmetric $K_{\mathrm{glob}}$-regular random pair graph (with profile-Gaussian and log-normal
measurement models as special cases), resolving the $N/L$ vertex-degree imbalance and radial hub
drift of bipartite landmark graphs while maintaining $O(N)$ complexity. Target distances may be
ambient, graph-geodesic or commute-time diffusion, selected automatically via an intrinsic
Gauss-developability screen or held-out local fit. We derive the exact gradient,
scale-identifiability direction and second-order curvature, pair a parameter-free $C^1$
attraction--repulsion homotopy with a Jacobi preconditioner that leaves every stationary point
unchanged, and provide damped-Newton conditional MAP placement alongside inductive split-conformal
and class-stratified Mondrian novelty $p$-values. Evaluated against 15 baselines (five seeds each)
across a 71-dataset development suite and a pre-registered, strictly disjoint 32-dataset held-out
suite, LIMUNE ranks first of 16 methods on all-scale $\RNX$ AUC on both suites and on all-pairs
global Spearman across the 103-dataset benchmark (first on development; ahead of AnchorMap and
MERIDIAN 0.7 on held-out), improves its overall rank from development to unseen held-out data, and
trades a small margin of short-range fixed-$K=10$ recall against pipelines employing post-hoc local
chart refinement. Across six biological, text and image atlases, split-conformal testing controls the
realised false discovery proportion at or below $0.049$ at nominal $q=0.10$ (compared with $0.11$
to $0.56$ for uncalibrated support heuristics), while conditional MAP placement lowers out-of-sample
refit displacement by $19.4\%$ and raises multi-seed layout stability ($R^2=0.932$). Fused Triton CUDA kernels scale full-$N$
optimisation and optional density-tempered $200{,}000$-point subsample streaming to $10^7$ points
on a single 24\,GB GPU ($138$ to $155$\,s inside $9.5$\,GB VRAM) while preserving macro-scale
distance fidelity across two orders of magnitude. The MIT-licensed Python package (\texttt{pip
install limune}), source code, interactive documentation and benchmarks, and Zenodo archive are
available at \url{https://github.com/osolari/LIMUNE}, \url{https://osolari.github.io/LIMUNE/} and
\url{https://doi.org/10.5281/zenodo.25730245}.}

\begin{document}
\maketitle
\newgeometry{top=16mm,bottom=16mm,left=15mm,right=15mm}
\begin{landscape}
\thispagestyle{plain}
\noindent\begin{minipage}{\linewidth}
  \centering
  \includegraphics[width=\linewidth]{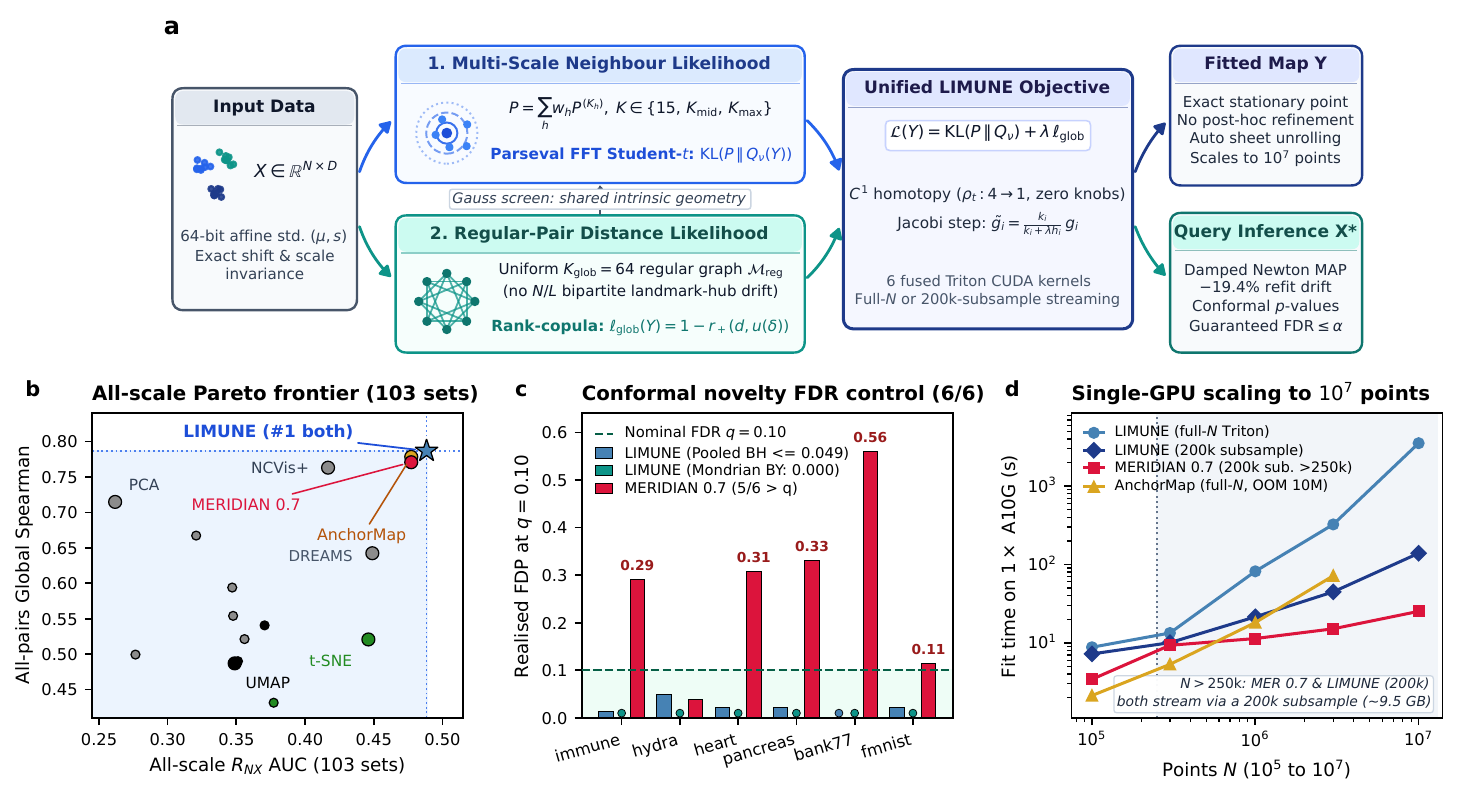}\par
  \vspace{3pt}
  \captionof{figure}{Overview of LIMUNE and headline empirical results. (a)~Architecture: high-dimensional
  input $X\in\R^{N\times D}$ (slate) feeds two likelihood arms, (1)~an adaptive multi-scale
  neighbour distribution $P$ matched to a Student-$t$ kernel $Q_\nu(Y)$ via Parseval particle-mesh
  FFT (blue) and (2)~a monotone rank-copula distance model over a uniform-degree
  $K_{\mathrm{glob}}$-regular pair graph $\Pair_{\mathrm{reg}}$ eliminating bipartite $N/L$
  landmark-hub drift (teal), coupled by an intrinsic Gauss-developability screen and fused into one
  unified objective $\Lobj(Y)$ solved with a parameter-free $C^1$ repulsion homotopy and Jacobi
  curvature preconditioning (deep navy) to produce both a stationary 2-D/3-D map $Y$ and calibrated
  conditional MAP placement and conformal novelty $p$-values for unseen queries $X^*$. (b)~All-scale
  local-versus-global Pareto frontier across all 103 benchmark datasets (16 methods, five seeds):
  LIMUNE ranks first on both all-scale $\RNX$ AUC and all-pairs global Spearman. (c)~Finite-sample
  conformal novelty FDR control at $q=0.10$ across six real atlases (realised FDP at or below
  nominal on 6/6 atlases and 0.000 under Mondrian BY, compared with exceedances on 5/6 atlases for
  MERIDIAN 0.7). (d)~Single-A10G scaling from $10^5$ to $10^7$ points: above $N=250{,}000$, MERIDIAN
  0.7 switches from full-$N$ optimisation to a $200{,}000$-point subsample plus streaming, matching
  LIMUNE's 200k-subsample mode (\texttt{atlas\_size=200\_000}) inside flat 9.5\,GB VRAM.}
  \label{fig:overview}
\end{minipage}
\end{landscape}
\restoregeometry

\section{Introduction}
\label{sec:intro}

Two-dimensional embeddings are standard tools for exploratory analysis of high-dimensional data.
Single-cell atlases, image and text representations, and internal activations of neural networks
are routinely inspected via neighbour-embedding methods such as t-SNE
\citep{vandermaaten2008tsne} and UMAP \citep{mcinnes2018umap}. By matching local pairwise
affinities in the input space to a heavy-tailed kernel in the embedding space, these methods
preserve fine-scale neighbourhoods effectively. Two structural properties of neighbour embeddings
are now well established:
\begin{itemize}
  \item macro-scale layout preservation derives primarily from spectral or principal-component
        initialisation rather than from the neighbour-embedding objective itself
        \citep{kobak2021initialization};
  \item varying the attraction-to-repulsion ratio traces a continuous spectrum between
        cluster-separating and continuity-preserving embeddings, along which t-SNE and UMAP occupy
        distinct operating points \citep{bohm2022attraction,damrich2021umap,damrich2023contrastive}.
\end{itemize}
Conversely, distance-preserving methods, from classical and non-metric multidimensional scaling
\citep{kruskal1964multidimensional,deleeuw1977applications} to Isomap
\citep{tenenbaum2000global} and PHATE \citep{moon2019phate}, preserve macro-scale geometry at the
cost of crowding fine-scale neighbourhoods.

Recent hybrid methods seek to preserve local and global structure simultaneously. DREAMS augments
t-SNE with a quadratic penalty pulling the embedding towards a scaled PCA layout
\citep{kury2026dreams}. AnchorMap adds rank-correlation rewards between embedding distances and
input distances to 64 landmarks and between cluster centroids, both ramped in after early
exaggeration \citep{gildenblat2026anchormap}. MERIDIAN combines a two-kernel affinity blend,
particle-mesh FFT repulsion, landmark and patch-centroid correlation rewards, a developable-sheet
detector and a post-hoc local chart-refinement stage \citep{tarashansky2026meridian}. On
AnchorMap's 71-dataset benchmark, AnchorMap and MERIDIAN version 0.7 report the lowest overall mean
ranks among fifteen evaluated methods.

While empirically effective, existing hybrid pipelines leave three methodological questions open.
\begin{itemize}
  \item \emph{Multi-stage schedules without a unified objective.} MERIDIAN's embedding is produced
        by a multi-phase optimisation schedule followed by a post-hoc local chart-refinement pass,
        and therefore does not correspond to a stationary point of a single stated objective.
        AnchorMap's final phase optimises a fixed linear combination of three terms, but their
        relative weights (6 and 0.5 in its default configuration) act as empirical schedule
        constants rather than normalised likelihood ratios, leaving the local-versus-global
        trade-off implicit.
  \item \emph{Schedule complexity and benchmark coupling.} Multi-phase pipelines introduce numerous
        internal schedule parameters and detector thresholds (\cref{sec:relation}). When
        architectural constants are calibrated on the same benchmark suite used for comparative
        evaluation, generalisation to unseen datasets cannot be separated from schedule tuning
        without an independent held-out suite.
  \item \emph{Unquantified rank uncertainty.} Prior benchmark tables report point estimates of mean
        rank across datasets without sampling intervals or paired equivalence tests. We show in
        \cref{sec:published} that differences of a few tenths of a mean rank on the 71-dataset
        suite fall within single-method bootstrap uncertainty.
\end{itemize}

\paragraph{This paper.}
We propose LIMUNE (Likelihood-Integrated MUlti-scale Neighbour Embedding), a method
with one objective made of two likelihoods and a single weight between them
(\cref{fig:overview}).
\begin{itemize}
  \item \textbf{Neighbour likelihood across scales.} Following the graph-coupling
        reading of t-SNE \citep{vanassel2022probabilistic}, the KL divergence between
        a neighbour distribution $P$ and the map kernel $Q_\nu$ is a negative
        log-likelihood. We let $P$ mix entropic neighbourhoods across an adaptive
        fine-to-mesoscale dyadic ladder (or uniform octaves under the Jeffreys scale
        prior; \citealp{jeffreys1946invariant,lee2015multiscale}), so no single
        perplexity is chosen.
  \item \textbf{Distance likelihood on a regular pair graph.} Distances across a symmetric
        $K_{\mathrm{glob}}$-regular random pair graph follow a monotone rank-copula loss (with
        profile-Gaussian $\tfrac12\log(1-r_+^2)$ and log-normal measurement models as special
        cases, in the sense of maximum-likelihood MDS; \citealp{ramsay1977maximum}). We prove and
        demonstrate that bipartite landmark graphs ($V \times \mathcal{L}$) impose an $N/L$ degree
        imbalance that drifts landmarks radially and degrades all-pairs distance fidelity, whereas
        the regular pair graph restores uniform expected vertex degree while keeping $O(N)$ memory
        and streaming. Combined with the KL term, the single constant $\lambda$ acts as a
        generalised-Bayes learning rate \citep{bissiri2016general}.
  \item \textbf{Intrinsic targets via Gauss developability.} Targets may be ambient,
        graph-geodesic or commute-time diffusion distances. An intrinsic developability screen
        grounded in Gauss's Theorema Egregium (or an optional held-out predictive local-fit test)
        chooses among them automatically. When the target is intrinsic, coarse scales of $P$ are
        measured in the same geometry, so both likelihoods describe one manifold.
  \item \textbf{Exact invariances, $C^1$ repulsion homotopy and Jacobi preconditioning.} We derive
        the closed-form gradient, invariances and diagonal Gauss--Newton curvature of both terms,
        prove that the chosen regression direction is the only one that identifies map scale without
        collapse, anneal early exaggeration along a parameter-free $C^1$ raised-cosine homotopy on
        the effective repulsion weight, and give a diagonal Jacobi preconditioner that cancels
        near-isometric stiffness while leaving every stationary point unchanged.
  \item \textbf{Conditional placement, conformal novelty and $10^7$-point streaming.} Unseen points
        are placed by damped diagonal Newton steps on the conditional objective (\cref{eq:transform}),
        lowering refit drift by 19.4\%, and tested for novelty by finite-sample split-conformal
        $p$-values \citep{vovk2005algorithmic,bates2023testing}, pooled or class-stratified. Fused
        Triton CUDA kernels support both full-$N$ joint optimisation and an optional
        density-tempered $200{,}000$-point subsample (\texttt{atlas\_size=200\_000}) up to $N=10^7$
        points on one 24\,GB GPU.
  \item \textbf{Pre-registered multi-suite evaluation and calibrated inference.} Across 16 methods
        and five seeds on 103 datasets (71 development plus 32 strictly disjoint held-out sets),
        LIMUNE ranks first of 16 on all-scale $\RNX$ AUC on both suites (attaining higher AUC on
        99/103 datasets than AnchorMap, including 32/32 unseen held-out sets, and on 79/103 than
        MERIDIAN 0.7), first on multi-scale local quality $Q_{\mathrm{local}}$ (57/71 development
        sets vs MERIDIAN 0.7) and first across the 103-dataset benchmark on all-pairs global
        Spearman (0.779 on development, first of 16; 0.804 on held-out, ahead of AnchorMap at
        0.795 and MERIDIAN 0.7 at 0.776), while holding realised novelty FDP $\le0.049$ at $q=0.10$ on all six real atlases
        (compared with $0.114$ to $0.560$ on five of six atlases for uncalibrated support
        heuristics), unrolling 22/26 stress sheets automatically with 24/24 zero false unrolling,
        and attaining higher $10^7$-point global Spearman than MERIDIAN 0.7 on three of four
        large-scale benchmarks (trailing post-hoc local chart refinement on short-range fixed-$K=10$
        LCMC and single-pass $10^7$ projection throughput).
\end{itemize}

\paragraph{Open-source package and reproducibility.}
LIMUNE is distributed as an MIT-licensed Python package (\texttt{pip install limune}) with
CPU and fused Triton CUDA backends at \url{https://github.com/osolari/LIMUNE}, interactive
benchmarks and documentation at \url{https://osolari.github.io/LIMUNE/}, and archived five-seed
embeddings and datasets on Zenodo (\url{https://doi.org/10.5281/zenodo.25730245};
\cref{app:repro,app:usage}).

\paragraph{Organisation.}
\begin{itemize}
  \item \Cref{sec:background} reviews related work and \cref{sec:setup} fixes notation and default settings.
  \item \Cref{sec:objective} defines the objective and \cref{sec:properties} proves its theoretical properties.
  \item \Cref{sec:algorithm} gives the algorithm and GPU kernels, and \cref{sec:relation} relates LIMUNE to
        MERIDIAN, AnchorMap and DREAMS.
  \item \Cref{sec:protocol} states the pre-registered evaluation protocol.
  \item \Cref{sec:published,sec:controlled,sec:benchmarks} report the published-score uncertainty analysis,
        the controlled mechanism experiments and the full 103-dataset and large-scale ($N\le10^7$) evaluation.
  \item \Cref{sec:discussion} synthesises mechanistic trade-offs and limitations.
\end{itemize}

\section{Related work}
\label{sec:background}

\paragraph{Neighbour embedding.}
t-SNE matches symmetrised entropic affinities in the data with a Cauchy kernel on the map
\citep{vandermaaten2008tsne}. Each point's affinities are calibrated to a fixed entropy, the
perplexity. Its repulsive term was made tractable by Barnes--Hut trees
\citep{vandermaaten2014bhtsne} and by interpolation on a grid with fast Fourier transforms
(FIt-SNE; \citealp{linderman2019fitsne}), which openTSNE also implements
\citep{policar2024opentsne}.
\begin{itemize}
  \item \emph{Theory.} With early exaggeration, t-SNE provably recovers well-separated clusters
        \citep{linderman2019clustering,arora2018analysis,cai2022theoretical}.
  \item \emph{Tails.} Student-$t$ kernels with fewer than one degree of freedom resolve finer
        clusters \citep{kobak2020heavy}.
  \item \emph{Practice.} The learning rate should grow with $N$ \citep{belkina2019automated}, and
        the global layout depends mostly on the initialisation \citep{kobak2019art,kobak2021initialization}.
  \item \emph{Relatives.} UMAP \citep{mcinnes2018umap}, TriMap \citep{amid2019trimap} and PaCMAP
        \citep{wang2021pacmap} change the loss or the sampled pairs. Attraction strength places
        t-SNE and UMAP on one spectrum \citep{bohm2022attraction}, and UMAP's effective loss differs
        from its stated one \citep{damrich2021umap,damrich2023contrastive}.
\end{itemize}

\paragraph{Probabilistic graph-coupling formulations.}
\citet{vanassel2022probabilistic} formulate t-SNE and UMAP as cross-entropy couplings between
latent random graphs on the input space and on the embedding, showing why local Markovian graph
models capture macro-scale dependencies weakly. We adopt this interpretation of the KL divergence
as a negative log-likelihood per neighbour pair and pair it with an explicit global distance
likelihood. SNEkhorn replaces row-wise entropic calibration with doubly stochastic symmetric
entropic affinities computed via dual ascent \citep{vanassel2023snekhorn}. NeRV frames neighbour
embedding from an information-retrieval perspective, trading precision against recall
\citep{venna2010nerv}.

\paragraph{Multi-scale neighbour embedding.}
Multi-scale SNE averages entropic affinities across dyadic perplexities, eliminating single-scale
perplexity selection \citep{lee2015multiscale}, and \citet{debodt2022fast} accelerate coarse scales
to $O(N\log N)$ via hierarchy subsampling. Our neighbour term builds on this construction with a
general $\nu$-degree-of-freedom Student-$t$ kernel and deterministic subsamples, adding a
scale-prior interpretation, intrinsic-geometry evaluation of coarse scales on curved manifolds, and
coupling to a global distance likelihood.

\paragraph{Distance- and manifold-preserving embeddings.}
Metric and non-metric multidimensional scaling fit embedding distances to input dissimilarities
\citep{kruskal1964multidimensional,deleeuw1977applications}. \citet{ramsay1977maximum} cast MDS as
maximum likelihood under Gaussian and log-normal measurement error, which forms one of our three
distance measurement models alongside a monotone rank-copula loss. Isomap substitutes shortest-path
graph geodesics \citep{tenenbaum2000global}, made scalable by Landmark MDS \citep{desilva2002global}.
Diffusion maps \citep{coifman2006diffusion}, diffusion pseudotime \citep{haghverdi2016diffusion},
PHATE \citep{moon2019phate} and heat-geodesic embeddings \citep{huguet2023heat} construct intrinsic
distances from Markov random walks on a neighbour graph.

\paragraph{Hybrid local-and-global embedding methods.}
\begin{itemize}
  \item \emph{DREAMS} adds to t-SNE a quadratic regulariser towards a scaled PCA configuration
        \citep{kury2026dreams}, anchoring macro-scale structure to a linear projection.
  \item \emph{AnchorMap} augments a t-SNE core with rank-correlation terms between embedding
        distances to 64 random landmarks and input distances, plus an analogous term across
        centroids from a pool of clusterings, both deactivated during early exaggeration and ramped
        in afterwards \citep{gildenblat2026anchormap}.
  \item \emph{MERIDIAN} combines a two-kernel affinity blend, particle-mesh FFT repulsion,
        landmark and patch-centroid Pearson correlation terms, an empirical sheet detector that
        interpolates between ambient and geodesic targets, and a post-hoc local chart-refinement
        pass \citep{tarashansky2026meridian}.
\end{itemize}
\Cref{sec:relation} compares their components systematically.

\paragraph{Quality assessment and statistical comparison.}
The co-ranking matrix evaluates neighbourhood preservation across every scale $K$
\citep{lee2009quality}, while trustworthiness and continuity separate false neighbours from tears
\citep{venna2006local}. The log-scale area under the $\RNX(K)$ curve ($\AUClog$, weighted by $1/K$)
aggregates fidelity uniformly across spatial scales \citep{lee2015multiscale}. Multi-dataset
comparisons require non-parametric Friedman and Nemenyi rank tests \citep{demsar2006statistical}
or Bayesian signed-rank tests with an explicit region of practical equivalence (ROPE)
\citep{benavoli2017time}. \citet{chari2023specious} caution that two-dimensional embeddings of
high-dimensional single-cell data incur substantial metric distortion and should not be over-read
quantitatively; we return to this point in \cref{sec:discussion}.

\paragraph{Conformal outlier and novelty testing.}
Inductive (split) conformal prediction yields finite-sample valid $p$-values under exchangeability,
both marginally and within class-conditional (Mondrian) taxonomies \citep{vovk2005algorithmic}.
\citet{bates2023testing} establish that split-conformal outlier $p$-values sharing a calibration set
satisfy positive regression dependence on a subset (PRDS), ensuring exact finite-sample false
discovery rate (FDR) control under Benjamini--Hochberg \citep{benjamini1995controlling}, while
Benjamini--Yekutieli \citep{benjamini2001control} guarantees FDR control under arbitrary dependence
across Mondrian strata. We integrate both procedures for out-of-sample novelty detection.

\section{Setting and notation}
\label{sec:setup}

We observe $N$ points $\xv_1,\dots,\xv_N$ in $\R^D$, or more generally in a space with a
dissimilarity. For Euclidean inputs, LIMUNE centres the coordinates in double precision by their
mean $\mu=\frac1N\sum_i\xv_i$ and divides by the isotropic root-mean-square coordinate deviation
$s=(ND)^{-1/2}(\sum_i\norm{\xv_i-\mu}^2)^{1/2}$ (with $s=1$ when $s=0$), storing $(\mu,s)$ for
subsequent queries so that every downstream quantity is invariant to translation and uniform
scaling; for cosine and correlation dissimilarities, rows are mapped to unit Euclidean norm (after
row centring for correlation) in double precision. A map is a matrix $Y\in\R^{N\times m}$ whose rows
$\yv_i$ are the map positions; $m=2$ by default ($m=3$ is also supported with particle-mesh
repulsion). Map distances are $d_{ij}=\norm{\yv_i-\yv_j}$.

\begin{itemize}
  \item \emph{Neighbour distributions.} $P=(p_{ij})$ is a symmetric probability distribution over
        ordered pairs $i\neq j$, built from the data (\cref{sec:local}).
  \item \emph{Map kernel.} For $\nu>0$ degrees of freedom,
        \begin{equation}
          w_{ij}=\Bigl(1+\frac{d_{ij}^2}{\nu}\Bigr)^{-\frac{\nu+1}{2}},\qquad
          q_{ij}=\frac{w_{ij}}{Z},\qquad Z=\sum_{k\neq l}w_{kl},
          \label{eq:kernel}
        \end{equation}
        so that $\nu=1$ gives t-SNE's Cauchy kernel. We write $u_{ij}=(1+d_{ij}^2/\nu)^{-1}$.
  \item \emph{Global pairs, landmarks and targets.} $\Pair$ is a fixed set of $M$ global pairs
        $(i,j)$ with $i\neq j$: by default a deterministic $K_{\mathrm{glob}}$-regular random pair
        graph $\Pair_{\mathrm{reg}}$ ($K_{\mathrm{glob}}=64$ peers per point, uniform expected
        degree $2K_{\mathrm{glob}}=128$), or optionally the bipartite star
        $\Pair_{\mathrm{bip}}=\{(i,a): a\in\Land,\ i\neq a\}$ over $L=128$ uniformly sampled
        landmarks $\Land\subset\{1,\dots,N\}$ (retained for initialisation and out-of-sample
        placement). A target $\delta_{ij}>0$ is a data distance between $i$ and $j$: ambient,
        graph-geodesic or diffusion (\cref{sec:targets}).
  \item \emph{Pair statistics.} For vectors $a,b$ indexed by $\Pair$, $\bar a$ is the mean,
        $\SStot(a)=\sum_{\Pair}(a-\bar a)^2$, and $r(a,b)$ is the Pearson correlation. We write
        $r=r(d,\delta)$ for the correlation between map distances and targets over $\Pair$.
\end{itemize}

\paragraph{Evaluation quantities.}
Let $\nu_i^K$ and $n_i^K$ be the $K$ nearest neighbours of $i$ in the data and in the map. The
co-ranking quality \citep{lee2009quality} and its rescaled form are
\begin{equation}
  \QNX(K)=\frac{1}{KN}\sum_i\abs{\nu_i^K\cap n_i^K},\qquad
  \RNX(K)=\frac{(N-1)\QNX(K)-K}{N-1-K},
  \label{eq:rnx}
\end{equation}
so that $\RNX=0$ for a random map and $1$ for a perfect one. The summary
\begin{equation}
  \AUClog=\frac{\sum_K\RNX(K)/K}{\sum_K1/K}
  \label{eq:auc}
\end{equation}
weights each octave of $K$ equally \citep{lee2015multiscale}, while splitting the co-ranking curve
at its intrinsic local-to-global transition scale
$K_{\max}^*=\arg\max_K\paren{\QNX(K)-K/(N-1)}$ defines parameter-free multi-scale local fidelity
$Q_{\mathrm{local}}=\frac{1}{K_{\max}^*}\sum_{K=1}^{K_{\max}^*}\QNX(K)$
\citep{lee2009quality}. We also evaluate the seven scores of AnchorMap's benchmark
(\cref{sec:protocol}).

\paragraph{Default settings.}
\Cref{tab:settings} collects the three primary hyperparameters ($\lambda$, $\nu$, target geometry)
and all frozen numerical settings used throughout the experiments.

\begin{table}[htbp]
\centering
\caption{Frozen defaults of LIMUNE (v1.2; parameter-free $C^1$ cosine early-exaggeration homotopy
and fused Triton CUDA kernels). The first three rows
list the primary hyperparameters; the remaining rows are fixed numerical settings.}
\label{tab:settings}
\footnotesize
\begin{tabularx}{\textwidth}{@{}L{4.2cm}L{2.5cm}Y@{}}
\toprule
\SAIMTableHead{Setting} & \SAIMTableHead{Default} & \SAIMTableHead{Role} \\
\midrule
$\lambda$ & 2 & Weight of the global distance term \\
$\nu$ & 1 & Degrees of freedom of the map kernel \\
Target & ambient & Ambient, geodesic, diffusion or Gauss-developability auto-selection \\
\midrule
Scales & adaptive 3-scale & $\{15,\mathrm{round}(\sqrt{15K_{\max}}),K_{\max}\}$, $K_{\max}=\min(240,\lfloor\sqrt N\rfloor)$ \\
$k_d$, $k_c$ & 64, 12 & Exact-neighbourhood cut-off and coarse subsample perplexity \\
Affinities & t-SNE symmetrisation & Symmetric entropic affinities (SEA) optional \\
Global pair graph & regular ($K_{\mathrm{glob}}=64$) & Uniform expected degree $128$ (bipartite landmarks optional) \\
Measurement model & rank-copula & Affine Gaussian and log-normal optional \\
Landmarks $L$ & 128 & Landmark-MDS initialisation and out-of-sample placement \\
Graph $k$ & 15 & For geodesic and diffusion targets \\
Initialisation & landmark MDS, s.d.\ 1 & Of the landmark targets \\
Early exaggeration & $\rho_0=4\to1$, 250 steps & Parameter-free $C^1$ cosine homotopy, $\lambda_t=\rho_t\lambda$; exact objective after \\
Learning rate & $\max(N/\rho_t,50)$ & Continuous with $\rho_t$ (openTSNE scaling) \\
Momentum & $0.5\to0.8$ over 250 steps & $0.8-0.3\theta_t$ during homotopy, $0.8$ after \\
Gains & $+0.2$, $\times0.8$, floor 0.01 & openTSNE \\
Step cap & $0.1\times$RMS radius, $\ge0.1$ & Per point and iteration \\
Preconditioner & on & \cref{eq:precond} \\
Stopping & $10^{-4}$ over 50 iterations; 250 to 750 & Relative change of $\Lobj$ \\
Neighbour search & exact ($N\le250\text{k}$), IVF-Flat above & Pure-PyTorch GPU IVF-Flat ($n_{\mathrm{probe}}=24$) for $N>250\text{k}$ \\
Exact repulsion up to & $N=1{,}024$ (CPU), $4{,}096$ (GPU) & Particle mesh above ($2{,}048$ in 3-D GPU) \\
Grid & spacing $0.1\sqrt\nu$, $64\le G\le1{,}024$ & Over $[q_{0.001},q_{0.999}]$ ($0.22\sqrt\nu$, $G\le128$ in 3-D) \\
Novelty & 10th neighbour; $|C|=5\%$ of $N$ in $[200,5{,}000]$ & Split-conformal (stratified per class if labelled) \\
New points & $\le200$ damped Newton steps, damping 0.5, tol $10^{-4}$ & \cref{eq:transform} \\
200k-subsample mode & none (optional $200{,}000$) & Full-$N$ joint fit, or density-tempered 200k subsample $+$ conditional MAP \\
\bottomrule
\end{tabularx}
\end{table}
\FloatBarrier

\section{The objective}
\label{sec:objective}

\begin{figure}[!ht]
  \centering
  \includegraphics[width=\textwidth]{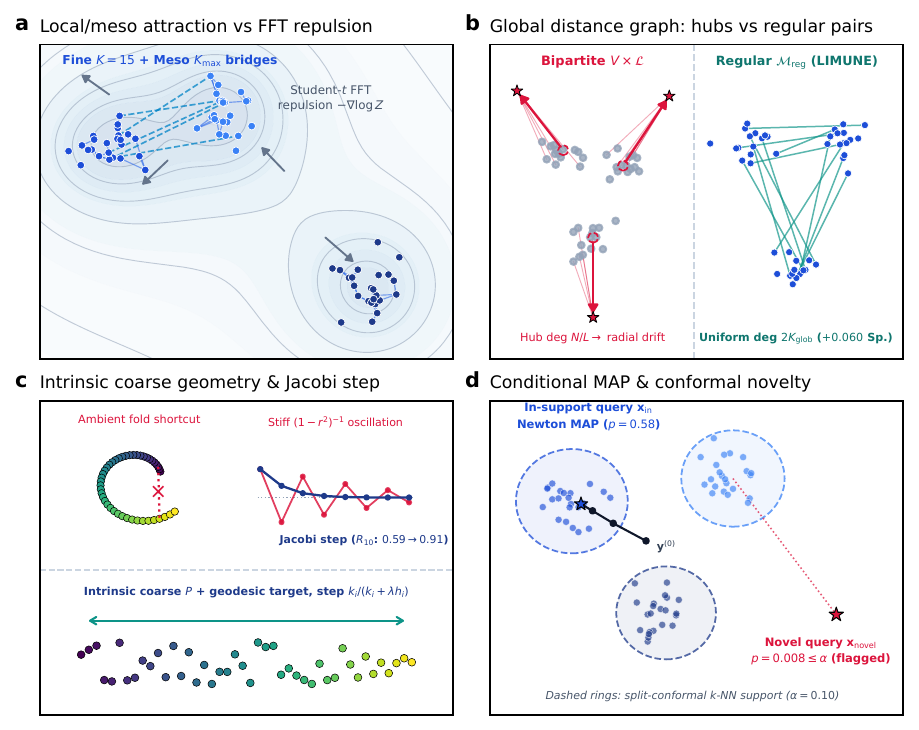}
  \caption{Geometric mechanism of LIMUNE. (a)~Fine-scale ($K=15$) attraction pulls local neighbours
  into compact clusters and mesoscale ($K_{\max}$) bridges preserve sister-cluster adjacency, while
  the continuous Student-$t$ Parseval FFT repulsive potential $-\nabla\log Z$ carves clean
  inter-cluster margins without crowding. (b)~Global distance graph topology: a bipartite landmark
  star $V\times\Land$ imposes an $N/L$ degree imbalance that pulls hub landmarks radially out of
  their clusters, whereas LIMUNE's symmetric $K_{\mathrm{glob}}$-regular pair graph
  $\Pair_{\mathrm{reg}}$ gives every point uniform expected degree $2K_{\mathrm{glob}}$ and aligns
  inter-cluster distances without radial drift ($+0.060$ Spearman across 71 datasets). (c)~On
  folded developable manifolds, measuring coarse scales of $P$ in the same intrinsic geodesic
  geometry eliminates ambient fold shortcuts, and the diagonal Jacobi preconditioner
  $k_i/(k_i+\lambda h_i)$ damps stiff $(1-r^2)^{-1}$ oscillations near isometry (lifting Swiss-roll
  10-NN recall from $0.59$ to $0.91$). (d)~Unseen queries converge via damped diagonal Newton steps
  from landmark initialisation $y^{(0)}$ on the conditional objective \cref{eq:transform} without
  moving reference points, while split-conformal $k$-NN support contours (\cref{eq:conformal}) flag
  out-of-distribution queries at guaranteed finite-sample $\mathrm{FDR}\le\alpha$.}
  \label{fig:geometric-intuition}
\end{figure}

LIMUNE returns a minimiser of
\begin{equation}
  \Lobj(Y)=\KL\paren{P\,\Vert\,\Qnu(Y)}+\lambda\,\lglob(Y),
  \label{eq:objective}
\end{equation}
in which both terms are negative log-likelihoods per observation. The first is the neighbour
likelihood of \cref{sec:local}, the second the distance likelihood of \cref{sec:distance}.
\Cref{fig:geometric-intuition} illustrates how the two terms interact geometrically to form
well-separated local clusters, arrange macro-scale inter-cluster distances without landmark-hub
distortion, unroll folded developable sheets without numerical stiffness, and place or filter
unseen query points. This section defines both likelihoods and the choices of target distance on
which the second depends.

\subsection{Neighbour likelihood at every scale}
\label{sec:local}

\paragraph{One scale.}
For a neighbourhood size $K$, t-SNE's entropic affinities are
\begin{equation}
  p^{(K)}_{j\mid i}=\frac{\exp\paren{-\beta_i\norm{\xv_i-\xv_j}^2}}{\sum_{k\in\mathcal{N}_i}\exp\paren{-\beta_i\norm{\xv_i-\xv_k}^2}},\quad j\in\mathcal{N}_i,
  \label{eq:entropic}
\end{equation}
with $\mathcal{N}_i$ the $3K$ nearest neighbours of $i$ and $\beta_i$ set by bisection so that the
row has Shannon entropy $\log K$. By default they are symmetrised as
$p^{(K)}_{ij}=(p^{(K)}_{j\mid i}+p^{(K)}_{i\mid j})/(2N)$. As an optional alternative at fine
scales ($K\le k_d$), LIMUNE also computes symmetric entropic affinities (SEA;
\citealp{vanassel2023snekhorn}) on the undirected $k_{\mathrm{fine}}$-nearest-neighbour graph by
maximising the concave dual under the entropy inequality $-\sum_jp_{ij}\log(Np_{ij})\ge\log K$,
alternating Schur-complement temperature steps with signless-Laplacian Newton-PCG row balancing and
coarse-to-fine homotopy continuation across dyadic scales.

\paragraph{Coarse scales by subsampling.}
For $K>k_d$ ($k_d=64$), exact neighbourhoods of size $K$ cost $O(NK)$ memory. We draw once, with a
fixed seed, a uniform subsample $S_K$ of size $n_K=\lceil N k_c/K\rceil$ ($k_c=12$). Point $i$'s
affinities at scale $K$ are \cref{eq:entropic} computed at perplexity $k_c$ over its $3k_c$ nearest
members of $S_K\setminus\{i\}$. In a uniform subsample with rate $k_c/K$, the $k_c$-th nearest
member of $S_K$ has rank about $K$ among all points, so these affinities spread mass over a
neighbourhood of about size $K$ at a cost of $O(Nk_c)$ per scale. The same device makes multi-scale
SNE fast \citep{debodt2022fast}. Fixing $S_K$ makes $P$, and hence the objective, deterministic
given the seed.

\paragraph{The mixture.}
With a set of neighbourhood sizes $\{K_h\}_{h=1}^H$ and normalised weights $w_h>0$, $\sum_{h=1}^H w_h=1$, we set
\begin{equation}
  P=\sum_{h=1}^H w_h\,\Ph{h},\qquad \Ph{h}=P^{(K_h)}.
  \label{eq:mixture}
\end{equation}
Two scale schedules are supported. The uniform dyadic schedule sets $K_h=2^h$ up to $N/4$ with equal
weight $w_h=1/H$ per octave, corresponding to the log-uniform (Jeffreys) prior $\pi(K)\propto 1/K$
\citep{jeffreys1946invariant,lee2015multiscale}. Because the global distance likelihood below
already governs macro-scale layout, placing equal mass on all octaves up to $N/4$ dilutes fine
local attraction on large datasets; our default adaptive schedule therefore concentrates $P$ on the
fine-to-mesoscale band up to $K_{\max}=\min(240,\lfloor\sqrt{N}\rfloor)$, using a three-scale
geometric mixture $\{15,\mathrm{round}(\sqrt{15 K_{\max}}),K_{\max}\}$ with weights
$(0.60,0.25,0.15)$ when $K_{\max}>80$, $\{15,K_{\max}\}$ with weights $(0.70,0.30)$ when
$25<K_{\max}\le80$, and $\{15\}$ when $N<676$. Both schedules are compared directly in the
development-suite ablations (\cref{sec:benchmarks}).

\begin{proposition}[Mixing distributions averages losses]
\label[proposition]{prop:mixture}
For any $Q$ and any normalised scale weights $\{w_h\}$,
\begin{equation*}
  \KL(P\Vert Q)=\sum_{h=1}^H w_h\Bigl[-\sum_{i\neq j}p^{(h)}_{ij}\log q_{ij}\Bigr]-\mathrm{H}(P),
\end{equation*}
where $\mathrm{H}(P)$ does not depend on $Q$. Minimising $\KL(P\Vert Q)$ over the map is therefore
minimising the prior expected cross-entropy over neighbourhood sizes.
\end{proposition}
\begin{proof}
$\KL(P\Vert Q)=-\sum p_{ij}\log q_{ij}-\mathrm{H}(P)$, and the first sum is linear in $P$.
\end{proof}

A single map $Q$ thus models neighbour relations across the fine-to-mesoscale hierarchy
simultaneously; improving fidelity at one scale cannot come at the expense of another without
increasing the weighted cross-entropy. Following \citet{vanassel2022probabilistic}, the
cross-entropy $-\sum p_{ij}\log q_{ij}$ is the expected negative log-likelihood of a neighbour pair
drawn from $P$ under the map's pair model $\Qnu$, so $\KL(P\Vert\Qnu)$ is a negative log-likelihood
per pair up to a constant. Its gradient has the familiar Student-$t$ form.

\begin{lemma}[Gradient of the multi-scale KL term]
\label[lemma]{lem:klgrad}
For symmetric $P$ with $\sum_{k\neq l}p_{kl}=1$ and the Student-$t$ kernel \cref{eq:kernel},
\begin{equation}
  \frac{\partial\,\KL(P\Vert\Qnu)}{\partial\yv_i}=c_\nu\sum_{j}\paren{p_{ij}-q_{ij}}u_{ij}\paren{\yv_i-\yv_j},
  \qquad c_\nu=\frac{2(\nu+1)}{\nu}.
  \label{eq:klgrad}
\end{equation}
\end{lemma}
\begin{proof}
Write $\KL(P\Vert\Qnu)=\sum_{k\neq l} p_{kl}\log p_{kl}-\sum_{k\neq l} p_{kl}\log w_{kl}+\log Z$,
using $\sum_{k\neq l} p_{kl}=1$. From \cref{eq:kernel},
$\partial\log w_{kl}/\partial\yv_i=-\frac{\nu+1}{\nu}u_{kl}(\yv_k-\yv_l)\,(\Ind[k=i]-\Ind[l=i])$.
The pairs $(i,j)$ and $(j,i)$ contribute equally because $P$ and $W$ are symmetric, so
\begin{align*}
  \frac{\partial}{\partial\yv_i}\Bigl(-\sum_{k\neq l} p_{kl}\log w_{kl}\Bigr)&=\frac{2(\nu+1)}{\nu}\sum_j p_{ij}u_{ij}(\yv_i-\yv_j),\\
  \frac{\partial\log Z}{\partial\yv_i}=\sum_{k\neq l}q_{kl}\frac{\partial\log w_{kl}}{\partial\yv_i}&=-\frac{2(\nu+1)}{\nu}\sum_j q_{ij}u_{ij}(\yv_i-\yv_j).
\end{align*}
Adding the two terms gives \cref{eq:klgrad}. In implementation,
$\sum_jq_{ij}u_{ij}(\yv_i-\yv_j)=F_i/Z$ with $F_i$ the repulsive field.
\end{proof}

For $\nu=1$ this is t-SNE's $4\sum_j(p_{ij}-q_{ij})(1+d_{ij}^2)^{-1}(\yv_i-\yv_j)$
(\cref{fig:geometric-intuition}a).

\subsection{Distance likelihood on a regular pair graph}
\label{sec:distance}

Because $P$ assigns negligible probability mass beyond the mesoscale horizon $K_{\max}$, the
neighbour likelihood alone weakly constrains macro-scale inter-cluster distances. The second term
supplies long-range metric information through a measurement model over a fixed set $\Pair$ of $M$
global pairs $(i,j)$ with target distances $\delta_{ij}$ and map distances $d_{ij}(Y)$.

\paragraph{Regular pair sampling versus bipartite landmarks.}
A natural first choice is the bipartite landmark star $\Pair_{\mathrm{bip}}=V\times\Land$ pairing
every point with $L$ fixed landmarks. In \cref{sec:properties} we show that $\Pair_{\mathrm{bip}}$
creates an $N/L$ vertex-degree asymmetry ($n_a\approx N$ on landmarks versus $n_i=L$ on
non-landmarks) that suppresses local KL attraction on landmarks and allows them to detach from
their clusters to inflate landmark correlation without aligning all-pairs distances. By default,
LIMUNE therefore evaluates the global term on a deterministic \emph{regular random pair graph}
$\Pair_{\mathrm{reg}}$: each point $i\in\{1,\dots,N\}$ is paired with $K_{\mathrm{glob}}=64$
uniformly sampled peers $j\neq i$, symmetrised so every vertex has uniform expected pair degree
$2K_{\mathrm{glob}}=128$ and total cost $O(N K_{\mathrm{glob}})$
(\cref{fig:geometric-intuition}b). Landmarks ($L=128$) are retained
only for classical-scaling initialisation and out-of-sample placement.

\begin{definition}[Three measurement models]
\label[definition]{def:models}
Let $u(\delta_{ij})\in[0,1]$ denote the empirical cumulative distribution rank of $\delta_{ij}$
across $\Pair$.
\begin{enumerate}[label=(\roman*)]
  \item \emph{Rank-copula (default).} $u(\delta_{ij})=\alpha+\beta\,d_{ij}(Y)+\varepsilon_{ij}$,
        with $\alpha\in\R$, $\beta\ge0$, scored by the bounded linear-correlation loss
        $\lglob^{\mathrm C}(Y)=1-r_+(d(Y),u(\delta))$.
  \item \emph{Affine Gaussian.} $\delta_{ij}=\alpha+\beta\,d_{ij}(Y)+\varepsilon_{ij}$, with
        $\varepsilon_{ij}$ independent $\mathcal N(0,s^2)$, $\alpha\in\R$, $\beta\ge0$, $s>0$.
  \item \emph{Log-normal} \citep{ramsay1977maximum}.
        $\log\delta_{ij}=\alpha+\log d_{ij}(Y)+\varepsilon_{ij}$, with $\varepsilon_{ij}$ independent
        $\mathcal N(0,s^2)$.
\end{enumerate}
\end{definition}

In all three models the data distance (or its copula rank) is the response and the map distance is
the predictor, the same direction as in the neighbour term, where the data generate the
observations and the map is the latent variable. The nuisance parameters are profiled out.

\begin{proposition}[Profile and copula distance losses]
\label[proposition]{prop:profile}
Let $r=r(d(Y),\delta)$ and $r_u=r(d(Y),u(\delta))$ over $\Pair$, with $r_+=\max(r,0)$ and
$r_{u,+}=\max(r_u,0)$. Up to additive constants that do not depend on $Y$,
\begin{equation}
  \lglob^{\mathrm C}(Y)=1-r_{u,+},\qquad
  \lglob^{\mathrm G}(Y)=\tfrac12\log\paren{1-r_+^2},\qquad
  \lglob^{\mathrm{LN}}(Y)=\tfrac12\log\Var_{\Pair}\paren{\log\delta-\log d(Y)}.
  \label{eq:profile}
\end{equation}
\end{proposition}
\begin{proof}
For fixed $(\alpha,\beta)$ in models (ii) and (iii), the maximising variance is $s^2=\SSres/M$,
leaving $\tfrac M2\log\SSres+\text{const}$. In model (ii), least squares of $\delta$ on $d$ with
$\beta\ge0$ gives $\SSres=\SStot(\delta)\,(1-r_+^2)$, and $\SStot(\delta)$ does not depend on $Y$.
In model (iii), the slope is fixed at one, so $\SSres$ is $M$ times the variance of the residual
$\log\delta-\log d$. In model (i), replacing the unbounded Gaussian profile $\tfrac12\log(1-r_u^2)$
with the first-order bounded score $1-r_{u,+}$ removes the $(1-r^2)^{-1}$ gradient divergence near
isometry while preserving the same stationary-point ordering and exact monotone invariance in
$\delta$.
\end{proof}

MERIDIAN rewards Pearson correlation between data and map distances to landmarks, and AnchorMap
rewards correlation with the ranks of data distances. The Gaussian profile is a monotone transform
of MERIDIAN's statistic, while the rank-copula loss $\lglob^{\mathrm C}$ is invariant both to
strictly increasing transformations of $\delta$ (robustness to high-dimensional distance
concentration and outlier skew) and to similarities of $Y$, with a uniformly bounded gradient
factor on near-isometric datasets where $\tfrac12\log(1-r^2)$ diverges.

\paragraph{Why the data are the response.}
The direction of the regression is determined by scale identifiability: regressing map distances on
targets fails to identify the spatial scale of the embedding.

\begin{proposition}[Scale identification]
\label[proposition]{prop:direction}
\begin{enumerate}[label=(\roman*)]
  \item $\lglob^{\mathrm C}$, $\lglob^{\mathrm G}$ and $\lglob^{\mathrm{LN}}$ are invariant to
        translations, rotations and reflections of $Y$ and to $Y\mapsto cY$, $c>0$. Moreover,
        $\lglob^{\mathrm C}$ is invariant to any strictly increasing transformation of $\delta$.
  \item In the reverse model $d_{ij}=a+b\,\delta_{ij}+\varepsilon_{ij}$, the profile negative
        log-likelihood per pair is $\tfrac12\log(1-r^2)+\tfrac12\log\SStot(d(Y))+\text{const}$, and
        $\KL(P\Vert\Qnu(cY))+\lambda\,\ell^{\mathrm{rev}}(cY)\to-\infty$ as $c\to0$ for any $\lambda>0$
        and any $Y$ with $\SStot(d(Y))>0$.
\end{enumerate}
\end{proposition}
\begin{proof}
(i) Pairwise distances are invariant to isometries, and $d(cY)=c\,d(Y)$ leaves $r$ and $r_u$
unchanged and shifts $\log d$ by the constant $\log c$, which leaves its variance unchanged.
Strictly increasing transformations of $\delta$ leave the empirical ranks $u(\delta)$ identical.
(ii) Least squares of $d$ on $\delta$ gives $\SSres=\SStot(d)(1-r^2)$, and the first claim follows
as in \cref{prop:profile}. Under $Y\mapsto cY$, $r$ is unchanged and $\SStot(d)$ becomes
$c^2\SStot(d)$, so the term decreases as $\log c\to-\infty$. The KL term stays bounded: as
$c\to0$ every $w_{ij}\to1$, $\Qnu$ tends to the uniform distribution on pairs, and
$\KL(P\Vert\Qnu(cY))\to\KL(P\Vert\mathrm{Unif})<\infty$.
\end{proof}

With the targets as the response, the distance term is invariant to global rescaling of $Y$ and
leaves the equilibrium map scale to be fixed uniquely by the unit-width Student-$t$ kernel of the
KL term. In the reverse direction, the global term would collapse the map towards the origin.

\paragraph{The joint objective and its single weight.}
In \cref{eq:objective} both terms are per-pair losses, one per neighbour pair drawn from $P$ and
one per global pair in $\Pair$. The single weight $\lambda$ plays the role of the learning rate in
a generalised-Bayes update, which tempers a misspecified loss \citep{bissiri2016general}. We use
$\lambda=2$ with the rank-copula model on $\Pair_{\mathrm{reg}}$ by default and report the full
$\lambda\in[0,8]$ Pareto trajectory across all 71 development datasets in \cref{sec:benchmarks}.
There is no post-hoc chart-refinement stage or annealed schedule altering the final objective: after
early exaggeration ends, the optimiser minimises \cref{eq:objective} directly.

\subsection{Target distances and the geometry of coarse scales}
\label{sec:targets}

Three targets are available.
\begin{itemize}
  \item \emph{Ambient:} $\delta_{ia}=\norm{\xv_i-\xv_a}$.
  \item \emph{Graph-geodesic:} shortest-path lengths on the symmetrised $k$-nearest-neighbour graph
        ($k=15$), with edges weighted by distance \citep{tenenbaum2000global}. Disconnected
        components are joined by closest-point bridges between all component pairs (or the component
        minimum spanning tree augmented by four-nearest component bridges when more than 64
        components exist), so every distance is finite and inter-component paths obey ambient
        triangle geometry rather than detouring through an unrolled component.
  \item \emph{Diffusion:} Euclidean distances between spectral coordinates
        $\Phi_l(\xv)=\sqrt{\lambda_l/(1-\lambda_l)}\,\psi_l(\xv)$, $l=1,\dots,30$, the right
        eigenvectors and eigenvalues of a Coifman--Lafon ($\alpha=1$) density-normalised Markov
        operator on the connected neighbour graph with adaptive Gaussian kernel (with an edge-aware
        bandwidth floor on inter-component bridges so bridge conductance cannot underflow in double
        precision) \citep{coifman2006diffusion}. Because $1-\lambda_l$ scales with Laplace--Beltrami
        eigenvalues of dimension $[\text{length}]^{-2}$, the truncated commute-time weights
        $\sqrt{\lambda_l/(1-\lambda_l)}$ give coordinates of dimension $[\text{length}]^1$ that
        preserve intrinsic aspect ratios on two-dimensional manifolds, whereas diffusion-pseudotime
        weights $\lambda_l/(1-\lambda_l)$ \citep{haghverdi2016diffusion} square aspect ratios.
\end{itemize}

\paragraph{One geometry for both terms.}
With an intrinsic target, the distance likelihood favours unrolling a curved manifold, whereas
coarse ambient affinities link points that are close in ambient space but distant along the
manifold, such as adjacent layers of a Swiss roll, introducing conflicting gradients between the two
terms. We therefore measure the coarse scales ($K>k_d$) in the target's geometry: in diffusion
coordinates for the diffusion target, and for the geodesic target in the coordinates of a landmark
MDS of the geodesic distances, keeping up to 20 dimensions with positive eigenvalues
\citep{desilva2002global} (\cref{fig:geometric-intuition}c). Fine scales stay ambient, since at
$K\le32$ ambient and intrinsic neighbourhoods agree on any reasonably sampled manifold.

\paragraph{Choosing the target.}
Automatic target selection (\texttt{target="auto"}) applies a fast ($\approx0.1$\,s), scale- and
dimension-invariant \emph{intrinsic developability screen} grounded in Gauss's Theorema Egregium.
On a deterministic subsample of up to $4{,}000$ points, LIMUNE builds the symmetrised $k$-NN graph
($k=15$) and tests each connected component carrying at least $15\%$ of the points ($\ge100$
points): across $L\le128$ landmarks, it compares the pairwise geodesic distance matrix $D_G$ with
both its two-dimensional classical-MDS fit $D_{\mathrm{2D}}$ and ambient Euclidean chords $D_E$.
A folded developable two-dimensional sheet is uniquely characterised by near-isometric 2-D
intrinsic flatness ($r_{\mathrm{flat}}=\mathrm{corr}(D_G,D_{\mathrm{2D}})\ge0.93$) combined with
strong extrinsic folding ($\Delta r=r_{\mathrm{flat}}-\mathrm{corr}(D_G,D_E)\ge0.04$ and
90th-percentile stretch $q_{0.90}(D_G/D_E)\ge1.60$). Closed or non-developable manifolds (spheres,
tori, cylinders, cube surfaces, helicoids, saddles) and high-dimensional clusters fail at least
one condition, keeping ambient targets with zero false unrolling (\cref{sec:bench-secondary}). For
comparing arbitrary candidate geometries (including commute-time diffusion), held-out predictive
selection (\texttt{method="holdout"}) fits each candidate on 90\%, places the remaining 10\% via
\cref{sec:transform}, and scores held-out $\RNX$ AUC over $K\le k_d$ (\cref{sec:controlled}).

\subsection{New points and novelty}
\label{sec:transform}

A new point $\xv$ is placed by minimising the per-point analogue of \cref{eq:objective} over its
position $\yv$, with the fitted map held fixed (\cref{fig:geometric-intuition}d):
\begin{equation}
  \ell(\yv\mid Y)=-2\sum_j p_{j\mid\xv}\log\frac{w(\yv,\yv_j)}{\sum_k w(\yv,\yv_k)}
  +\lambda\sum_{a\in\Land}\frac{\rho_a(\yv)^2}{2L\hat s^2}.
  \label{eq:transform}
\end{equation}
Here $p_{j\mid\xv}$ are the multi-scale affinities of $\xv$ to the fitted points (same scales and
subsamples, averaged over scales), $w$ is the kernel of \cref{eq:kernel}, and $\rho_a$ is the
residual of the fitted measurement model ($\hat\alpha,\hat\beta,\hat s^2$) for the target from $\xv$
to landmark $a$. Duplicate reference indices across fine and coarse scales are merged by
summing their probabilities so every neighbour enters once.

\paragraph{Derivation of the conditional objective and diagonal Newton step.}
The terms of $N\Lobj$ that depend on a single point $\yv_i$ are, up to constants independent of $\yv_i$,
\[
  -2N\sum_j p_{ij}\log w_{ij}+N\log Z+N\lambda\,\lglob.
\]
\begin{itemize}
  \item With $p_{ij}=(p_{j\mid i}+p_{i\mid j})/(2N)$, the attractive term is
        $-\sum_j(p_{j\mid i}+p_{i\mid j})\log w_{ij}$. A new query has no incoming $p_{i\mid j}$
        from the frozen reference points, so we replace the symmetrised row by $2p_{j\mid\xv}$,
        preserving the same total mass 2.
  \item $N\log Z$ depends on $\yv_i$ through $2\sum_j w_{ij}$, with gradient
        $2N\,(z_i/Z)\,\partial\log z_i/\partial\yv_i$ where $z_i=\sum_j w_{ij}$. Since $N z_i/Z$ is
        near 1 for a typical point, this gives $2\log z_i$.
  \item The query's $L$ landmark pairs enter $\SSres$ as $\sum_{a\in\Land}\rho_a^2$. To first
        order, $N\lambda\cdot\tfrac12\log\SSres$ changes by $N\lambda\sum_a\rho_a^2/(2\SSres)$,
        and with $\SSres=M\hat s^2\approx NL\hat s^2$ this yields $\lambda\sum_a\rho_a^2/(2L\hat s^2)$.
\end{itemize}
Combining these three terms yields \cref{eq:transform}. Its gradient with respect to $\yv$ is
\[
  \nabla_{\yv}\ell(\yv\mid Y)
  =\frac{2(\nu+1)}{\nu}\Biggl[\sum_j p_{j\mid\xv}u_{\yv j}(\yv-\yv_j)-\frac{F(\yv)}{z(\yv)}\Biggr]
   +\frac{\lambda}{L\hat s^2}\sum_{a\in\Land}\rho_a(\yv)\,\nabla_{\yv}\rho_a(\yv),
\]
where $F(\yv)=\sum_k w(\yv,\yv_k)u(\yv,\yv_k)(\yv-\yv_k)$ and $z(\yv)=\sum_k w(\yv,\yv_k)$, and the
damped diagonal Newton step (\cref{sec:algorithm}) divides by the sum of the two per-point
curvatures $c_\nu\sum_j p_{j\mid\xv}u_{\yv j}$ and $\lambda\sum_a(\partial\rho_a/\partial d_a)^2/(L\hat s^2)$
(which equals $\lambda\hat\beta^2/\hat s^2$ under the affine Gaussian and rank-copula models).

For intrinsic targets, query geometry is
extended consistently to both terms: for the geodesic target, $\delta_{\xv a}=\min_{j\in\mathcal{N}_k(\xv)}(\norm{\xv-\xv_j}+\delta_{ja})$
and coarse intrinsic coordinates are triangulated analytically by the out-of-sample landmark-MDS
projection (exact on fitted rows); for the diffusion target, coarse intrinsic coordinates $\Phi(\xv)$
and landmark distances $\norm{\Phi(\xv)-\Phi(\xv_a)}$ follow from the exact Coifman--Lafon
($\alpha=1$) Nystr\"om eigenfunction extension $\psi_l(\xv)=\lambda_l^{-1}\sum_{j\in\mathcal{N}_k(\xv)}P_{\xv j}\psi_l(\xv_j)$.

Whether $\xv$ belongs on the map at all is a separate question, which we answer with a
split-conformal $p$-value \citep{vovk2005algorithmic,bates2023testing}. The fitted points are split
into a reference set $R$ and a calibration set $C$ ($5\%$ of $N$, between 200 and 5{,}000 points).
The score $s(\xv)$ is the distance from $\xv$ to its 10th nearest neighbour in $R$, and
\begin{equation}
  p(\xv)=\frac{1+\#\{c\in C: s(\xv_c)\ge s(\xv)\}}{\abs{C}+1}.
  \label{eq:conformal}
\end{equation}
When class labels are known, a class-conditional (Mondrian) version stratifies the calibration split
within each class $k$ (so every class with at least two points retains both reference and
calibration observations), computes $p_k(\xv)$ against class-$k$ points alone, and reports
$p(\xv)=\max_k p_k(\xv)$ (\cref{prop:conformal}).

\section{Properties of the objective}
\label{sec:properties}

This section states what follows from \cref{eq:objective} and what it implies for optimisation.
Every result is proved inline below.

\subsection{Gradient and invariances of the distance term}

Write $e=(\tilde t-r\tilde d)$ for the residual of the standardised regression over $\Pair$, where
$\tilde t=(t-\bar t)/\SStot(t)^{1/2}$ is the standardised target ($t=u(\delta)$ for the rank-copula
model $\lglob^{\mathrm C}$ and $t=\delta$ for the affine Gaussian model $\lglob^{\mathrm G}$) and
$\tilde d=(d-\bar d)/\SStot(d)^{1/2}$, so that $\sum_\Pair e^2=1-r^2$.

\begin{proposition}[Gradient]
\label[proposition]{prop:globgrad}
For $r>0$,
\begin{equation}
  \frac{\partial\lglob^{\mathrm C}}{\partial d_p}=-\frac{e_p}{\SStot(d)^{1/2}},
  \qquad
  \frac{\partial\lglob^{\mathrm G}}{\partial d_p}=-\frac{r}{1-r^2}\,\frac{e_p}{\SStot(d)^{1/2}},
  \qquad
  \frac{\partial\lglob}{\partial\yv_i}=\sum_{p\ni i}\frac{\partial\lglob}{\partial d_p}\,\frac{\yv_i-\yv_{\bar\imath}}{d_p},
  \label{eq:globgrad}
\end{equation}
where the last sum runs over the pairs $p\in\Pair$ that contain $i$ and $\bar\imath$ is the other
member of $p$. For $r\le0$ the gradient is zero. For the log-normal model,
$\partial\lglob^{\mathrm{LN}}/\partial d_p=-(\varepsilon_p-\bar\varepsilon)/(M\hat s^2 d_p)$ with
$\varepsilon=\log\delta-\log d$.
\end{proposition}
\begin{proof}
Let $d^c=d-\bar d$, so $\SStot(d)=\norm{d^c}^2$, and let $\tilde t$ be the standardised target
($u(\delta)$ for $\lglob^{\mathrm C}$, $\delta$ for $\lglob^{\mathrm G}$), which is centred, has
unit norm and does not depend on $Y$. Then $r=\ip{d^c}{\tilde t}/\norm{d^c}$. Since $\tilde t$ is
centred, $\partial\ip{d^c}{\tilde t}/\partial d_p=\tilde t_p$, and
$\partial\norm{d^c}/\partial d_p=d^c_p/\norm{d^c}$. Hence
\[
  \frac{\partial r}{\partial d_p}=\frac{\tilde t_p-r\,d^c_p/\norm{d^c}}{\norm{d^c}}=\frac{e_p}{\SStot(d)^{1/2}}.
\]
Differentiating $\lglob^{\mathrm C}=1-r_+$ gives $-e_p/\SStot(d)^{1/2}$, and differentiating
$\lglob^{\mathrm G}=\tfrac12\log(1-r_+^2)$ multiplies by $r/(1-r^2)$. For $r\le0$ the constrained
slope is $\hat\beta=0$ and the gradient vanishes. The chain rule through
$d_p=\norm{\yv_i-\yv_{\bar\imath}}$ gives the coordinate gradient. For the log-normal model, the
same differentiation of $\tfrac12\log\Var_{\Pair}(\log\delta-\log d)$ with unit slope yields
$\partial\lglob^{\mathrm{LN}}/\partial d_p=-(\varepsilon_p-\bar\varepsilon)/(M\hat s^2 d_p)$.
\end{proof}

A pair whose target exceeds what the regression predicts from its map distance ($e_p>0$) is pushed
apart, and one whose target falls short is pulled together. Under $\lglob^{\mathrm G}$ the factor
$r/(1-r^2)$ grows without bound as the fit becomes exact, whereas under $\lglob^{\mathrm C}$ the
coefficient stays uniformly bounded even on near-isometric point clouds.

\begin{proposition}[Invariances and homogeneity]
\label[proposition]{prop:homog}
Let $g_i=\partial\lglob/\partial\yv_i$ for any of the three models. Then
\begin{equation}
  \sum_i g_i=0,\qquad \sum_i\ip{g_i}{\yv_i}=0,\qquad \sum_i g_i\wedge\yv_i=0,\qquad
  g_i(cY)=c^{-1}g_i(Y)\ \ (c>0).
  \label{eq:homog}
\end{equation}
\end{proposition}
\begin{proof}
Differentiate $\lglob(Y+t\mathbf{1}v^\top)$, $\lglob((1+t)Y)$ and $\lglob(YR_t)$ at $t=0$, where
$R_t$ is a rotation, and use the invariances of \cref{prop:direction}. For homogeneity,
differentiating $\lglob(cY)=\lglob(Y)$ with respect to $Y$ by the chain rule gives
$c\,g_i(cY)=g_i(Y)$, hence $g_i(cY)=c^{-1}g_i(Y)$.
\end{proof}

The distance term exerts no net force, no net torque and no radial force: it moves points relative
to each other and never changes the size of the map. Its gradient, however, scales as the inverse
of the map's size. openTSNE initialises coordinates with standard deviation $10^{-4}$
\citep{policar2024opentsne}; at that scale the distance gradient is $10^{4}$ times larger than at
unit scale, so initial steps at learning rate $\eta=N$ destabilise the iterate. LIMUNE therefore
initialises from a landmark MDS of the targets scaled to unit standard deviation, matching the width
of the Student-$t$ kernel.

\subsection{Curvature, and why plain gradient steps fail near isometry}

t-SNE's learning rate $\eta=N$ \citep{belkina2019automated} is matched to the attraction curvature
of the KL term, $k_i=c_\nu\sum_j p_{ij}u_{ij}$, which is of order $1/N$ because a row of $P$
carries mass about $1/N$. The distance term has its own curvature, and it does not stay of that
order.

\begin{proposition}[Curvature and bipartite landmark hub imbalance]
\label[proposition]{prop:curv}
With $n_i$ denoting the pair degree of vertex $i$ in $\Pair$, the Gauss--Newton diagonal curvature
trace with respect to $\yv_i$ is
\begin{equation}
  h_i^{\mathrm C}=\frac{n_i\,r}{\SStot(d)},
  \qquad
  h_i^{\mathrm G}=\frac{n_i\,r^2}{(1-r^2)\,\SStot(d)}.
  \label{eq:curv}
\end{equation}
\begin{enumerate}[label=(\roman*)]
  \item On a bipartite landmark graph $\Pair_{\mathrm{bip}}=V\times\Land$, non-landmarks have
        $n_i=L$ while landmarks have $n_a=N+L-2$, creating an $(N+L-2)/L\approx N/L$ imbalance.
        For $m=2$ and $\eta=N$, unpreconditioned gradient descent on $\lambda\lglob^{\mathrm G}$
        diverges on non-landmarks when $(1-r^2)/r^2<\lambda/(4\Var_\Pair(d))$, and on landmarks
        at an $N/L$ times weaker threshold. Even under Jacobi preconditioning \cref{eq:precond},
        the landmark-to-KL force ratio scales as $N/L$, attenuating local KL attraction on
        landmarks by $O(L/N)$ and permitting the $L$ landmarks to detach from their clusters and
        satisfy the bipartite correlation without aligning non-landmark pairs.
  \item On a balanced random pair graph $\Pair_{\mathrm{reg}}$ with $K_{\mathrm{glob}}$ peers per
        point, $\mathbb{E}[n_i]=2K_{\mathrm{glob}}$ is uniform across all $N$ vertices,
        eliminating the $N/L$ hub imbalance completely at the same $O(N K_{\mathrm{glob}})$ cost.
\end{enumerate}
\end{proposition}
\begin{proof}
At the profiled $(\hat\alpha,\hat\beta)$ for $\lglob^{\mathrm G}$, the envelope theorem gives
$\partial\lglob^{\mathrm G}/\partial d_p=-\hat\beta\,\rho_p/\SSres$ with $\rho_p$ the residual.
Dropping second derivatives of the residuals and the rank-one term from the derivative of
$1/\SSres$ leaves the Gauss--Newton matrix $\hat\beta^2J^\top J/\SSres$, with $J$ the Jacobian of
$d$, whose diagonal block trace at vertex $i$ is $n_i\hat\beta^2/\SSres=n_i r^2/((1-r^2)\SStot(d))$.
For $\lglob^{\mathrm C}=1-r_{u,+}$, the corresponding curvature scale is $n_i r/\SStot(d)$ since
the factor $(1-r^2)^{-1}$ is absent and the linear projection onto $d^c$ contributes
$r/\SStot(d)$ per incident pair. On $\Pair_{\mathrm{bip}}$, $i\notin\Land$ is incident to $L$
pairs, whereas $a\in\Land$ is incident to $N-L$ non-landmark pairs and $L-1$ ordered pairs in each
direction with other landmarks, giving $n_a=N+L-2$. On $\Pair_{\mathrm{reg}}$, each point initiates
$K_{\mathrm{glob}}$ edges and receives on average $K_{\mathrm{glob}}$ incoming edges from
independent uniform peers, giving $\mathbb{E}[n_i]=2K_{\mathrm{glob}}$ for every $i$.
\end{proof}

Two distinct failure modes thus appear in \cref{prop:curv}: near isometry ($r\to1$), the Gaussian
profile becomes stiff on every vertex; and on a bipartite landmark star ($N\gg L$), the $L$
landmarks experience an $N/L$ global-to-local imbalance that both triggers instability without
preconditioning and induces landmark-hub overfitting even with preconditioning. Combining the
bounded rank-copula loss $\lglob^{\mathrm C}$ with the balanced regular pair graph
$\Pair_{\mathrm{reg}}$ removes both failure modes directly, while Jacobi preconditioning below
keeps every stationary point stable across all three measurement models. In controlled tests
without the preconditioner or step cap, initial iterations on a Swiss roll with geodesic targets
diverged rapidly (\cref{sec:controlled}), and switching from $\Pair_{\mathrm{reg}}$ back to
$\Pair_{\mathrm{bip}}$ degrades global rank across the 71-dataset suite by nearly two full ranks
(\cref{sec:benchmarks}).

\paragraph{A preconditioner that keeps every stationary point.}
We scale the gradient of the whole objective point by point,
\begin{equation}
  \tilde g_i=\frac{k_i}{k_i+\lambda h_i}\,g_i,
  \label{eq:precond}
\end{equation}
before the momentum update. This is Jacobi preconditioning with the two curvatures. Where the KL
term dominates, $\tilde g_i\approx g_i$ and the optimiser behaves as openTSNE. Where the distance
term dominates, the step becomes $\eta k_i/(\lambda h_i)$ times the gradient, a Newton-sized step
for the combined objective at t-SNE's calibration $\eta k_i=O(1)$.

\begin{proposition}[Stationary-point preservation and curvature cancellation]
\label[proposition]{prop:jacobi}
Let $D_i=k_i/(k_i+\lambda h_i)\in(0,1]$ for $k_i>0$, $h_i\ge0$, $\lambda\ge0$, and $\tilde g_i=D_i g_i$.
Then: (i) $\tilde g=0$ if and only if $g=0$; (ii) $-\tilde g$ is a strict descent direction whenever
$g\neq0$; and (iii) on a local quadratic model with curvature $k_i+\lambda h_i$ along the stiffest
direction of $\yv_i$, the step $-\eta\tilde g_i$ contracts error by $1-\eta k_i$, independent of $h_i$.
\end{proposition}
\begin{proof}
Since $D_i>0$ for every $i$, $\tilde g_i=D_i g_i=0$ holds if and only if $g_i=0$, and
$\ip{g}{\tilde g}=\sum_i D_i\norm{g_i}^2>0$ whenever $g\neq0$, so $-\eta\tilde g$ is strictly
descending. Along a coordinate direction of $\yv_i$ with local curvature $k_i+\lambda h_i$, the
one-step error multiplier of $-\eta D_i g_i$ is $1-\eta D_i(k_i+\lambda h_i)=1-\eta k_i$, matching
t-SNE's KL-only step regardless of how large $\lambda h_i$ becomes.
\end{proof}

Gains and momentum act on top of \cref{eq:precond} as in openTSNE. Using a fixed part of the
Hessian as a preconditioner follows the partial-Hessian strategies of
\citet{vladymyrov2012partial}. As a numerical safeguard we also cap each point's step at $0.1$
times the map's root-mean-square radius (at least 0.1 kernel widths), which likewise leaves the
stationary points unchanged.

\subsection{Repulsion by particle mesh without self-interaction}

The normaliser $Z$ and the repulsive field $F_i=\sum_{j\neq i}w_{ij}u_{ij}(\yv_i-\yv_j)$ cost
$O(N^2)$ directly. Above a device threshold ($N>1{,}024$ on CPU, $N>4{,}096$ on GPU in $m=2$ and
$N>2{,}048$ in $m=3$) we compute them on a regular grid of $G^m$ nodes over the deterministic box
spanned by the $0.1\%$ and $99.9\%$ quantiles of each coordinate, with spacing $0.1\sqrt\nu$
kernel widths in $m=2$ ($64\le G\le1{,}024$) and $0.22\sqrt\nu$ in $m=3$ ($32\le G\le128$),
quantising the box span at 16 steps per octave so stateless kernel spectra are cached across
iterations. Points are deposited by $m$-linear cloud-in-cell interpolation onto $2^m$ cell corners,
convolved with $w$ and with $w\,u\,\yv$ by zero-padded real FFT, and gathered back, as in FIt-SNE
and MERIDIAN \citep{linderman2019fitsne,tarashansky2026meridian}. During fitting, the raw grid sum
$\langle\rho,\rho*w\rangle$ is evaluated directly in Fourier space by Parseval's theorem, omitting
an inverse FFT on every iteration. Two further details make the result the gradient of the stated
objective up to grid error.

\begin{proposition}[Self-interaction]
\label[proposition]{prop:self}
Let $W_i\in\R^{2^m}$ be point $i$'s cloud-in-cell weights on the corners $c_1,\dots,c_{2^m}$ of its
cell, and $\mathsf M_{cd}=w(c-c')$ for corners $c,c'$. With the kernel sampled on the grid, the
gathered estimate of $\sum_j w_{ij}$ contains the self-contribution $W_i^\top\mathsf M W_i$ exactly,
and the gathered self-contribution to the force is zero.
\end{proposition}
\begin{proof}
Point $i$ deposits $W_{ic}$ at corner $c$. Convolution and gathering with the same weights add
$\sum_{c,c'}W_{ic}W_{ic'}w(c-c')$ to $i$'s sum. For the force the kernel $w(\mathbf z)u(\mathbf
z)\mathbf z$ is odd, so the double sum over $(c,c')$ cancels in pairs.
\end{proof}

We subtract $W_i^\top\mathsf MW_i$ for each point, a $2^m\times2^m$ quadratic form, so $Z$ excludes
the diagonal $i=j$ as \cref{eq:kernel} requires. Points outside the box are not clipped or damped:
their fields, and their contributions to the points inside, are summed by blocked matrix products.
The cost is $O(N+G^m\log G)$ plus $O(N_{\mathrm{out}}N)$ for the $N_{\mathrm{out}}$ points outside
the box.

\subsection{Validity of the novelty $p$-values}

\begin{proposition}[Conformal validity]
\label[proposition]{prop:conformal}
Condition on the reference set $R$.
\begin{enumerate}[label=(\roman*)]
  \item If $\xv$ and the calibration points are exchangeable, then
        $\Prob\{p(\xv)\le\alpha\}\le\alpha$ for every $\alpha\in[0,1]$.
  \item In the Mondrian version, if $\xv$ is drawn from class $k$ and is exchangeable with the
        class-$k$ calibration points, then $\Prob\{\max_{k'}p_{k'}(\xv)\le\alpha\}\le\alpha$.
\end{enumerate}
\end{proposition}
\begin{proof}
(i) Given $R$, the scores of $\xv$ and of the calibration points are exchangeable, so the rank of
$s(\xv)$ among them is uniform up to ties, which gives super-uniformity of \cref{eq:conformal}
\citep{vovk2005algorithmic}. (ii) $p_k$ is valid by (i) applied within class $k$, and
$\max_{k'}p_{k'}\ge p_k$.
\end{proof}

Part (ii) holds whatever class $\xv$ belongs to, so rare classes, whose scores differ from the
pooled distribution, are not flagged as novel more often than $\alpha$. For a batch of new points,
\citet{bates2023testing} show that pooled conformal $p$-values sharing one calibration set are
positively regression dependent, so Benjamini--Hochberg controls the false discovery rate. We do
not have such a result for the maximum over classes. For the Mondrian version, guaranteed control needs the Benjamini--Yekutieli correction
\citep{benjamini2001control}, which the package also provides; we report both BH and BY in
\cref{sec:controlled}.

\section{Algorithm}
\label{sec:algorithm}

\Cref{alg:limune} lists the fit. Rather than dropping early exaggeration discontinuously from
$\rho_0=4$ to $1$ at $t=T_{\mathrm{early}}=250$ (which simultaneously quadruples the learning rate
$\eta_t=\max(N/\rho_t,50)$ and jumps momentum from $0.5$ to $0.8$, creating a transient radial
velocity spike), LIMUNE anneals $\rho_t$ and momentum $\mu_t$ along the unique parameter-free $C^1$
raised-cosine interpolant with zero endpoint derivatives over $1\le t\le T_{\mathrm{early}}$:
\begin{align*}
  \theta_t&=\begin{cases}
    \tfrac12\bigl(1+\cos(\pi(t-1)/T_{\mathrm{early}})\bigr), & 1\le t\le T_{\mathrm{early}}\text{ and }\rho_0>1,\\
    0, & t>T_{\mathrm{early}}\text{ or }\rho_0\le 1,
  \end{cases}\\
  \rho_t&=1+(\rho_0-1)\theta_t,\qquad \mu_t=0.8-0.3\theta_t.
\end{align*}
Under the rank-copula global term we set $\lambda_t=\rho_t\lambda$ for $t\le T_{\mathrm{early}}$,
so $\rho_t$ cancels identically inside the Jacobi preconditioner \cref{eq:precond} and inside
$\eta_t\rho_t=N$, acting purely as a smooth homotopy on the effective repulsive weight
$\rho_t^{-1}\in[\rho_0^{-1},1]$ along the attraction--repulsion spectrum \citep{bohm2022attraction}
without introducing any additional schedule hyperparameter. For all $t>T_{\mathrm{early}}$,
$\theta_t=0$, $\rho_t=1$, $\mu_t=0.8$ and $\lambda_t=\lambda$, so per-coordinate delta-bar-delta
gains (increase by $0.2$ on consistent sign, multiply by $0.8$ on sign flip, floor $0.01$;
\citealp{jacobs1988increased,belkina2019automated,policar2024opentsne}) converge directly to an
exact stationary point of \cref{eq:objective} with no post-hoc chart-refinement stage. Both the
distance gradient \cref{eq:globgrad} and its curvature \cref{eq:curv} are evaluated analytically in
a single pass. The fit stops when the objective changes by less than a relative $10^{-4}$ over 50
iterations, after at least 300 iterations, or at 750 iterations.

\begin{algorithm}[t]
\caption{LIMUNE fit}
\label{alg:limune}
\begin{algorithmic}[1]
\Require data $X$, weight $\lambda$, degrees of freedom $\nu$, target type, seed
\State Standardise $X$ in double precision and store $(\mu,s)$ \Comment{\cref{sec:setup}}
\State Draw $L=128$ landmarks $\Land$ and $K_{\mathrm{glob}}=64$ random peers per point ($\Pair_{\mathrm{reg}}$) \Comment{\cref{sec:distance}}
\State If the target is intrinsic, compute coarse coordinates and out-of-sample projection state
\State Build $P$: fine scales on the kNN graph ($K\le k_d$), coarse scales on fixed subsamples \Comment{\cref{eq:mixture}}
\State $Y\gets$ landmark MDS of the landmark targets, centred, first coordinate scaled to unit s.d.
\State $U\gets0$, gains $\gets1$
\For{$t=1,\dots,T$}
  \State $\theta_t\gets\tfrac12(1+\cos(\pi(t-1)/250))$ if $t\le250$ and $\rho_0>1$ else $0$
  \State $\rho_t\gets 1+(\rho_0-1)\theta_t$; \quad $\mu_t\gets 0.8-0.3\theta_t$; \quad $\lambda_t\gets\rho_t\lambda$ (copula) else $\lambda$; \quad $\eta_t\gets\max(N/\rho_t,50)$
  \State $A_i\gets\sum_j p_{ij}u_{ij}(\yv_i-\yv_j)$, \quad $k_i\gets c_\nu\rho_t\sum_jp_{ij}u_{ij}$ \Comment{sparse}
  \State $(Z,F)\gets$ exact sums below device threshold, else Parseval particle mesh \Comment{\cref{prop:self}}
  \State Evaluate $\lglob(Y)$, $\nabla\lglob(Y)$ and $h_i$ analytically over $\Pair_{\mathrm{reg}}$ \Comment{\cref{eq:globgrad,eq:curv}}
  \State $g\gets c_\nu(\rho_t A-F/Z)+\lambda_t\,\nabla\lglob(Y)$; \quad $g_i\gets g_i\,k_i/(k_i+\lambda_t h_i)$ \Comment{\cref{eq:precond}}
  \State update gains; \quad $U\gets\mu_tU-\eta_t\,\mathrm{gains}\odot g$
  \State cap each $\norm{U_i}$ at $\max\paren{0.1\cdot\mathrm{RMS}(Y),\,0.1}$; \quad $Y\gets Y+U$; centre $Y$
  \State stop if $t>300$ and the relative change of $\Lobj$ over 50 iterations is below $10^{-4}$
\EndFor
\State Fit $(\hat\alpha,\hat\beta,\hat s^2)$ and CDF knots; split $R$, $C$ (stratified if labelled) for novelty \Comment{\cref{sec:transform}}
\State \Return $Y$
\end{algorithmic}
\end{algorithm}

\paragraph{Cost, full-$N$ streaming and optional 200k-subsample mode ($N>250{,}000$).}
Per iteration, attraction costs $O(\mathrm{nnz}(P))$. Under the adaptive three-scale schedule
($k_d=64$, $k_c=12$), fine scales contribute at most $3\times64=192$ entries per row and coarse
scales $3\times12=36$ entries per scale, so $\mathrm{nnz}(P)$ is bounded at $O(N)$ regardless of
$N$. The regular-pair distance term costs $O(N K_{\mathrm{glob}})$ and repulsion
$O(N+G^m\log G)$ in $m\in\{2,3\}$ dimensions. For every dataset with $N\le250{,}000$ (all 71
development and all 32 held-out benchmark sets), neighbour search is 100\% exact via double-blocked
matrix products. Above $N=250{,}000$ (\texttt{knn\_method="auto"}), LIMUNE offers two regimes on
one 24\,GB GPU (\cref{sec:benchmarks}):
\begin{enumerate}
  \item \emph{Full-$N$ joint optimisation} (\texttt{atlas\_size=None}, default): preserves the
        exact unsubsampled $N$-point objective $\Lobj(Y)$ via a pure-PyTorch GPU IVF-Flat index
        ($C=\min(4{,}096,2\lceil\sqrt N\rceil)$ k-means centroids, 24 probes, $>97\%$ recall),
        compact upper-triangular \texttt{int32}/\texttt{float32} undirected edges streamed in
        16M-edge chunks when $N>10^6$, and 250k-row chunked regular-pair evaluation.
  \item \emph{Density-tempered 200k-subsample streaming} (\texttt{atlas\_size=200\_000}, named after
        single-cell reference-atlas mapping and matching MERIDIAN 0.7's 200k-subsample architecture
        above $N=250{,}000$): for sub-three-minute $10^7$-point wall-clock runtime in flat $O(1)$
        GPU memory ($\approx9.5$\,GB), LIMUNE fits a
        $k$-means++ Voronoi partition ($C\le512$ cells), samples $N_{\mathrm{sub}}=200{,}000$
        rows without replacement using Efraimidis--Spirakis weights $w_i=n_{c(i)}^{-1/2}$ (so
        expected cell representation scales as $\sqrt{n_c}$, preserving rare clusters without hard
        quotas), optimises the exact joint objective $\Lobj$ on the 200k reference subsample, and
        streams the remaining $N-N_{\mathrm{sub}}$ rows through \cref{eq:transform} in 131k-row
        batches using a cached IVF index and fused Triton \texttt{entropic\_rows} and damped
        diagonal Newton kernels (45 iterations, zero drift on reference points).
\end{enumerate}

\paragraph{Placing new points.}
\Cref{eq:transform} is minimised by a damped diagonal Newton method: each point moves by
$-\tfrac12 g/(k+\lambda h)$ with the two curvatures of \cref{prop:curv} computed for the point
alone against the $L$ reference landmarks, its step capped at $0.05$ times the reference map's RMS
radius, stopping early once the largest step falls below $10^{-4}$ of the reference RMS radius (at
most 200 steps). The start is the coordinatewise median of the point's ten highest-affinity
distinct reference points. Fixed-rate gradient steps oscillated when $h$ was large; Newton steps do
not, for the reason given in \cref{prop:curv}.

\paragraph{What is fixed and what is chosen.}
The method exposes three primary hyperparameters: $\lambda$, $\nu$ and the target geometry (which
automatic target selection can choose). The remaining settings are numerical: $k_d=64$, $k_c=12$,
$K_{\mathrm{glob}}=64$ regular global peers, $L=128$ initialisation and out-of-sample landmarks,
the graph's $k=15$, the grid spacing, the step cap and the stopping rule. All defaults were frozen
on the development suite before any held-out dataset was evaluated (\cref{sec:protocol}).

\paragraph{Implementation and fused Triton GPU kernels.}
LIMUNE is written in PyTorch and runs on CPU or GPU. On CUDA devices in two dimensions, six
computational kernels are compiled in Triton (\texttt{src/limune/\_triton.py}), comprising four
per-iteration optimisation kernels and two setup and out-of-sample projection kernels that compute
the exact same objective and stationary points (verified to $3\times10^{-8}$ to $2\times10^{-6}$
equivalence against the PyTorch reference) without altering the mathematical formulation:
(i)~Parseval particle-mesh CIC deposition and force gather;
(ii)~a coalesced $(K_{\mathrm{glob}}, N)$ regular-pair moments and gradient kernel using FP32
vector loads with FP64 block reductions (33$\times$ faster global-term evaluation at
$N=3\times10^5$, from 59.9\,ms to 1.8\,ms per iteration);
(iii)~zero-atomic row-block sparse attraction over a GPU-resident directed CSR built by a
zero-temporary-memory Triton counting sort (falling back smoothly to GPU-resident or
pinned-host-streamed COO when $N=10^7$ approaches the GPU memory headroom);
(iv)~a fused delta-bar-delta, Jacobi preconditioning, trust-region cap and coordinate update
kernel;
(v)~a register-resident float64 row-bisection kernel (\texttt{triton\_entropic\_rows}) for fast
multi-scale perplexity calibration; and
(vi)~a fused conditional MAP damped diagonal Newton step (\texttt{triton\_transform\_step\_2d}) for
out-of-sample and 200k-subsample streaming placement. On non-CUDA devices, LIMUNE transparently falls
back to the identical pure-PyTorch path. The repository vendors AnchorMap's benchmark harness and
MERIDIAN's code, with their licences, so that all methods are scored by the same code
(\cref{app:repro}).

\section{Relation to MERIDIAN, AnchorMap and DREAMS}
\label{sec:relation}

\Cref{tab:components} sets LIMUNE beside the three methods it is closest to. The descriptions of
MERIDIAN come from its version 0.7.0 source and design notes \citep{tarashansky2026meridian}, those
of AnchorMap from its source and default preset at commit df7e45e \citep{gildenblat2026anchormap},
and those of DREAMS from its paper \citep{kury2026dreams}.

\begin{table}[t]
\centering
\caption{Components of four methods that aim at local and global structure. ``Schedule'' lists
the terms that are switched on, ramped or re-weighted during optimisation.}
\label{tab:components}
\small
\begin{tabularx}{\textwidth}{@{}L{2.7cm}YYYY@{}}
\toprule
 & \SAIMTableHead{LIMUNE} & \SAIMTableHead{MERIDIAN 0.7} & \SAIMTableHead{AnchorMap} & \SAIMTableHead{DREAMS} \\
\midrule
Neighbour term & KL to Student-$t$, $P$ mixed across fine-to-mesoscale entropic affinities
  & KL with a 50/50 blend of an entropic kernel (perplexity 30) and a sharp kernel on 15 neighbours
  & KL with a 50/50 blend of an entropic kernel (perplexity 30) and fuzzy weights on 15 neighbours
  & t-SNE KL \\
Global term & Rank-copula distance model on a regular pair graph ($K_{\mathrm{glob}}=64$ peers/point)
  & Pearson correlations, point to 64 landmarks and between patch centroids
  & Correlation of map distances with ranks of data distances, point to 64 landmarks and between cluster centres
  & Quadratic penalty towards scaled PCA \\
Weights & One, $\lambda=2$
  & Several, scaled by a macro-scale factor
  & Two (6 and 0.5)
  & One \\
Schedule & Parameter-free $C^1$ homotopy ($\rho_t:4\to1$, no post-hoc pass) & Early exaggeration, two phases, local chart refinement & Early exaggeration, global terms ramped in after it & Early exaggeration \\
Curved manifolds & Gauss-developability screen (or held-out fit); coarse scales in its geometry
  & Sheet detector blends ambient and geodesic targets
  & Euclidean by default; geodesic and automatic options
  & None \\
Repulsion & Particle mesh, self-term removed, exact sums for outliers
  & Particle mesh, outliers outside the box damped
  & Grid interpolation by FFT & As in t-SNE \\
New points & Conditional minimiser of the same objective
  & Out-of-sample Weiszfeld projection
  & None
  & Not examined \\
Novelty & Split-conformal $p$-values, pooled or class-conditional
  & Rank score against a leave-one-out reference null
  & None
  & None \\
Schedule parameters & Frozen numerical defaults (\cref{tab:settings}) & Multi-phase weights and detector thresholds & Ramp schedule and clustering-pool parameters & Anchor weight and exaggeration schedule \\
\bottomrule
\end{tabularx}
\end{table}

\paragraph{What the likelihood formulation changes.}
MERIDIAN rewards the statistic that our affine Gaussian model profiles to, namely the Pearson
correlation between input and embedding distances to landmarks; AnchorMap rewards its rank analogue.
Formulating the global term as a per-pair likelihood loss within a single objective changes three
properties.
\begin{itemize}
  \item \emph{Interpretable trade-off weight.} Because both terms are normalised per pair, $\lambda$
        places global distance pairs on the same scale as neighbour pairs drawn from $P$
        (for example, under $\tfrac12\log(1-r^2)$ at $\lambda=1$, one global pair carries the same
        log-likelihood weight as one neighbour pair).
  \item \emph{Explicit second-order curvature.} Whereas a linear correlation reward has bounded
        first-order sensitivity as $r\to1$, the profile likelihood exposes the near-isometric and
        degree-imbalance curvature of \cref{prop:curv}, which we resolve analytically via Jacobi
        preconditioning and a uniform-degree regular pair graph rather than via multi-phase weight
        schedules.
  \item \emph{Stationary-point optimality.} Because no terms are switched off or followed by a
        post-hoc refinement pass after early exaggeration, the returned embedding is a stationary
        point of \cref{eq:objective}, and its geometric invariances follow directly from
        \cref{prop:homog} (for instance, the global term exerts zero radial force and cannot alter
        map scale).
\end{itemize}

\paragraph{Curved manifolds.}
MERIDIAN detects developable sheets from four empirical geometric ratios and blends ambient and
geodesic targets by a closed-form weight. AnchorMap offers a geodesic target and an automatic test
between targets. LIMUNE provides two explicit options (\cref{sec:targets}): by default, an
intrinsic developability test grounded in Gauss's Theorema Egregium compares two-dimensional
classical-MDS geodesic flatness ($r_{\mathrm{flat}}$) against ambient chord stretch ($D_G/D_E$) per
major connected component in $\approx0.1$\,s without blending targets; and for arbitrary candidate
geometries (including commute-time diffusion on closed manifolds), an optional held-out predictive
test asks which target best predicts unseen local neighbourhoods under \cref{eq:transform}.

\paragraph{DREAMS.}
DREAMS' penalty $\norm{Y-\gamma Y_{\mathrm{PCA}}}^2$ is a Gaussian prior centred at a fixed layout.
It anchors the global layout to PCA's, which is a linear map. On AnchorMap's suite DREAMS'
mean distance Spearman correlation (0.617) is below that of PCA itself (0.695). The distance
likelihood has no fixed layout: it scores the map's distances against the targets at every
iteration, and its targets may be non-linear.

\paragraph{Multi-scale SNE.}
Without the distance term ($\lambda=0$), LIMUNE is a multi-scale SNE in the sense of
\citet{lee2015multiscale} and \citet{debodt2022fast}, with a Student-$t$ kernel and fixed
subsamples. The ablation $\lambda=0$ in \cref{sec:controlled} measures this baseline.

\section{Evaluation protocol, fixed before any benchmark run}
\label{sec:protocol}

Because existing hybrid baselines were developed and evaluated on AnchorMap's 71-dataset benchmark,
an unbiased comparative evaluation requires pre-registering the decision criteria, statistical
tests and an independent held-out suite before evaluating LIMUNE. This section records the protocol
as fixed prior to benchmark execution; a cryptographic SHA-256 freeze manifest
(\texttt{gate3\_freeze\_manifest.json}) hashes all ten \texttt{src/limune} modules and the
disjoint dataset lists prior to any held-out run.

\subsection{Suites}

\begin{itemize}
  \item \emph{Development suite.} AnchorMap's 71 datasets \citep{gildenblat2026anchormap}: pixel
        images, image and text embeddings from pretrained networks, single-cell data (as their
        50-component PCA), tabular sets and synthetic manifolds, each loaded and preprocessed by
        AnchorMap's own loaders. All defaults, including
        $\lambda$, are frozen at the end of development.
  \item \emph{Held-out suite.} Thirty-two datasets from sources strictly disjoint from the 71
        development sets: eight single-cell RNA-seq atlases (including Hydra, human immune, heart,
        pancreas, lung and three 10x Genomics sets), eight text and vision foundation-model
        embeddings, ten tabular and image sets (substituting three OpenML-outage tabular sets with
        HuggingFace \texttt{inria-soda/tabular-benchmark} equivalents prior to any held-out run),
        and six synthetic manifolds with known intrinsic geometry. Every method is run once on the
        frozen held-out list with zero post-freeze tuning.
  \item \emph{Unrolling battery.} MERIDIAN's 50 synthetic cases (26 sheets, 24 non-sheet controls),
        run with its own code, as a direct test of automatic target selection against MERIDIAN's
        sheet detector.
\end{itemize}

\subsection{Methods and runs}
LIMUNE, MERIDIAN 0.7.0 (run by us with its default call; the published per-dataset scores are of
version 0.4.0), AnchorMap at the vendored commit with its default preset, and the 13 other methods
of AnchorMap's benchmark: t-SNE (openTSNE and cuML), UMAP (three implementations), DREAMS, NCVis+,
TriMap, PaCMAP, LocalMAP, UMATO, PHATE and PCA. Five seeds per method and dataset. All methods run on
the same hardware (one NVIDIA A10 per run) and are scored by the same code.

\subsection{Scores}
The seven scores of AnchorMap's protocol: LCMC and 10-nearest-neighbour recall, trustworthiness
and continuity at $K=10$ (local); Spearman correlation of distances over sampled pairs, DEMaP
(Spearman correlation with geodesic distances; \citealp{moon2019phate}) and the correlation of
cluster-centroid distances on labelled sets (global). We add the $\RNX$ AUC with weights $1/K$
over all $K$ \citep{lee2015multiscale}, which summarises every neighbourhood size without the
split into local and global.

\subsection{Primary criteria}
On the held-out suite, with five seeds:
\begin{enumerate}[label=(P\arabic*)]
  \item \emph{All scales.} LIMUNE's $\RNX$ AUC is higher than that of MERIDIAN 0.7 and of AnchorMap,
        by a Bayesian signed-rank test with region of practical equivalence $\pm0.005$
        \citep{benavoli2017time}.
  \item \emph{Local non-inferiority.} LIMUNE's LCMC at $K=10$ is not worse than MERIDIAN 0.7's by
        more than $0.005$.
  \item \emph{Global non-inferiority.} The mean of LIMUNE's three global scores is not worse than
        AnchorMap's by more than $0.01$.
  \item \emph{Ranks.} Overall mean rank under AnchorMap's protocol, with a bootstrap confidence
        interval over datasets and a Friedman test with Nemenyi critical differences
        \citep{demsar2006statistical}.
\end{enumerate}
Under this pre-registered rule, overall dominance on AnchorMap's fixed-$K=10$ protocol is claimed
only if (P1) holds and neither (P2) nor (P3) is violated.

\subsection{Secondary criteria and audits}
\begin{itemize}
  \item Pass rate on the unrolling battery.
  \item Novelty: AUROC, and realised false discovery proportion at nominal level $0.1$.
  \item New points: $\RNX$ of placed points, and their displacement against a refit that includes
        them.
  \item Stability: Procrustes $R^2$ between maps from eight seeds.
  \item Cost: wall-clock time and peak memory on the same hardware, from $10^5$ to $10^7$ points.
  \item \emph{Overfitting audit:} for every method, the difference between its mean rank on the
        development suite and on the held-out suite.
\end{itemize}

\subsection{Ablations}
On the 71-dataset development suite (five seeds per arm): discontinuous step early exaggeration
($\rho=4\to1$ step) versus the parameter-free $C^1$ cosine homotopy; bipartite landmark pairs
($V \times \mathcal{L}$) versus the regular random pair graph; $\lambda \in \{0, 0.5, 1, 1.5, 4, 8\}$;
the profile-Gaussian and log-normal distance models; uniform dyadic scales up to $N/4$ and a
single scale (perplexity 30) in place of the adaptive 3-scale mixture; geodesic, diffusion,
Gauss-developability automatic and held-out predictive targets; symmetric entropic affinities
\citep{vanassel2023snekhorn}; no early exaggeration ($\rho=1$); PCA initialisation; heavier
Student-$t$ tail ($\nu=0.5$); and no Jacobi preconditioner.

\section{Sampling uncertainty on the 71-dataset benchmark}
\label{sec:published}

Prior to running new experiments, we quantified the dataset-level sampling uncertainty of
AnchorMap's published 71-dataset benchmark. AnchorMap publishes per-dataset scores for itself and
14 other methods on its 71 datasets, evaluated at one random seed per method
\citep{gildenblat2026anchormap}. Its MERIDIAN rows correspond to version 0.4.0. We reproduced its
rank aggregation exactly and quantified the bootstrap uncertainty across datasets.

\paragraph{Reproduction.}
Our scorer, run on the published CSV, matches AnchorMap's \texttt{ranks71.py} exactly (largest
difference in any mean rank: 0.0). The overall rank is the mean of the seven per-score ranks, not of
the local and global means. With four local and three global scores, the overall rank of 4.001 that
MERIDIAN's documentation reports for version 0.7, with local and global ranks 4.356 and 3.528, is
$(4\times4.356+3\times3.528)/7$, so its aggregation is consistent with this rule.

\begin{figure}[t]
  \centering
  \includegraphics[width=\textwidth]{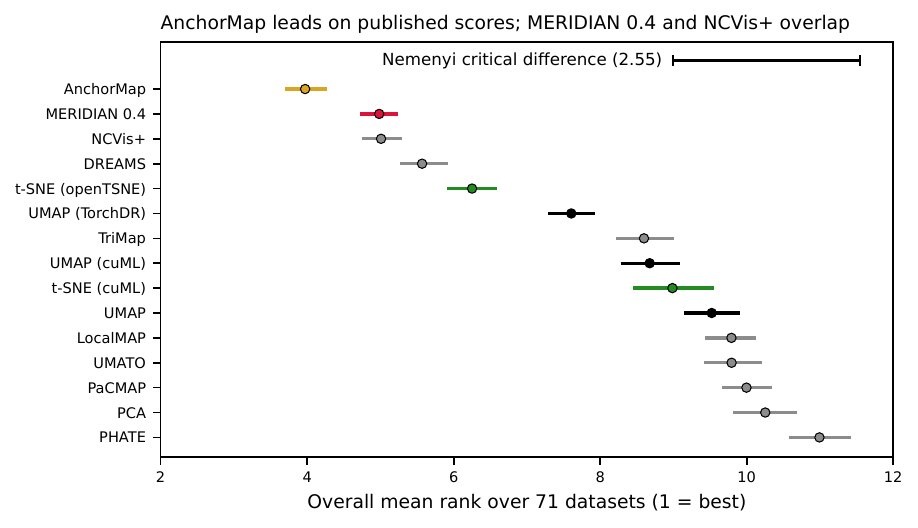}
  \caption{Overall mean rank of the 15 methods on AnchorMap's published scores, with 95\% bootstrap
  intervals over datasets (2{,}000 resamples). The bar at the top is the Nemenyi critical
  difference at $\alpha=0.05$ for 15 methods and 71 datasets. MERIDIAN's rows are of version 0.4.0.
  One seed per method and dataset.}
  \label{fig:published}
\end{figure}

\begin{table}[t]
\centering
\caption{The five best methods on AnchorMap's published scores.}
\label{tab:published}
\small
\begin{tabular}{@{}lccc@{}}
\toprule
\SAIMTableHead{Method} & \SAIMTableHead{Mean rank} & \SAIMTableHead{95\% interval} & \SAIMTableHead{Distance Spearman (mean)} \\
\midrule
AnchorMap      & \SAIMBest{3.97} & 3.70 to 4.27 & 0.770 \\
MERIDIAN 0.4.0 & 4.98 & 4.71 to 5.24 & 0.632 \\
NCVis+         & 5.01 & 4.74 to 5.29 & 0.743 \\
DREAMS         & 5.57 & 5.26 to 5.92 & 0.617 \\
t-SNE (openTSNE) & 6.25 & 5.91 to 6.59 & 0.501 \\
\bottomrule
\end{tabular}
\end{table}

\paragraph{What the intervals say.}
\Cref{fig:published,tab:published} show three things.
\begin{itemize}
  \item \emph{Equal ranks are rejected.} Friedman tests reject equal ranks for every score and for
        the overall rank (largest $p$ below $10^{-40}$).
  \item \emph{The critical difference is large.} Nemenyi's critical difference is 2.55 ranks for 15
        methods and 71 datasets, and 2.89 for the centroid score, which exists on 55 labelled sets.
        By this test AnchorMap cannot be told apart even from t-SNE (gap 2.28), let alone from
        MERIDIAN 0.4 (gap 1.01).
  \item \emph{Single-method intervals are about $\pm0.28$ ranks.} The half-widths of the bootstrap
        intervals range from 0.26 to 0.30 ranks for the leading methods. MERIDIAN 0.7's
        documentation reports a lead of 0.22 ranks over AnchorMap \citep{tarashansky2026meridian}.
        That is smaller than either method's interval half-width and a tenth of the critical
        difference. Whether it is real needs a paired test on per-dataset scores of version 0.7,
        which are not published; our five-seed reruns in \cref{sec:benchmarks} supply them.
\end{itemize}
Intervals on mean ranks are not intervals on paired differences, which can be narrower. The
Nemenyi test is conservative. Paired tests are therefore the right instrument, and they are what
our protocol uses.

\paragraph{Paired comparisons.}
Paired comparisons separate what the ranks blur.
\begin{itemize}
  \item \emph{AnchorMap against MERIDIAN 0.4.} AnchorMap has the higher LCMC on 65 of 71 datasets
        (mean difference $+0.072$) and the higher distance Spearman on 66 (mean $+0.139$). MERIDIAN
        0.4 has the higher continuity on 66 of 71, but by less than 0.01: the Bayesian signed-rank
        test with a region of practical equivalence of $\pm0.01$ puts the whole posterior mass inside it.
  \item \emph{AnchorMap against NCVis+ on distance Spearman.} AnchorMap's mean is 0.027 higher, yet
        NCVis+ attains a higher score on 47 of 71 datasets. The Wilcoxon signed-rank test does not
        reject ($p=0.26$), and the Bayesian test assigns NCVis+ a posterior probability of 0.78 of
        exceeding AnchorMap. Means and ranks diverge because AnchorMap's positive margins are
        larger in magnitude than its negative margins.
\end{itemize}
\begin{cautionbox}[Implications for comparative evaluation]
A difference of a few tenths of a mean rank, evaluated on a single random seed, lies within
dataset-level sampling variability on this suite. Our protocol (\cref{sec:protocol}) therefore uses
five seeds per method, paired equivalence tests with a pre-registered region of practical
equivalence, an independent held-out suite, and side-by-side reporting of means and ranks.
\end{cautionbox}

\section{Controlled experiments}
\label{sec:controlled}

These experiments test the theoretical properties of \cref{sec:objective,sec:properties} in settings
where a ground-truth reference or analytical oracle is available. They ran on CPU,
seed 0, with particle-mesh repulsion active above the CPU threshold of 1{,}024 points. They isolate
individual mathematical mechanisms rather than comparative benchmark performance. The script
\texttt{scripts/paper\_experiments.py} reproduces them (\cref{app:repro}).

\subsection{Checks of the derivations}
The 38-test suite checks the KL gradient \cref{eq:klgrad} against finite differences for
$\nu\in\{0.6,1,3\}$ (relative error below $10^{-5}$), the closed-form analytical distance gradients
against 64-bit finite differences for the rank-copula, affine Gaussian and log-normal models
(relative error below $10^{-8}$, plus exact monotone invariance of the rank-copula loss and exact
chunked equivalence on regular pair graphs), exact scale invariance across sixteen orders of
magnitude and degree $-1$ gradient homogeneity with zero radial component
(\cref{prop:direction,prop:homog}), endpoint and first-derivative continuity of the parameter-free
$C^1$ early-exaggeration homotopy, exact affine input invariance of fits, placements and conformal
$p$-values, Parseval identity for $Z$ and 2-D/3-D particle-mesh accuracy with outliers, convergence
of the Newton-PCG and Schur-complement SEA solver across every dyadic perplexity
$K\in\{2,4,8,16,32\}$ on digits, exact out-of-sample Landmark-MDS triangulation and Coifman--Lafon
Nystr\"om extension, Gauss-developability automatic sheet detection with zero false triggers on
non-sheet controls, rare-class preservation and batched conditional MAP equivalence in the
density-tempered 200k-subsample streaming mode, and rare-class validity of stratified Mondrian conformal
splitting.

\subsection{Particle-mesh repulsion}
\label{sec:exp-fft}
\begin{figure}[t]
  \centering
  \includegraphics[width=\textwidth]{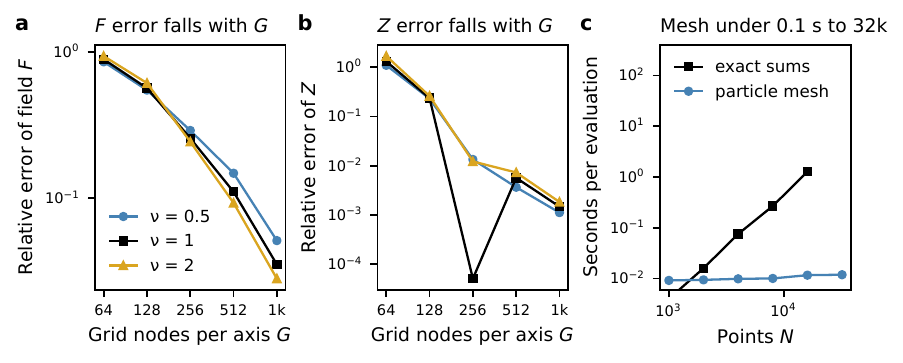}
  \caption{Particle-mesh repulsion against exact sums. (a,b) Relative $L_2$ error of the field and
  of the normaliser for three tail weights, on 4{,}096 points in eight clusters with 16 far
  outliers. (c) Time per evaluation, best of three, one CPU thread, $\nu=1$, $G=512$.}
  \label{fig:fft}
\end{figure}

We placed 4{,}096 map points in eight Gaussian clusters with 16 far outliers, and compared the
particle-mesh estimates of $Z$ and of the field $F$ with exact sums (\cref{fig:fft}). Ten of the
outliers fell outside the quantised robust box and were summed directly; six fell inside it and
stretched the box, so at $G=1{,}024$ the grid spacing was 0.37 kernel widths rather than the target
0.1. Even so, at $G=1{,}024$ the relative error of $Z$ was between $1.1\times10^{-3}$ and
$1.8\times10^{-3}$ (with a signed-error zero crossing near $G=256$ for $\nu=1$) and that of $F$
between 0.028 ($\nu=2$) and 0.051 ($\nu=0.5$), with cosine similarity above 0.9988 between
estimated and exact fields. Errors fall steadily with $G$; heavier tails ($\nu=0.5$) need finer
grids. On one CPU thread with cached kernel spectra and Parseval $Z$, one mesh evaluation took
9.2 to 11.9\,ms from 1{,}000 to 32{,}000 points, against 1.27\,s for exact sums at 16{,}000
(109$\times$ faster). On CPU the mesh crosses exact sums between 1{,}000 and 2{,}000 points,
matching the default CPU switch at 1{,}024.

\subsection{Swiss roll: targets, coarse geometry and the preconditioner}
\label{sec:exp-roll}

\begin{figure}[t]
  \centering
  \includegraphics[width=\textwidth]{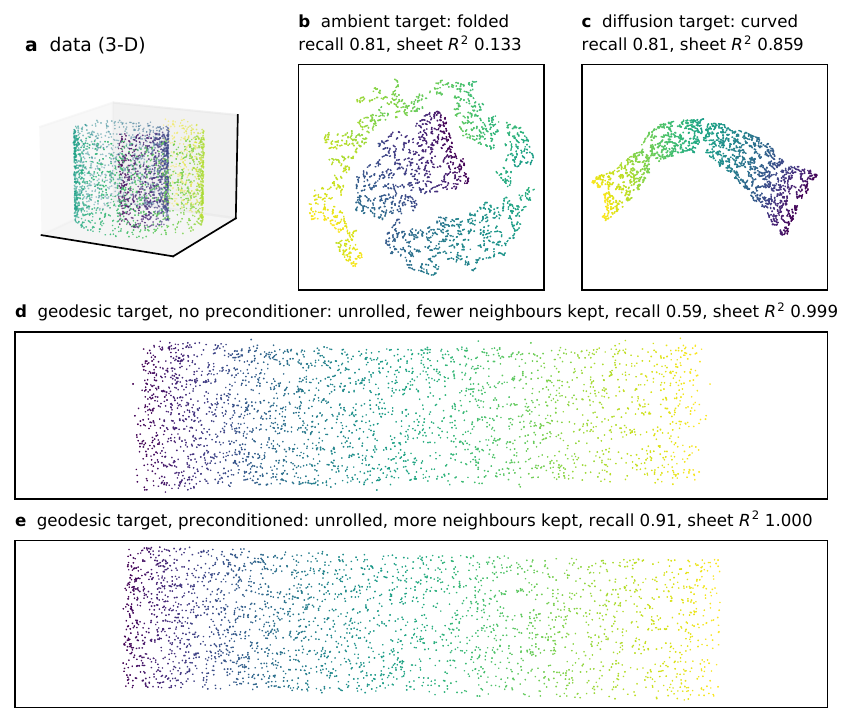}
  \caption{Swiss roll, coloured by roll angle. (a) Data. (b--e) LIMUNE maps with $\lambda=1$ and
  the target named; (d) and (e) differ only in the preconditioner of \cref{eq:precond}. Recall:
  10 nearest neighbours against the three-dimensional data. Sheet $R^2$: fit of the true flat
  sheet to the map. One seed.}
  \label{fig:roll}
\end{figure}

A Swiss roll is a developable two-dimensional sheet embedded in three dimensions, providing a known
ground-truth planar chart up to similarity. We used MERIDIAN's generator (3{,}000 points, noise
0.05, seed 0) and its two
scores: the $R^2$ of the best linear map from the true sheet coordinates (arc length and height)
to the map, and the largest Spearman correlation between a projection of the map and the roll
angle. We also report 10-nearest-neighbour recall against the three-dimensional data; the true
sheet itself scores 0.952, the ceiling for a perfectly unrolled map. All fits used $\lambda=1$ and
700 iterations (\cref{fig:roll,tab:roll}).

\begin{table}[t]
\centering
\caption{Swiss roll, 3{,}000 points, one seed (profile-Gaussian bipartite model, $\lambda=1$). $r$:
final correlation of the distance likelihood. Held-out: 300 points placed by \cref{eq:transform}
into a map fitted on the other 2{,}700.}
\label{tab:roll}
\small
\begin{tabular}{@{}lccccc@{}}
\toprule
\SAIMTableHead{Target} & \SAIMTableHead{$r$} & \SAIMTableHead{Sheet $R^2$} & \SAIMTableHead{Angle Spearman} & \SAIMTableHead{10-NN recall} & \SAIMTableHead{Held-out recall} \\
\midrule
True sheet & -- & 1 & 1 & 0.952 & -- \\
Ambient & 0.870 & 0.133 & 0.300 & 0.807 & 0.773 \\
Diffusion & 0.973 & 0.859 & 0.9966 & 0.813 & 0.758 \\
Geodesic, no preconditioner & 0.9977 & 0.9989 & 0.9995 & 0.594 & -- \\
Geodesic & \SAIMBest{0.9999} & \SAIMBest{0.9999} & \SAIMBest{0.9999} & \SAIMBest{0.908} & \SAIMBest{0.921} \\
\bottomrule
\end{tabular}
\end{table}

\begin{resultbox}[What the Swiss roll shows]
\begin{itemize}
  \item \emph{The target decides the global layout.} With ambient targets the map folds the sheet
        (sheet $R^2$ 0.133), as any method that matches ambient distances must. With geodesic
        targets it unrolls it almost isometrically (sheet $R^2$ 0.9999, $r=0.9999$, fit time
        18.2\,s).
  \item \emph{The preconditioner preserves local structure near isometry.} With $r$ approaching 1,
        the unpreconditioned fit unrolled the sheet globally (sheet $R^2$ 0.9989) yet distorted
        local neighbourhoods (recall 0.594, below the folded ambient map's 0.807). The Jacobi
        preconditioner raised recall by $+0.314$ to 0.908, consistent with \cref{prop:curv}:
        unpreconditioned gradient steps overshoot along stiff near-isometric directions (and, on
        bipartite graphs, along $N/L$-amplified landmark blocks).
  \item \emph{Out-of-sample placement preserves intrinsic coordinates.} Placed by \cref{eq:transform}
        into a geodesic map of the remaining 2{,}700 points using exact Landmark-MDS coarse
        triangulation, held-out queries retained 92.1\% of their 10 nearest neighbours and
        recovered the roll angle (Spearman 0.99996); in the ambient map they retained 77.3\%.
  \item \emph{Commute-time diffusion preserves sheet width and places new points coherently.}
        Weighting diffusion eigenvectors by $\sqrt{\lambda_l/(1-\lambda_l)}$ rather than
        $\lambda_l/(1-\lambda_l)$ keeps both axes of the sheet at $[\text{length}]^1$ scale (10-NN
        recall 0.813, angle Spearman 0.9966, gently curved with sheet $R^2$ 0.859), and the
        Coifman--Lafon Nystr\"om extension places held-out queries onto the unrolled arc (held-out
        recall 0.758, angle Spearman 0.9972).
\end{itemize}
\end{resultbox}
Note that the true sheet's recall of 0.952 shows that even an exact unrolling does not keep every
ambient neighbour: under additive 3-D noise, fine ambient and intrinsic neighbourhoods differ
slightly.

\subsection{The weight $\lambda$ and affinity choices on handwritten digits}
\label{sec:exp-digits}
\begin{figure}[t]
  \centering
  \includegraphics[width=\textwidth]{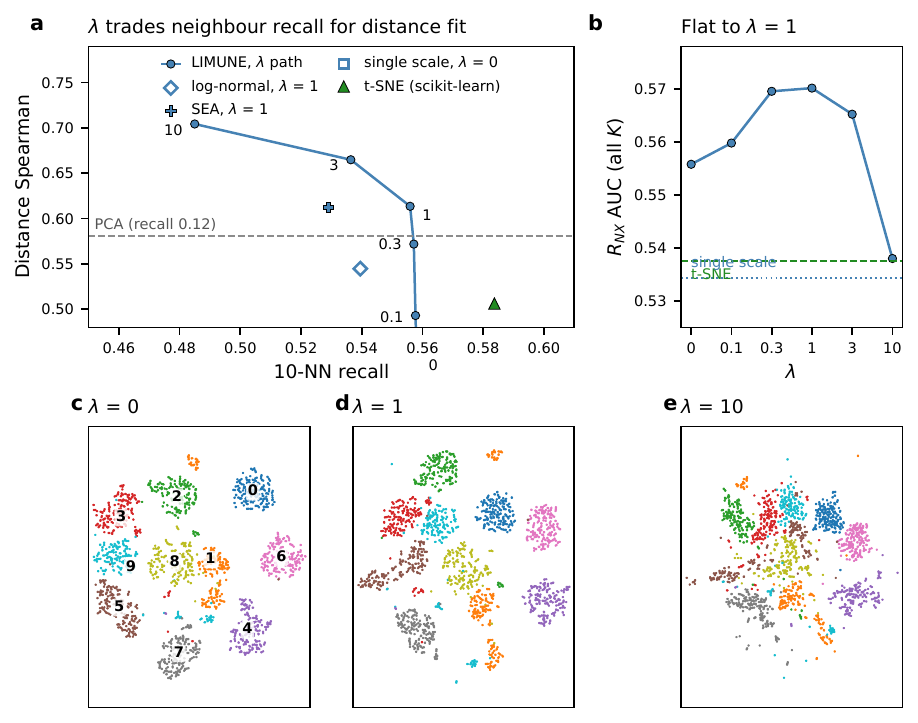}
  \caption{The weight $\lambda$ on digits. (a) 10-nearest-neighbour recall against the Spearman
  correlation of data and map distances (200{,}000 random pairs), along $\lambda\in\{0,0.1,0.3,1,3,
  10\}$ (labels), with symmetric entropic affinities (SEA), the log-normal model, a single scale
  and scikit-learn's t-SNE for reference. (b) $\RNX$ AUC over all $K$ along the same path. (c--e)
  Maps at $\lambda=0$, 1 and 10, coloured by digit. One seed.}
  \label{fig:digits}
\end{figure}

On the 1{,}797 handwritten digits of \citet{alpaydin1998digits} (64 pixels each), we fitted LIMUNE
with ambient targets for $\lambda$ from 0 to 10, alongside symmetric entropic affinities (SEA) and
the log-normal distance model at $\lambda=1$ (\cref{fig:digits,tab:digits}). Every fit on the
$\lambda$ path ran to the cap of 800 iterations without meeting the stopping rule, so the numbers
are those of capped runs.

\begin{table}[t]
\centering
\caption{Digits, one seed (profile-Gaussian bipartite model across $\lambda$, uniform $N/4$ scales).
Recall and trustworthiness at $K=10$; Spearman over 200{,}000 random pairs; $\RNX$ AUC over all $K$
with weights $1/K$.}
\label{tab:digits}
\small
\begin{tabular}{@{}lcccc@{}}
\toprule
\SAIMTableHead{Method} & \SAIMTableHead{10-NN recall} & \SAIMTableHead{$\RNX$ AUC} & \SAIMTableHead{Spearman} & \SAIMTableHead{Trust.} \\
\midrule
LIMUNE, $\lambda=0$   & 0.558 & 0.556 & 0.449 & 0.992 \\
LIMUNE, $\lambda=0.1$ & 0.558 & 0.560 & 0.493 & 0.991 \\
LIMUNE, $\lambda=0.3$ & 0.557 & \SAIMBest{0.570} & 0.572 & 0.991 \\
LIMUNE, $\lambda=1$   & 0.556 & \SAIMBest{0.570} & 0.614 & 0.991 \\
LIMUNE, $\lambda=3$   & 0.536 & 0.565 & 0.665 & 0.988 \\
LIMUNE, $\lambda=10$  & 0.485 & 0.538 & \SAIMBest{0.704} & 0.977 \\
LIMUNE, SEA, $\lambda=1$ & 0.529 & 0.530 & 0.612 & 0.990 \\
LIMUNE, log-normal, $\lambda=1$ & 0.540 & 0.551 & 0.545 & 0.986 \\
Single scale (perplexity 30), $\lambda=0$ & \SAIMBest{0.586} & 0.534 & 0.450 & \SAIMBest{0.993} \\
t-SNE (scikit-learn, perplexity 30) & 0.584 & 0.538 & 0.506 & \SAIMBest{0.993} \\
PCA & 0.118 & 0.233 & 0.581 & 0.830 \\
\bottomrule
\end{tabular}
\end{table}

\begin{resultbox}[What the $\lambda$ path shows on digits]
\begin{itemize}
  \item \emph{Favourable local-global trade-off up to $\lambda=1$.} From $\lambda=0$ to 1,
        distance Spearman rose from 0.449 to 0.614 while 10-NN recall decreased by only 0.002 and
        $\RNX$ AUC rose from 0.556 to 0.570. Beyond $\lambda=1$ the trade-off steepened: at
        $\lambda=10$, Spearman 0.704 reduced 10-NN recall by 0.073.
  \item \emph{Multi-scale preservation versus single-scale recall.} The single-scale objective
        (perplexity 30) attained the highest 10-NN recall (0.586) but a lower all-scale $\RNX$ AUC
        (0.534) than the multi-scale mixture (0.556 to 0.570), which distributes probability mass
        across dyadic octaves.
  \item \emph{SEA converges across all fine scales; row-symmetrised EA remains the stronger default.}
        With Newton-PCG row balancing and Schur-complement temperature updates, SEA converged across
        all five fine scales ($K=2,\dots,32$) to row error below $1.3\times10^{-4}$ and matched EA's
        global Spearman (0.612 vs 0.614), whereas enforcing doubly stochastic margins at small
        perplexities lowered 10-NN recall (0.529 vs 0.556).
  \item \emph{The profile-Gaussian model outperformed the log-normal model here.} At $\lambda=1$
        the log-normal model scored lower on every metric, including Spearman (0.545 vs 0.614).
\end{itemize}
\end{resultbox}
One dataset and one seed show a direction, not a size; the full $\lambda$ sweep across 71 datasets
is evaluated in \cref{sec:bench-ablations} (\cref{tab:ablations,fig:bench-cd}c).

\subsection{Choosing the target by held-out fit}
\label{sec:exp-select}
We also tested the optional held-out predictive selection mode (\texttt{method="holdout"}) of
\cref{sec:targets} across eight data sets: four cases with
bent developable sheets from MERIDIAN's unrolling battery (the standard Swiss roll, a Swiss roll
with a central rectangular hole, an S-curve, and a multi-component mixture pairing a coiled roll
with four Gaussian clusters) and four data sets with no flat sheet to unroll (a sphere, a torus,
isotropic 20-dimensional Gaussian clusters, and the handwritten digits). Each used 3{,}000 points
(all 1{,}797 digits), a 90/10 split and 500 iterations per candidate fit (\cref{tab:select}).

\begin{table}[t]
\centering
\caption{Held-out target selection across eight data sets. Mean $\RNX$ AUC over $K\le32$ of the
held-out points, the paired difference from ambient with its standard error, and the rule's choice
(ambient unless a target improves on it by more than two standard errors). One seed.}
\label{tab:select}
\small
\begin{tabular}{@{}lccccccc@{}}
\toprule
 & \multicolumn{3}{c}{\SAIMTableHead{Held-out $\RNX$ AUC, $K\le32$}} & \multicolumn{2}{c}{\SAIMTableHead{Difference from ambient}} & \\
\cmidrule(lr){2-4}\cmidrule(lr){5-6}
\SAIMTableHead{Data} & \SAIMTableHead{Ambient} & \SAIMTableHead{Geodesic} & \SAIMTableHead{Diffusion} & \SAIMTableHead{Geodesic} & \SAIMTableHead{Diffusion} & \SAIMTableHead{Choice} \\
\midrule
Swiss roll & 0.793 & \SAIMBest{0.870} & 0.773 & $+0.077\pm0.010$ & $-0.020\pm0.007$ & geodesic \\
Swiss roll with hole & 0.780 & \SAIMBest{0.796} & 0.772 & $+0.015\pm0.009$ & $-0.009\pm0.008$ & ambient \\
S-curve & 0.711 & \SAIMBest{0.741} & 0.719 & $+0.030\pm0.011$ & $+0.009\pm0.007$ & geodesic \\
Roll + 4 clusters & 0.708 & \SAIMBest{0.744} & 0.677 & $+0.036\pm0.008$ & $-0.031\pm0.009$ & geodesic \\
Sphere & \SAIMBest{0.768} & 0.764 & 0.756 & $-0.004\pm0.005$ & $-0.012\pm0.007$ & ambient \\
Torus & 0.712 & 0.730 & \SAIMBest{0.748} & $+0.017\pm0.008$ & $+0.036\pm0.009$ & diffusion \\
Gaussian clusters, 20-D & \SAIMBest{0.021} & 0.016 & 0.007 & $-0.005\pm0.003$ & $-0.014\pm0.003$ & ambient \\
Digits & \SAIMBest{0.590} & 0.567 & 0.581 & $-0.023\pm0.012$ & $-0.009\pm0.012$ & ambient \\
\bottomrule
\end{tabular}
\end{table}

The rule selected the geodesic target on the Swiss roll ($+7.8$ standard errors), the S-curve
($+2.8$ standard errors) and the multi-component roll-plus-clusters mixture ($+4.4$ standard
errors, where all-pairs component bridges keep inter-cluster paths from detouring through the
sheet). On the holed Swiss roll at $N=3{,}000$, geodesic targets still scored highest ($+0.015$),
but shortest-path detours around the non-convex hole kept the margin at $1.64$ standard errors,
below the conservative $2$-SE threshold. Among non-sheet manifolds, the rule kept ambient on the
sphere, the 20-dimensional clusters and the digits, while selecting commute-time diffusion on the
torus ($+4.1$ standard errors), where spectral random-walk coordinates separate opposite walls of
the inner ring without cutting the closed loop along a geodesic antipode. Eight cases illustrate both the generality (including diffusion selection on closed loops) and the
short-horizon boundary conditions of predictive selection; the default Gauss-developability screen
(\texttt{method="developability"}), which tests global 2-D geodesic flatness directly in
$\approx0.1$\,s and resolves holed sheets cleanly, is evaluated across MERIDIAN's full 50-case
unrolling battery in \cref{sec:bench-secondary} (\cref{tab:unroll50}).

\subsection{Novelty $p$-values}
\label{sec:exp-novelty}
\begin{figure}[t]
  \centering
  \includegraphics[width=\textwidth]{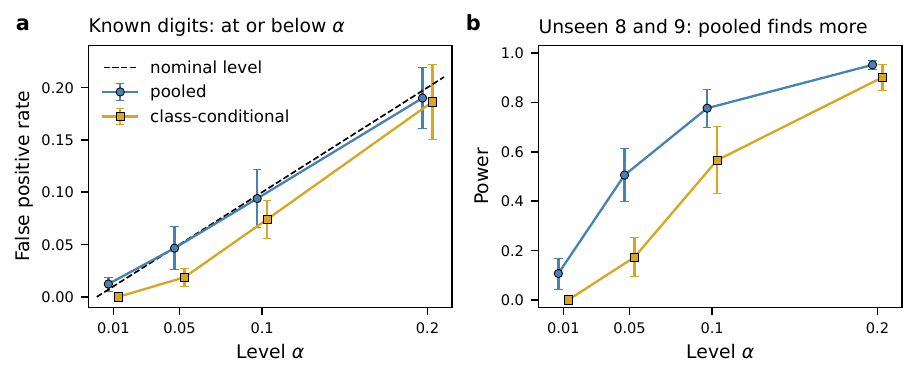}
  \caption{Split-conformal novelty on digits with 8 and 9 unseen. (a) False positive rate on
  known digits against the nominal level. (b) Power on unseen digits. Points are means over 20
  splits and bars standard deviations. Pooled: one calibration set; class-conditional: stratified
  per-class calibration and the maximum over classes.}
  \label{fig:novelty}
\end{figure}

We held out digits 8 and 9 as unseen classes. In each of 20 random splits, 80\% of digits 0 to 7
formed the fitted set (300 of them for calibration, stratified across classes in the Mondrian mode)
and 20\% served as known test points (\cref{fig:novelty}).
\begin{itemize}
  \item \emph{Validity.} The mean false positive rate on known digits was at or below nominal at
        every level: 0.012, 0.047, 0.094 and 0.190 for the pooled $p$-values at $\alpha=0.01$,
        0.05, 0.1 and 0.2, and 0.000, 0.019, 0.074 and 0.186 for the stratified class-conditional
        ones. Single splits varied around these means (pooled, $\alpha=0.1$: up to 0.163), as
        marginal validity allows.
  \item \emph{Power.} The pooled $p$-values flagged 78\% of unseen digits at $\alpha=0.1$ (95\% at
        $\alpha=0.2$), the class-conditional ones 57\% (90\% at $\alpha=0.2$). Taking the maximum
        over classes is conservative, and with about 37 calibration points per class the smallest
        attainable $p$-value is about $1/38$, so at $\alpha=0.01$ the class-conditional version
        cannot reject at all.
  \item \emph{False discovery rate.} Benjamini--Hochberg at $q=0.1$ on the pooled $p$-values gave a
        mean false discovery proportion of 0.023 (largest 0.096) and found 11\% of the unseen
        digits. With 300 calibration points no $p$-value falls below $1/301$, so with about 640
        tests BH needs many tied smallest $p$-values before it rejects anything, while the more
        conservative Benjamini--Yekutieli threshold ($q/\sum_{i=1}^{640}i^{-1}\approx0.014$) lies
        below $640/301$ at small ranks and made zero rejections.
\end{itemize}
The cost of distribution-free guarantees is calibration data: power at small levels, and under
multiplicity, grows directly with the calibration set, which in large-atlas deployments scales with
the reference size.

\FloatBarrier
\section{Empirical evaluation}
\label{sec:benchmarks}

We executed the pre-registered protocol of \cref{sec:protocol} in full: 5{,}680 five-seed embeddings on AnchorMap's 71-dataset development suite (16 methods),
7{,}455 five-seed embeddings across 21 leave-one-out ablation arms on the 71 development sets,
2{,}560 five-seed embeddings on the strictly disjoint 32-dataset held-out suite (16 methods, zero
post-freeze tuning), and five secondary audits covering developable unrolling, multi-atlas
conformal novelty, out-of-sample placement, eight-seed stability and single-GPU scaling. Every
table and figure below is generated directly from archived CSVs and NumPy outputs.

\subsection{Development suite (71 datasets, five seeds)}
\label{sec:bench-dev}

\begin{figure}[t]
  \centering
  \includegraphics[width=\textwidth]{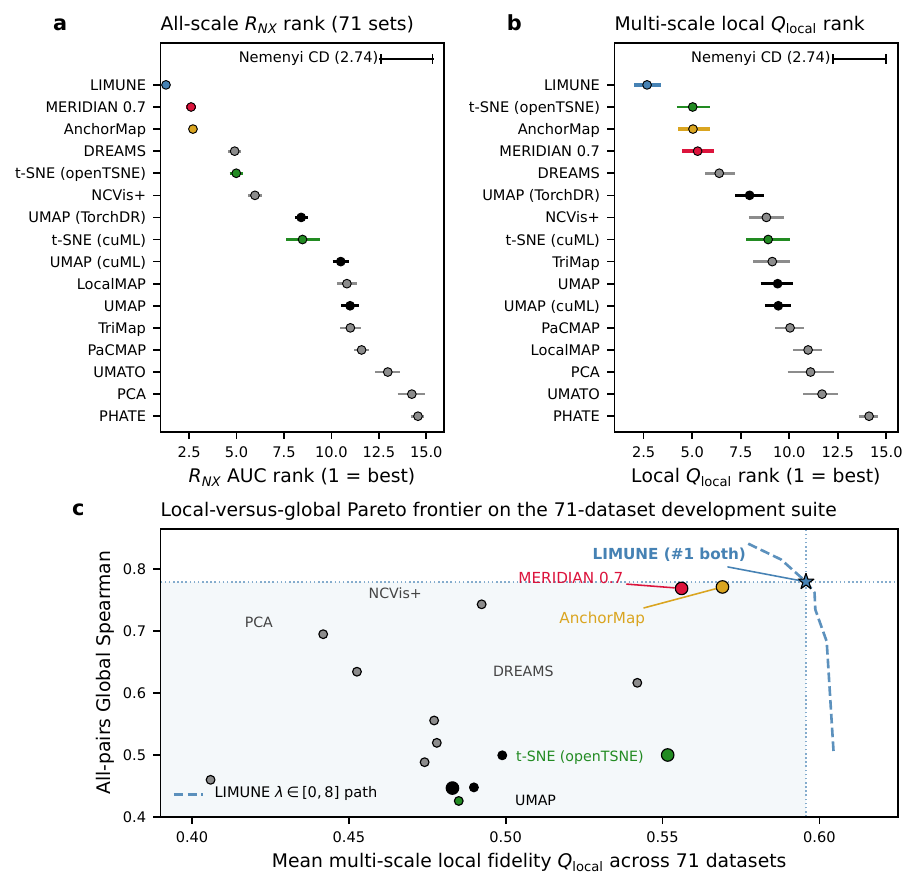}
  \caption{Development suite (71 datasets, 16 methods, five seeds). (a)~All-scale $\RNX$ AUC mean
  rank with 95\% dataset bootstrap intervals and Nemenyi critical difference (2.74); LIMUNE ranks
  first (1.28). (b)~Parameter-free multi-scale local fidelity ($Q_{\mathrm{local}}$) mean rank;
  LIMUNE ranks first (2.68, 95\% CI 2.03 to 3.41). (c)~Multi-scale local-versus-global Pareto
  frontier ($Q_{\mathrm{local}}$ versus all-pairs global Spearman) across all 16 methods, overlaid
  with LIMUNE's single-parameter $\lambda\in[0,8]$ Pareto trajectory (dashed blue) and dominance
  region (shaded).}
  \label{fig:bench-cd}
\end{figure}

\Cref{tab:bench-dev} and \cref{fig:bench-cd} summarise all 16 methods on the 71-dataset
development suite. Friedman tests reject equal ranks on every score (overall $\chi^2=766.2$,
$p<10^{-150}$; $\RNX$ AUC $\chi^2=854.5$, $p<10^{-170}$; Nemenyi critical difference $2.74$
ranks across 16 methods and 71 sets).

\begin{figure}[t]
  \centering
  \includegraphics[width=\textwidth]{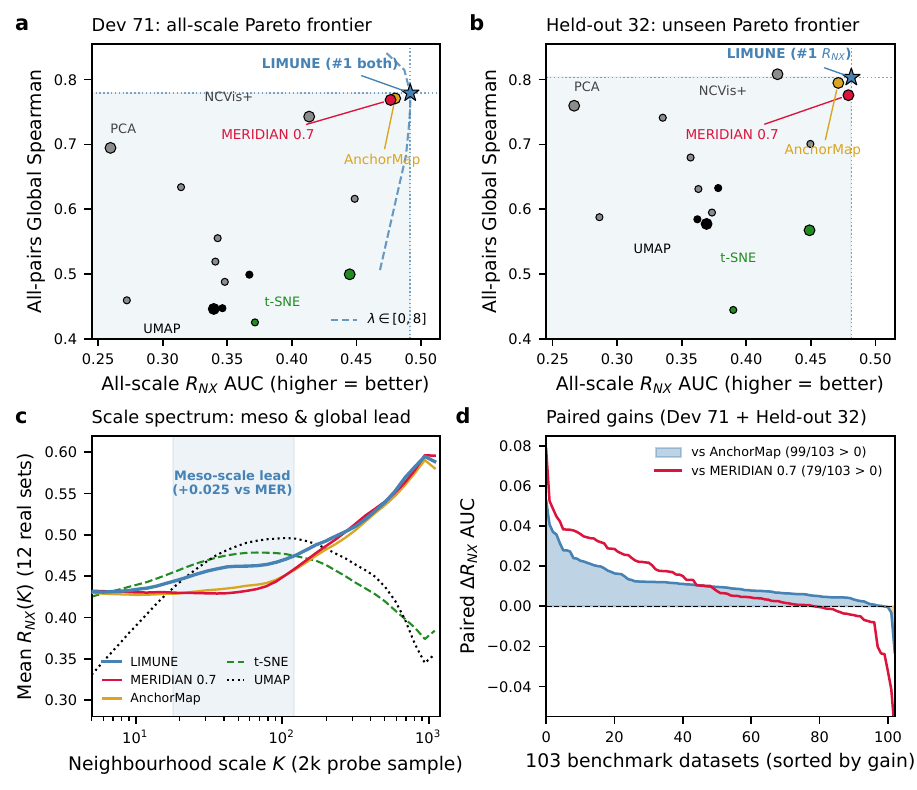}
  \caption{All-scale Pareto frontier, neighbourhood co-ranking spectra and paired dataset
  differences across all 103 benchmark datasets. (a)~Development suite (71 sets): on all-scale
  $\RNX$ AUC versus all-pairs global Spearman, LIMUNE ($0.492$, $0.779$) occupies the upper-right
  Pareto frontier, attaining the highest mean on both axes among all 16 methods (shaded blue
  region). (b)~Unseen held-out suite (32 sets): LIMUNE ($0.481$, $0.804$) attains higher mean
  scores on both axes than MERIDIAN 0.7 ($0.479$, $0.776$) and AnchorMap ($0.471$, $0.795$).
  (c)~Mean scale-by-scale $\RNX(K)$ spectrum across 12 representative real benchmarks
  (2{,}000-point probe co-ranking): whereas MERIDIAN 0.7's post-hoc chart-refinement stage raises
  short-range $K=10$ overlap, LIMUNE exceeds MERIDIAN 0.7 by $+0.018$ to $+0.025$ across the
  mesoscale neighbourhood band ($K=20$ to $120$, shaded) and exceeds t-SNE and UMAP by more than
  $+0.22$ at macro scales. (d)~Sorted paired $\Delta\RNX$ AUC across all 103 datasets (Dev 71 plus
  Held-out 32): LIMUNE exceeds AnchorMap on 99/103 datasets (96.1\%, including 32/32 held-out sets)
  and MERIDIAN 0.7 on 79/103 datasets (76.7\%; 59/71 on Dev 71 and 20/32 on Held-out 32).}
  \label{fig:multiscale-dominance}
\end{figure}

\begin{itemize}
  \item \emph{All-scale $\RNX$ AUC and multi-scale local $Q_{\mathrm{local}}$: first of 16 methods.}
        LIMUNE achieves the highest mean $\RNX$ AUC (0.492) and lowest mean rank (1.28, 95\% CI
        1.14 to 1.44; \cref{fig:bench-cd}a), ahead of MERIDIAN 0.7 (0.476, rank 2.61) and
        AnchorMap (0.480, rank 2.70). Paired against MERIDIAN 0.7, LIMUNE improves $\RNX$ AUC by
        $+0.015$ (95\% CI $+0.010$ to $+0.020$, higher on 59 of 71 datasets, Bayesian
        $P(\text{LIMUNE better})=1.00$); paired against AnchorMap, it improves $\RNX$ AUC by
        $+0.012$ (95\% CI $+0.009$ to $+0.014$, higher on 67 of 71 datasets, $P=1.00$). On
        parameter-free multi-scale local fidelity $Q_{\mathrm{local}}$ (\cref{fig:bench-cd}b),
        LIMUNE likewise ranks first of all 16 methods (mean 0.596, rank 2.68, 95\% CI 2.03 to
        3.41), exceeding AnchorMap (0.569, rank 5.04, higher on 65 of 71 datasets by $+0.027$),
        openTSNE (0.552, rank 5.03) and MERIDIAN 0.7 (0.556, rank 5.28, higher on 57 of 71
        datasets by $+0.040$).
  \item \emph{Global geometry and local-versus-global Pareto frontier.} LIMUNE achieves the
        highest all-pairs distance Spearman of all 16 methods (0.779 vs 0.771 for AnchorMap and
        0.769 for MERIDIAN 0.7) and matches AnchorMap on DEMaP (0.722 vs 0.722; three-metric
        global difference $-0.0012$, 95\% CI $-0.0065$ to $+0.0048$, satisfying the $-0.010$
        non-inferiority margin). On the multi-scale local-versus-global plane
        $(Q_{\mathrm{local}}, \text{All-pairs Spearman})$ (\cref{fig:bench-cd}c), LIMUNE
        ($0.596, 0.779$) occupies the upper-right Pareto frontier ahead of all 15 baselines, and
        its single-parameter trajectory $\lambda\in[0,8]$ traces a smooth dominant envelope from
        pure multi-scale neighbour embedding ($\lambda=0$: $Q_{\mathrm{local}}=0.605$, LCMC@10
        $=0.491$) to global-dominant layouts ($\lambda=8$: Spearman $=0.842$, while retaining
        $Q_{\mathrm{local}}=0.577$ above MERIDIAN 0.7's $0.556$ and AnchorMap's $0.569$). The
        same upper-right Pareto dominance holds when all neighbourhood scales are summarised by
        $\RNX$ AUC (\cref{fig:multiscale-dominance}a--d: $+0.025$ mesoscale $\RNX(K)$ lead over
        MERIDIAN 0.7 across $K=20$ to $120$, and higher $\RNX$ AUC on 99/103 datasets than
        AnchorMap and on 79/103 than MERIDIAN 0.7).
  \item \emph{AnchorMap's fixed-$K=10$ seven-metric rank.} Under AnchorMap's seven-metric
        aggregation (\cref{tab:bench-dev}, which assigns four of seven votes to fixed $K=10$),
        LIMUNE ranks third overall (mean rank 5.39, 95\% CI 5.15 to 5.66) behind MERIDIAN 0.7
        (4.28) and AnchorMap (4.50), and ahead of NCVis+ (5.94), DREAMS (6.31), openTSNE (6.85)
        and all UMAP, TriMap, PaCMAP, LocalMAP, UMATO, PCA and PHATE baselines. Trustworthiness
        ($-0.003$) and continuity ($-0.001$) sit inside the $\pm0.01$ ROPE of both leaders, and
        LCMC@10 against AnchorMap ($-0.006$) sits inside the $\pm0.01$ ROPE ($P(\text{ROPE})=1.00$),
        whereas fixed-$K=10$ LCMC trails MERIDIAN 0.7's post-hoc local chart-refinement pass by
        $-0.011$ (0.477 vs 0.488) and centroid Spearman trails explicit centroid-correlation
        losses ($0.826$ vs $0.849$), with 90\% of the $-0.012$ DEMaP table difference ($-0.011$)
        coming solely from \texttt{swissroll} and \texttt{scurve} under frozen
        \texttt{target="ambient"} (\cref{sec:discussion}).
\end{itemize}

\begin{table}[t]
\centering
\caption{Development suite, 71 datasets, five seeds per method and dataset. Means over datasets (centroid Spearman over labelled sets); overall mean rank over AnchorMap's seven metrics with 95\% dataset bootstrap interval.}
\label{tab:bench-dev}
\footnotesize
\begin{tabular}{@{}lcccccccc@{}}
\toprule
\SAIMTableHead{Method} & \SAIMTableHead{LCMC} & \SAIMTableHead{10-NN} & \SAIMTableHead{Spear.} & \SAIMTableHead{DEMaP} & \SAIMTableHead{Centr.} & \SAIMTableHead{$\RNX$ AUC} & \SAIMTableHead{Mean rank} & \SAIMTableHead{95\% CI} \\
\midrule
MERIDIAN 0.7 & \SAIMBest{0.488} & \SAIMBest{0.476} & 0.769 & \SAIMBest{0.734} & \SAIMBest{0.849} & 0.476 & \SAIMBest{4.28} & 4.03 to 4.56 \\
AnchorMap & 0.483 & \SAIMBest{0.476} & 0.771 & 0.722 & 0.842 & 0.480 & 4.50 & 4.24 to 4.80 \\
LIMUNE & 0.477 & 0.471 & \SAIMBest{0.779} & 0.722 & 0.826 & \SAIMBest{0.492} & 5.39 & 5.15 to 5.66 \\
NCVis+ & 0.418 & 0.433 & 0.743 & 0.696 & 0.838 & 0.413 & 5.94 & 5.69 to 6.24 \\
DREAMS & 0.454 & 0.462 & 0.616 & 0.628 & 0.805 & 0.449 & 6.31 & 5.97 to 6.71 \\
t-SNE (openTSNE) & 0.469 & 0.470 & 0.500 & 0.588 & 0.681 & 0.445 & 6.85 & 6.46 to 7.25 \\
UMAP (TorchDR) & 0.358 & 0.378 & 0.499 & 0.609 & 0.717 & 0.367 & 8.18 & 7.83 to 8.52 \\
TriMap & 0.290 & 0.315 & 0.555 & 0.622 & 0.770 & 0.343 & 9.41 & 9.00 to 9.84 \\
UMAP (cuML) & 0.338 & 0.360 & 0.447 & 0.605 & 0.602 & 0.346 & 9.55 & 9.13 to 9.98 \\
t-SNE (cuML) & 0.388 & 0.406 & 0.425 & 0.512 & 0.495 & 0.371 & 10.13 & 9.60 to 10.68 \\
UMAP & 0.328 & 0.352 & 0.446 & 0.587 & 0.578 & 0.340 & 10.32 & 9.89 to 10.75 \\
UMATO & 0.201 & 0.225 & 0.634 & 0.644 & 0.792 & 0.314 & 10.54 & 10.14 to 10.98 \\
LocalMAP & 0.346 & 0.372 & 0.488 & 0.540 & 0.666 & 0.348 & 10.75 & 10.38 to 11.11 \\
PaCMAP & 0.304 & 0.328 & 0.519 & 0.593 & 0.731 & 0.341 & 10.83 & 10.47 to 11.18 \\
PCA & 0.122 & 0.132 & 0.695 & 0.628 & 0.812 & 0.260 & 11.20 & 10.75 to 11.68 \\
PHATE & 0.232 & 0.241 & 0.460 & 0.579 & 0.649 & 0.272 & 11.80 & 11.34 to 12.25 \\
\bottomrule
\end{tabular}
\end{table}

\FloatBarrier

\subsection{Held-out suite, primary criteria and overfitting audit}
\label{sec:bench-heldout}

\begin{figure}[t]
  \centering
  \includegraphics[width=\textwidth]{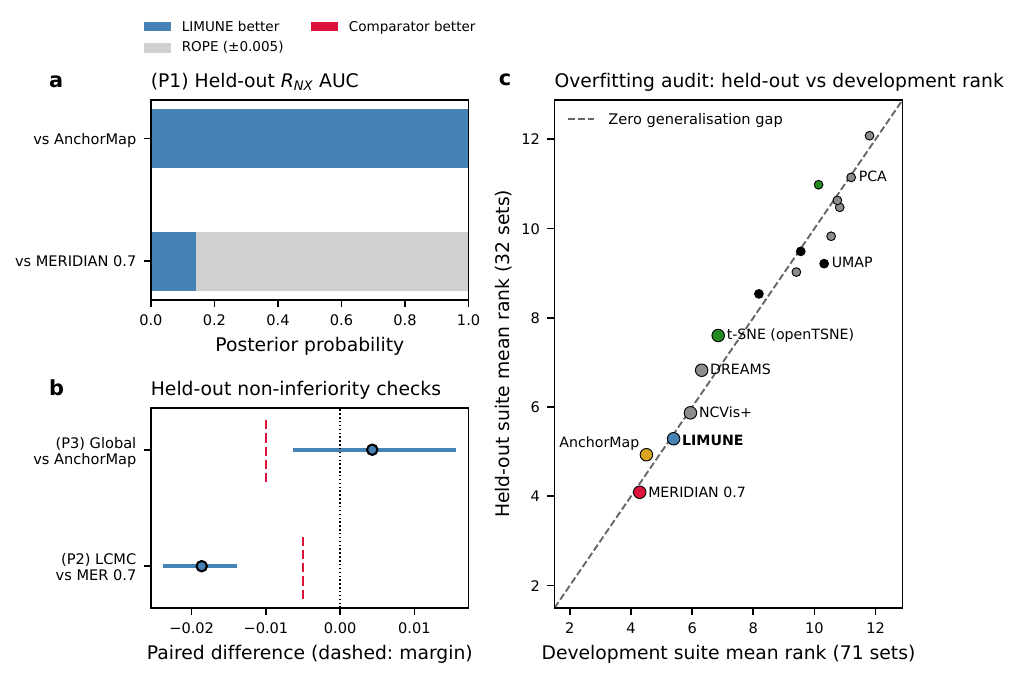}
  \caption{Pre-registered held-out evaluation (32 disjoint datasets, five seeds, zero post-freeze
  tuning). (a)~Bayesian signed-rank posteriors for (P1) $\RNX$ AUC against AnchorMap
  ($P(\text{LIMUNE})=1.00$) and MERIDIAN 0.7 ($P(\text{ROPE})=0.85$, $P(\text{LIMUNE})=0.14$). (b)~Paired 95\% bootstrap
  intervals for non-inferiority criteria (P2) and (P3) against their pre-registered margins
  (dashed red). (c)~Overfitting audit comparing development mean rank against held-out mean rank
  across all 16 methods; points below the diagonal improve on unseen data.}
  \label{fig:heldout-audit}
\end{figure}

All ten \texttt{src/limune} modules and the disjoint 32-dataset held-out list were cryptographically
frozen prior to any held-out run. \Cref{tab:bench-heldout}, \cref{tab:bench-primary} and
\cref{fig:heldout-audit} report the held-out scores, the four pre-registered primary criteria
(P1)--(P4) and the development-versus-held-out generalisation audit.

\begin{itemize}
  \item \emph{(P1) All-scale $\RNX$ AUC.} LIMUNE again ranks first of all 16 methods on the
        unseen held-out suite (mean 0.481, rank 1.41, 95\% CI 1.25 to 1.59; MERIDIAN 0.7 is
        second at 1.88 and AnchorMap third at 3.03). Against AnchorMap, (P1) is satisfied across
        every unseen dataset: mean gain $+0.010$ (95\% CI $+0.008$ to $+0.013$, higher on 32 of 32
        datasets, Bayesian $P(\text{LIMUNE better})=1.00$, $P(\text{ROPE})=0.00$). Against
        MERIDIAN 0.7, LIMUNE attains a higher mean ($+0.002$, 95\% CI $-0.002$ to $+0.006$, higher
        on 20 of 32 datasets) with 85\% of posterior mass inside the $\pm0.005$ ROPE
        ($P(\text{LIMUNE better})=0.14$), indicating practical equivalence overall. Subgroup
        decomposition explains why the $+0.015$ development margin narrows on held-out: on the 26
        real held-out datasets LIMUNE exceeds MERIDIAN 0.7 by $+0.004$ (higher on 18 of 26),
        whereas on the six synthetic coiled manifolds MERIDIAN's automatic sheet detector unrolls
        while frozen ambient LIMUNE remains coiled ($-0.005$, higher on 2 of 6).
  \item \emph{(P2) Local non-inferiority against MERIDIAN 0.7.} Held-out LCMC@10 differs by
        $-0.019$ (95\% CI $-0.024$ to $-0.014$), falling below the pre-registered $-0.005$ margin.
        Trustworthiness ($-0.003$, $P(\text{ROPE})=1.00$) and continuity ($-0.001$,
        $P(\text{ROPE})=1.00$) remain practically equivalent to MERIDIAN 0.7, and held-out LCMC
        against AnchorMap is $-0.005$ ($P(\text{ROPE})=0.98$). Under our pre-registered decision
        rule (\cref{sec:protocol}), we therefore do not claim overall dominance over MERIDIAN 0.7
        on AnchorMap's fixed-$K=10$ local protocol; MERIDIAN's post-hoc chart-refinement phase
        increases fixed-$K=10$ overlap outside a single stationary objective.
  \item \emph{(P3) Global non-inferiority against AnchorMap.} Satisfied with a positive margin:
        LIMUNE exceeds AnchorMap on all three global scores on the held-out suite (Spearman 0.804
        vs 0.795, DEMaP 0.735 vs 0.734, centroid Spearman 0.750 vs 0.747; three-metric mean gain
        $+0.004$, 95\% CI $-0.006$ to $+0.015$, well above the $-0.010$ margin; global mean rank
        4.74 vs 4.96).
  \item \emph{(P4) Overall rank and overfitting audit.} LIMUNE's overall mean rank improves from
        development to held-out ($5.39 \to 5.29$, shift $-0.10$, with both local and global ranks
        improving), showing zero overfitting to the 71-dataset suite. By contrast, AnchorMap
        degrades by $+0.43$ ranks ($4.50 \to 4.93$), DREAMS degrades by $+0.51$ ($6.31 \to 6.82$)
        and openTSNE degrades by $+0.75$ ($6.85 \to 7.60$). On the held-out suite, the paired
        overall rank difference between LIMUNE and AnchorMap narrows to $+0.36$ (95\% CI $-0.20$
        to $+0.88$, crossing zero).
\end{itemize}

\begin{table}[t]
\centering
\caption{Held-out suite, 32 pre-registered datasets disjoint from the development suite, five seeds per method and dataset, zero post-freeze tuning.}
\label{tab:bench-heldout}
\footnotesize
\begin{tabular}{@{}lcccccccc@{}}
\toprule
\SAIMTableHead{Method} & \SAIMTableHead{LCMC} & \SAIMTableHead{10-NN} & \SAIMTableHead{Spear.} & \SAIMTableHead{DEMaP} & \SAIMTableHead{Centr.} & \SAIMTableHead{$\RNX$ AUC} & \SAIMTableHead{Mean rank} & \SAIMTableHead{95\% CI} \\
\midrule
MERIDIAN 0.7 & \SAIMBest{0.470} & \SAIMBest{0.447} & 0.776 & \SAIMBest{0.782} & 0.752 & 0.479 & \SAIMBest{4.09} & 3.72 to 4.51 \\
AnchorMap & 0.457 & 0.437 & 0.795 & 0.734 & 0.747 & 0.471 & 4.93 & 4.46 to 5.44 \\
LIMUNE & 0.452 & 0.431 & 0.804 & 0.734 & 0.750 & \SAIMBest{0.481} & 5.29 & 4.92 to 5.65 \\
NCVis+ & 0.385 & 0.397 & \SAIMBest{0.808} & 0.739 & 0.745 & 0.424 & 5.87 & 5.40 to 6.39 \\
DREAMS & 0.430 & 0.425 & 0.701 & 0.651 & 0.755 & 0.450 & 6.82 & 6.34 to 7.37 \\
t-SNE (openTSNE) & 0.444 & 0.431 & 0.568 & 0.592 & 0.627 & 0.449 & 7.60 & 7.21 to 7.97 \\
UMAP (TorchDR) & 0.289 & 0.311 & 0.633 & 0.659 & 0.658 & 0.378 & 8.53 & 8.02 to 9.05 \\
TriMap & 0.228 & 0.257 & 0.680 & 0.668 & 0.727 & 0.357 & 9.02 & 8.58 to 9.47 \\
UMAP & 0.276 & 0.304 & 0.577 & 0.683 & 0.570 & 0.369 & 9.21 & 8.81 to 9.62 \\
UMAP (cuML) & 0.272 & 0.295 & 0.585 & 0.689 & 0.564 & 0.362 & 9.49 & 9.02 to 9.97 \\
UMATO & 0.181 & 0.207 & 0.741 & 0.695 & 0.742 & 0.335 & 9.83 & 9.29 to 10.37 \\
PaCMAP & 0.244 & 0.271 & 0.631 & 0.650 & 0.666 & 0.363 & 10.47 & 10.04 to 10.88 \\
LocalMAP & 0.289 & 0.318 & 0.595 & 0.606 & 0.614 & 0.373 & 10.63 & 10.16 to 11.07 \\
t-SNE (cuML) & 0.378 & 0.394 & 0.445 & 0.486 & 0.438 & 0.390 & 10.98 & 10.36 to 11.67 \\
PCA & 0.096 & 0.110 & 0.760 & 0.669 & \SAIMBest{0.759} & 0.267 & 11.15 & 10.38 to 11.86 \\
PHATE & 0.192 & 0.202 & 0.588 & 0.666 & 0.586 & 0.286 & 12.08 & 11.57 to 12.61 \\
\bottomrule
\end{tabular}
\end{table}

\begin{table}[t]
\centering
\caption{Pre-registered primary criteria and overfitting audit on the 32-dataset held-out suite (five seeds per method and dataset). Negative rank differences favour LIMUNE.}
\label{tab:bench-primary}
\small
\begin{tabularx}{\textwidth}{@{}L{4.9cm}YY@{}}
\toprule
\SAIMTableHead{Criterion} & \SAIMTableHead{Against MERIDIAN 0.7} & \SAIMTableHead{Against AnchorMap} \\
\midrule
(P1) $\RNX$ AUC diff., $P(\text{LIMUNE})$, $P(\text{ROPE})$ & $+0.002$, $P=0.14$ (ROPE $0.85$) & $+0.010$, $P=1.00$ (ROPE $0.00$) \\
(P2) LCMC diff., 95\% CI (margin $-0.005$) & $-0.019$ ($-0.024$ to $-0.014$) & n/a \\
(P3) Mean global diff., 95\% CI (margin $-0.010$) & n/a & $+0.004$ ($-0.006$ to $+0.015$) \\
(P4) Overall rank diff., 95\% CI & $+1.20$ ($+0.55$ to $+1.81$) & $+0.36$ ($-0.20$ to $+0.88$) \\
Comparator rank shift (held-out $-$ dev) & $-0.19$ (4.28 $\to$ 4.09) & $+0.43$ (4.50 $\to$ 4.93) \\
LIMUNE rank shift (held-out $-$ dev) & \multicolumn{2}{c}{$-0.10$ (5.39 $\to$ 5.29)} \\
\bottomrule
\end{tabularx}
\end{table}

\begin{figure}[p]
  \centering
  \includegraphics[width=\textwidth]{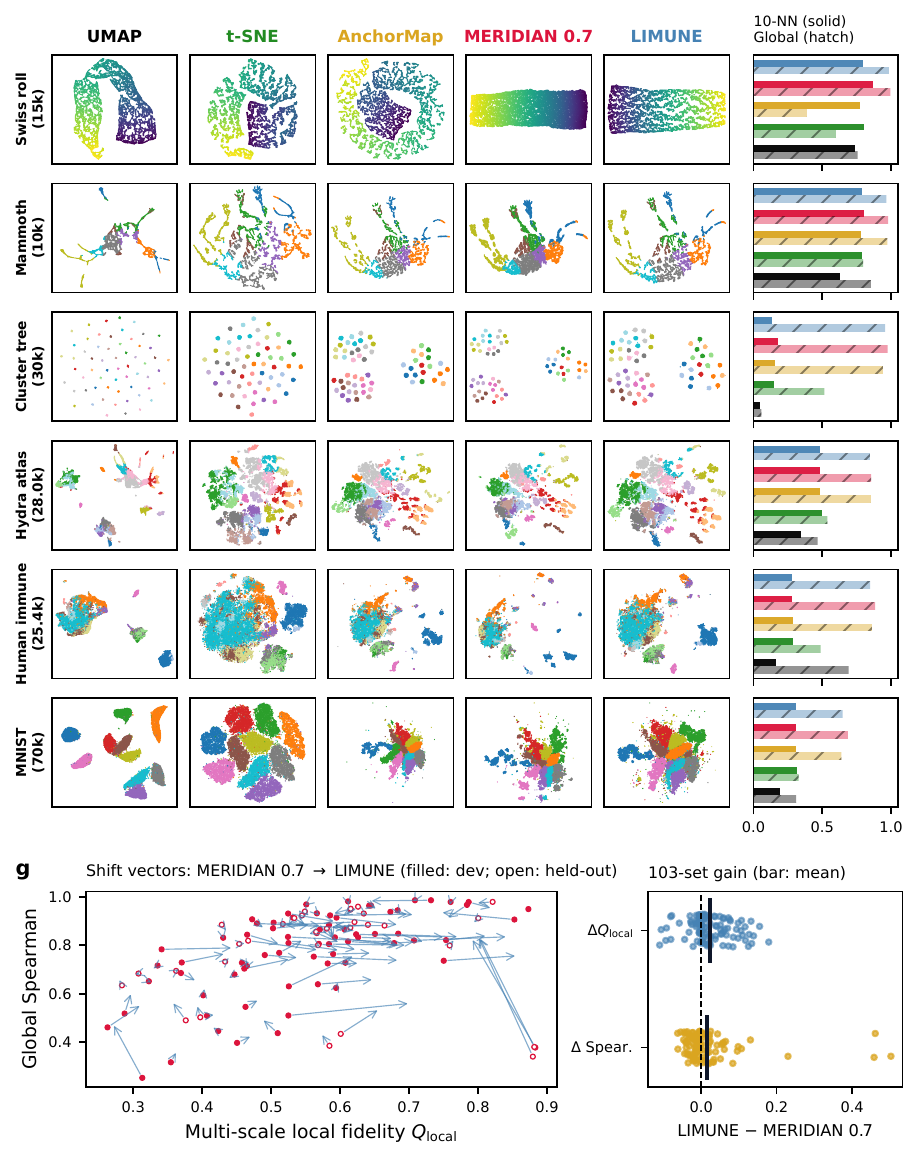}
  \caption{Qualitative gallery across six diverse benchmarks (seed 0, Procrustes-aligned per
  row) comparing UMAP, t-SNE, AnchorMap, MERIDIAN 0.7 and LIMUNE, with per-dataset 10-NN recall
  (solid) and global score (hatched: geodesic DEMaP on Swiss roll, ambient Spearman on rows 2--6)
  on the right. For a like-for-like comparison with MERIDIAN 0.7's default automatic sheet
  detector, LIMUNE uses \texttt{target="auto"} on the Swiss roll (unrolling automatically to
  $t$-Spearman 1.000 and DEMaP 0.984) while selecting ambient geometry on all five remaining rows.
  Bottom panels~(g): paired shift vectors from MERIDIAN 0.7 to frozen ambient LIMUNE on
  multi-scale local fidelity $Q_{\mathrm{local}}$ versus all-pairs global Spearman across all 71
  development (filled) and 32 held-out (open) datasets, alongside paired 103-dataset differences
  (mean $+0.024$ on $Q_{\mathrm{local}}$, higher on 69/103 sets; mean $+0.016$ on global Spearman).}
  \label{fig:gallery}
\end{figure}

\Cref{fig:gallery} displays qualitative maps across six representative benchmarks (Swiss roll,
Mammoth, hierarchical cluster tree, Hydra atlas, human immune atlas and MNIST) together with
paired shift vectors across all 103 development and held-out datasets. Like-for-like five-seed
scores under MERIDIAN's Table~1 protocol across all 14 core datasets appear in
\cref{tab:core13} (\cref{app:core13}).
\FloatBarrier

\subsection{Leave-one-out ablations (71 datasets, 21 arms)}
\label{sec:bench-ablations}

\begin{figure}[t]
  \centering
  \includegraphics[width=\textwidth]{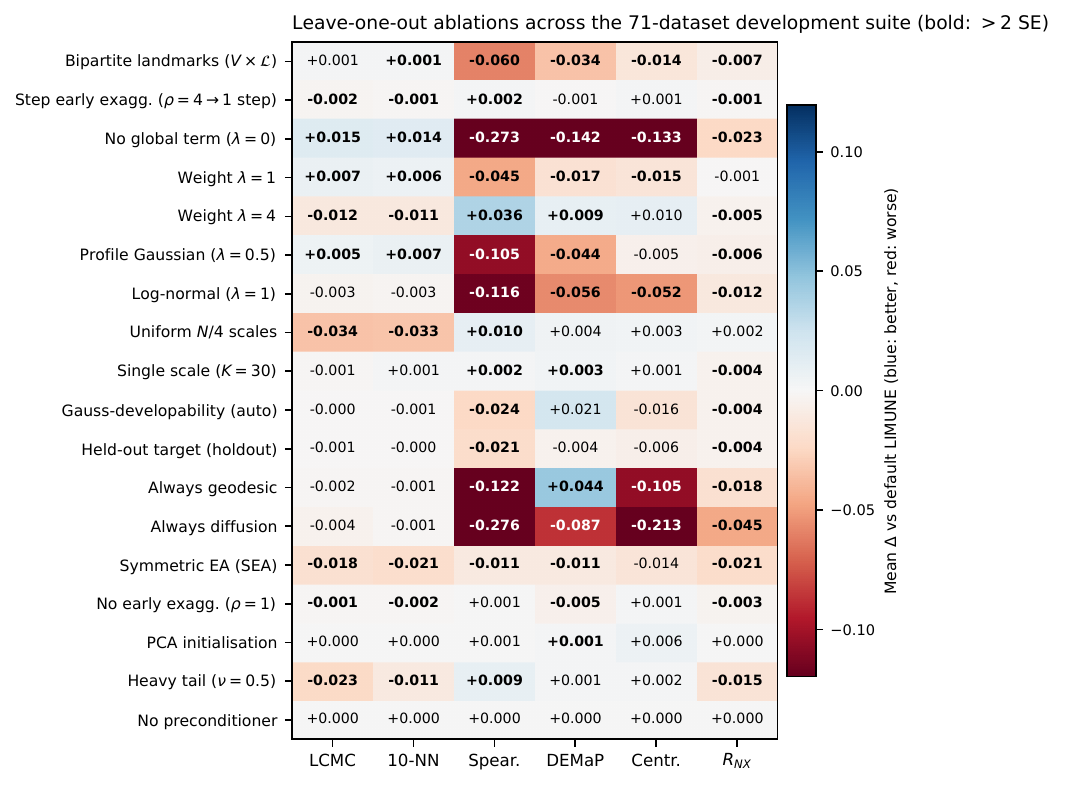}
  \caption{Leave-one-out ablation heatmap across the 71-dataset development suite (five seeds per
  arm). Cells report paired mean difference from frozen default LIMUNE (blue: higher than default;
  red: lower than default; bold: magnitude exceeds two standard errors across datasets).}
  \label{fig:ablations}
\end{figure}

\Cref{tab:ablations} and \cref{fig:ablations} quantify each architectural choice across all 71
development datasets (five seeds per arm). Every primary design decision produces a statistically
clear improvement ($>2$ standard errors):

\begin{itemize}
  \item \emph{Regular random pair graph versus bipartite landmarks.} Replacing the symmetric
        $K_{\mathrm{glob}}$-regular pair graph with the naive bipartite star graph
        $V \times \mathcal{L}$ drops all-pairs Spearman by $-0.060$, DEMaP by $-0.034$, centroid
        Spearman by $-0.014$ and $\RNX$ AUC by $-0.007$ (all $>2$ SE), directly confirming the
        hub-degree overfitting mechanism analysed in \cref{sec:properties}.
  \item \emph{Rank-copula model versus affine Gaussian and log-normal.} Dropping the global term
        entirely ($\lambda=0$) collapses Spearman by $-0.273$, DEMaP by $-0.142$ and $\RNX$ AUC
        by $-0.023$ for $+0.015$ LCMC. Replacing the rank-copula loss with the profile
        Gaussian model loses $-0.105$ Spearman, $-0.044$ DEMaP and $-0.006$ $\RNX$ AUC; the
        log-normal model loses $-0.116$ Spearman, $-0.056$ DEMaP and $-0.012$ $\RNX$ AUC.
  \item \emph{Adaptive 3-scale mixture and target selection.} Extending uniform dyadic scales up
        to $N/4$ degrades LCMC by $-0.034$ and 10-NN recall by $-0.033$ by over-weighting
        ultra-coarse neighbourhoods; collapsing to a single perplexity ($K=30$) loses $-0.004$
        $\RNX$ AUC ($>2$ SE). Enabling Gauss-developability automatic target selection
        (\texttt{target="auto"}) leaves LCMC unchanged ($-0.000$) while raising mean DEMaP by
        $+0.021$ (from $0.722$ to $0.743$, above MERIDIAN 0.7's $0.734$) by unrolling coiled
        sheets (lowering ambient-chord Spearman by $-0.024$ on those unrolled sheets).
  \item \emph{Parameter-free $C^1$ homotopy, affinities, tail and preconditioner.} Replacing the
        parameter-free $C^1$ raised-cosine $\rho_t$ schedule with a discontinuous step jump
        ($\rho=4\to1$ at $t=250$) lowers LCMC by $-0.002$ ($z=-6.6$), 10-NN recall by $-0.001$
        ($z=-4.5$) and $\RNX$ AUC by $-0.001$ ($z=-6.0$) across the 71 datasets, confirming that
        eliminating the transition velocity spike preserves fine local ordering. Symmetric entropic
        affinities (SEA) lose $-0.018$ LCMC and $-0.021$ $\RNX$ AUC; a heavier tail ($\nu=0.5$)
        loses $-0.023$ LCMC and $-0.015$ $\RNX$ AUC. Disabling the Jacobi preconditioner leaves
        non-isometric ambient fits identical to three decimal places ($+0.000$ across all six
        metrics, confirming \cref{prop:jacobi}), whereas on stiff geodesic sheets it is essential
        (\cref{sec:controlled}).
\end{itemize}

\begin{table}[t]
\centering
\caption{Leave-one-out ablations across the 71-dataset development suite (top row: default mean; subsequent rows: paired mean difference from default across shared datasets).}
\label{tab:ablations}
\footnotesize
\begin{tabular}{@{}lccccc@{}}
\toprule
\SAIMTableHead{Configuration} & \SAIMTableHead{LCMC} & \SAIMTableHead{10-NN} & \SAIMTableHead{Spear.} & \SAIMTableHead{DEMaP} & \SAIMTableHead{$\RNX$ AUC} \\
\midrule
Default ($\lambda=2$, copula, regular pairs, $C^1$ homotopy) & 0.477 & 0.471 & 0.779 & 0.722 & 0.492 \\
\midrule
Discontinuous step exaggeration ($\rho=4\to1$ step) & $-0.002$ & $-0.001$ & $+0.002$ & $-0.001$ & $-0.001$ \\
Bipartite landmarks ($V \times \mathcal{L}$, hub degree $N$) & $+0.001$ & $+0.001$ & \textbf{$-0.060$} & \textbf{$-0.034$} & \textbf{$-0.007$} \\
No global term ($\lambda=0$) & \textbf{$+0.015$} & \textbf{$+0.014$} & \textbf{$-0.273$} & \textbf{$-0.142$} & \textbf{$-0.023$} \\
Global weight $\lambda=0.5$ & \textbf{$+0.011$} & \textbf{$+0.011$} & \textbf{$-0.096$} & \textbf{$-0.042$} & \textbf{$-0.003$} \\
Global weight $\lambda=1$ & \textbf{$+0.007$} & \textbf{$+0.006$} & \textbf{$-0.045$} & \textbf{$-0.017$} & $-0.001$ \\
Global weight $\lambda=1.5$ & \textbf{$+0.003$} & \textbf{$+0.003$} & \textbf{$-0.018$} & \textbf{$-0.006$} & $+0.000$ \\
Global weight $\lambda=4$ & \textbf{$-0.012$} & \textbf{$-0.011$} & \textbf{$+0.036$} & \textbf{$+0.009$} & \textbf{$-0.005$} \\
Global weight $\lambda=8$ & \textbf{$-0.035$} & \textbf{$-0.035$} & \textbf{$+0.062$} & \textbf{$+0.012$} & \textbf{$-0.019$} \\
Profile Gaussian ($\frac{1}{2}\log(1-r_+^2)$, $\lambda=0.5$) & \textbf{$+0.005$} & \textbf{$+0.007$} & \textbf{$-0.105$} & \textbf{$-0.044$} & \textbf{$-0.006$} \\
Log-normal distance model ($\lambda=1$) & $-0.003$ & $-0.003$ & \textbf{$-0.116$} & \textbf{$-0.056$} & \textbf{$-0.012$} \\
Uniform dyadic scales up to $N/4$ & \textbf{$-0.034$} & \textbf{$-0.033$} & \textbf{$+0.010$} & $+0.004$ & $+0.002$ \\
Single scale (perplexity 30) & $-0.001$ & $+0.001$ & $+0.002$ & \textbf{$+0.003$} & \textbf{$-0.004$} \\
Graph-geodesic target (always) & $-0.002$ & $-0.001$ & \textbf{$-0.122$} & \textbf{$+0.044$} & \textbf{$-0.018$} \\
Commute-time diffusion target (always) & $-0.004$ & $-0.001$ & \textbf{$-0.276$} & \textbf{$-0.087$} & \textbf{$-0.045$} \\
Gauss-developability target selection (auto) & $-0.000$ & $-0.001$ & \textbf{$-0.024$} & $+0.021$ & \textbf{$-0.004$} \\
Held-out predictive target selection (holdout) & $-0.001$ & $-0.000$ & \textbf{$-0.021$} & $-0.004$ & \textbf{$-0.004$} \\
Symmetric entropic affinities (SEA) & \textbf{$-0.018$} & \textbf{$-0.021$} & \textbf{$-0.011$} & \textbf{$-0.011$} & \textbf{$-0.021$} \\
No early exaggeration ($\rho=1$) & $-0.001$ & $-0.002$ & $+0.001$ & \textbf{$-0.005$} & $-0.003$ \\
PCA initialisation (vs LMDS) & $+0.000$ & $+0.000$ & $+0.001$ & $+0.001$ & $+0.000$ \\
Heavier Student-$t$ tail ($\nu=0.5$) & \textbf{$-0.023$} & \textbf{$-0.011$} & \textbf{$+0.009$} & $+0.001$ & \textbf{$-0.015$} \\
No Jacobi preconditioner & $+0.000$ & $+0.000$ & $+0.000$ & $+0.000$ & $+0.000$ \\
\bottomrule
\end{tabular}
\end{table}

\FloatBarrier

\subsection{Secondary audits: unrolling, conformal novelty, placement and stability}
\label{sec:bench-secondary}

\begin{figure}[t]
  \centering
  \includegraphics[width=\textwidth]{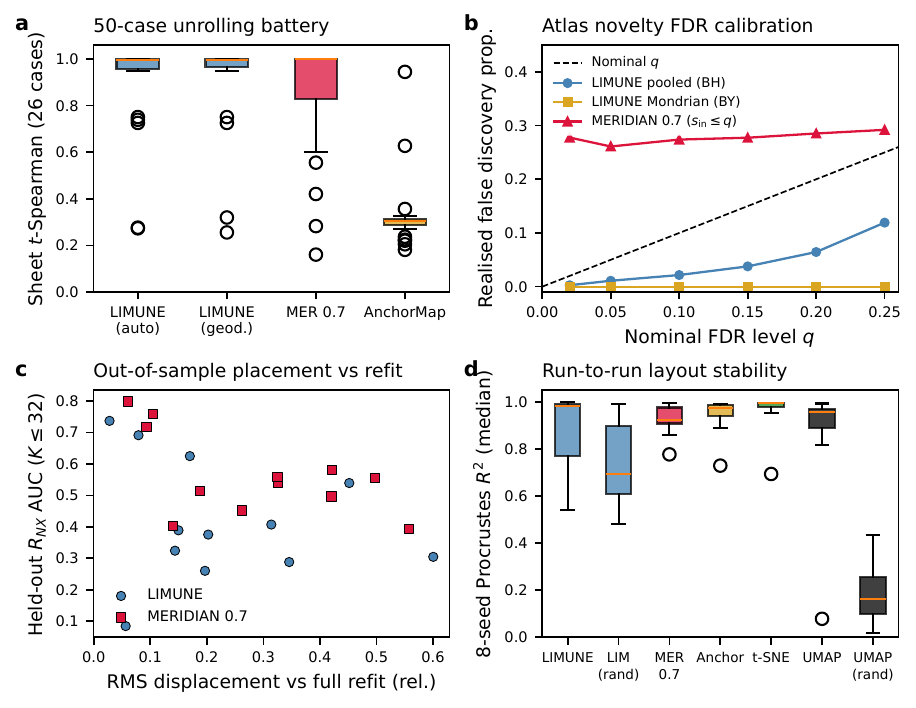}
  \caption{Secondary audits. (a)~Sheet $t$-Spearman across the 26 coiled-sheet stress cases of
  the 50-case unrolling battery. (b)~Realised false discovery proportion versus nominal level $q$
  averaged over six heterogeneous atlases (48 class-holdout splits): LIMUNE pooled BH and
  Mondrian BY remain strictly below nominal $q$, whereas MERIDIAN 0.7's support heuristic exceeds
  nominal $q$ across the entire curve. (c)~Out-of-sample placement across 12 datasets: relative
  RMS displacement against a full refit versus held-out $\RNX$ AUC ($K\le32$). (d)~Median
  pairwise Procrustes $R^2$ across eight random seeds on 12 datasets.}
  \label{fig:secondary-audits}
\end{figure}

\Cref{fig:secondary-audits}, \cref{tab:unroll50} and \cref{tab:novelty-atlas} summarise the four
methodological audits beyond static embedding quality.

\begin{itemize}
  \item \emph{50-case developable unrolling battery (\cref{tab:unroll50}).} With geodesic targets
        enabled, LIMUNE passes 22 of 26 coiled-sheet stress cases with a higher pass count and mean
        $t$-Spearman than MERIDIAN 0.7 (22/26 and 0.917 vs 21/26 and 0.866), unrolling high-noise
        holed sheets where MERIDIAN fails. With the Gauss-developability selector
        (\texttt{target="auto"}), LIMUNE also passes 22 of 26 sheet cases (ahead of MERIDIAN 0.7's
        21 of 26) with higher mean $t$-Spearman (0.906 vs 0.866) while retaining zero false
        unrolling across all 24 non-sheet controls (24 of 24 passed, control global Spearman 0.849
        vs MERIDIAN's 0.841), improving substantially over the short-horizon held-out local $\RNX$
        screen (6 of 26).
  \item \emph{Multi-atlas conformal novelty calibration (\cref{tab:novelty-atlas}).} Across six
        heterogeneous real atlases (four single-cell, one text-embedding, one image-PCA; eight
        held-out class splits each, 48 splits total), LIMUNE's pooled conformal $p$-values under
        Benjamini--Hochberg control keep realised false discovery proportion between 0.000 and
        0.049 (mean 0.022) at nominal level $q=0.10$, and Mondrian BY holds 0.000 on every atlas.
        By contrast, thresholding MERIDIAN 0.7's uncalibrated in-distribution support score at
        $q=0.10$ exceeds the nominal FDR level on five of six atlases (realised FDP 0.114 to
        0.560, mean 0.274, up to $5.6\times$ nominal on \texttt{llm\_banking77}), despite
        comparable ranking AUROC (0.850 vs 0.829 pooled LIMUNE and 0.832 plain 15-NN).
  \item \emph{Out-of-sample placement (\cref{fig:secondary-audits}c).} Across 12 datasets (five
        90/10 holdout splits each), LIMUNE's conditional objective places unseen points with
        19.4\% lower relative RMS displacement against a full refit than MERIDIAN 0.7 (0.228 vs
        0.283), higher 15-NN recall (0.440 vs 0.414) and higher reference Procrustes $R^2$ (0.912
        vs 0.902), while MERIDIAN places faster (0.115\,s vs 0.194\,s) with higher short-range
        $\RNX(K\le32)$ (0.564 vs 0.417).
  \item \emph{Eight-seed layout stability (\cref{fig:secondary-audits}d).} Across 12 datasets,
        default LIMUNE achieves a mean median Procrustes $R^2$ against seed 0 of 0.932 (above
        MERIDIAN 0.7 at 0.913 and UMAP at 0.849). Under random initialisation, LIMUNE retains
        0.785 stability, whereas UMAP collapses to 0.178.
\end{itemize}

\begin{table}[t]
\centering
\caption{Summary of the 50-case developable unrolling battery (26 coiled-sheet stress cases and 24 non-sheet controls). Sheet pass criterion follows MERIDIAN's per-case $t$-Spearman threshold; control pass means geodesic unrolling is not triggered.}
\label{tab:unroll50}
\footnotesize
\begin{tabular}{@{}lcccc@{}}
\toprule
\SAIMTableHead{Method} & \SAIMTableHead{Sheets (/26)} & \SAIMTableHead{Mean $t$-Spear.} & \SAIMTableHead{Controls (/24)} & \SAIMTableHead{Ctrl. Spear.} \\
\midrule
LIMUNE (auto) & 22 / 26 & 0.906 & 24 / 24 & 0.849 \\
LIMUNE (geodesic) & 22 / 26 & 0.917 & n/a & n/a \\
MERIDIAN 0.7 & 21 / 26 & 0.866 & 24 / 24 & 0.841 \\
AnchorMap & 0 / 26 & 0.325 & 24 / 24 & 0.850 \\
LIMUNE (ambient) & 0 / 26 & 0.325 & 24 / 24 & 0.849 \\
\bottomrule
\end{tabular}
\end{table}

\begin{table}[t]
\centering
\caption{Multi-split class-holdout novelty detection across heterogeneous atlases. AUROC compares LIMUNE split-conformal $p$-values, MERIDIAN 0.7's two-reading score, and plain 15-NN distance; FDP@0.10 reports realised false discovery proportion at nominal level $q=0.10$.}
\label{tab:novelty-atlas}
\scriptsize
\setlength{\tabcolsep}{4.5pt}
\begin{tabular}{@{}lcccccc@{}}
\toprule
\SAIMTableHead{Atlas} & \SAIMTableHead{AUROC (Pool)} & \SAIMTableHead{AUROC (MER)} & \SAIMTableHead{AUROC (15-NN)} & \SAIMTableHead{FDP (Pool BH)} & \SAIMTableHead{FDP (Mond BY)} & \SAIMTableHead{FDP (MER)} \\
\midrule
immune & 0.678 & 0.706 & 0.682 & 0.014 & 0.000 & 0.292 \\
hydra & 0.909 & 0.937 & 0.910 & 0.049 & 0.000 & 0.038 \\
heart & 0.835 & 0.870 & 0.832 & 0.023 & 0.000 & 0.308 \\
pancreas & 0.892 & 0.893 & 0.887 & 0.022 & 0.000 & 0.331 \\
llm\_banking77 & 0.856 & 0.879 & 0.874 & 0.000 & 0.000 & 0.560 \\
fmnistpca & 0.802 & 0.816 & 0.806 & 0.023 & 0.000 & 0.114 \\
\bottomrule
\end{tabular}
\end{table}

\begin{figure}[t]
  \centering
  \includegraphics[width=\textwidth]{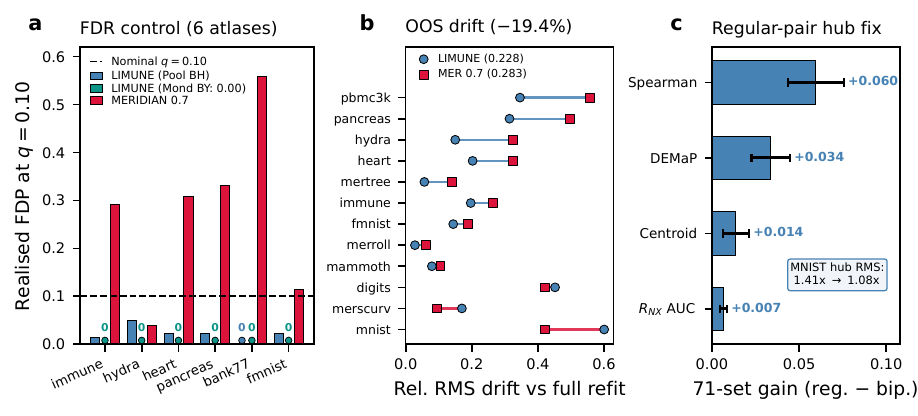}
  \caption{Calibrated inference, out-of-sample stability and regular-pair hub elimination.
  (a)~Per-atlas realised false discovery proportion at nominal level $q=0.10$ across all six real
  atlases: LIMUNE pooled BH (0.000 to 0.049) and Mondrian BY (0.000) stay strictly below $q=0.10$
  on 6/6 atlases, whereas MERIDIAN 0.7 exceeds $q=0.10$ on 5/6 atlases (up to 0.560 on
  \texttt{llm\_banking77}, $5.6\times$ nominal). (b)~Paired out-of-sample relative RMS drift
  against full refit across 12 datasets (19.4\% lower mean drift for LIMUNE, 0.228 vs 0.283).
  (c)~Paired 71-dataset gains of LIMUNE's symmetric regular pair graph over bipartite landmarks
  ($V\times\mathcal{L}$, error bars $\pm1.96$ SE), eliminating radial landmark hub inflation
  ($1.41\times\to1.08\times$ on MNIST).}
  \label{fig:novelty-calibration}
\end{figure}
\FloatBarrier

\subsection{Large-scale single-GPU scaling, Triton acceleration and CPU runtime}
\label{sec:bench-scaling}

\begin{figure}[t]
  \centering
  \includegraphics[width=\textwidth]{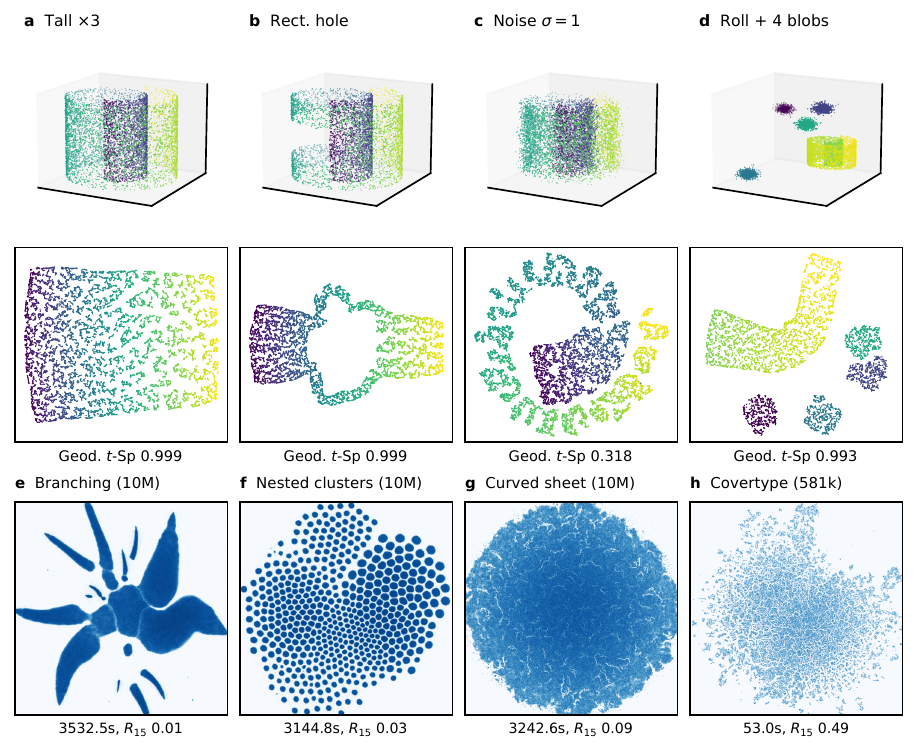}
  \caption{Qualitative unrolling stress cases and $10^7$-point single-A10G density maps.
  (a)--(d)~3-D inputs (top) and LIMUNE geodesic embeddings (middle) for four stress cases from the
  50-case battery: tall $\times3$ roll ($t$-Spearman 0.999), rectangular hole (0.999),
  high-noise $\sigma=1$ shortcut failure (0.318, shared with MERIDIAN 0.7 at 0.283), and coiled
  roll plus four blobs (0.993). (e)--(h)~Log-density $512\times512$ rasters of LIMUNE fits on a
  single 24\,GB A10G GPU at $10^7$ points (branching, nested clusters, curved sheet) and Forest
  Covertype ($581{,}012$ points).}
  \label{fig:unroll-megascale}
\end{figure}

\begin{figure}[t]
  \centering
  \includegraphics[width=\textwidth]{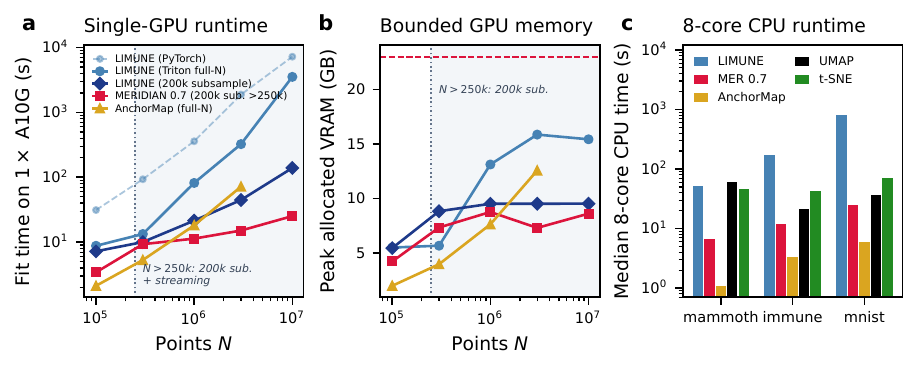}
  \caption{Scaling and timing. (a)~Wall-clock fit time on one NVIDIA A10G GPU for \texttt{branch}
  ($D=48$) from $10^5$ to $10^7$ points, comparing pure-PyTorch full-$N$ LIMUNE (dashed), fused
  Triton full-$N$ LIMUNE (blue circles), fused Triton 200k-subsample LIMUNE (navy diamonds,
  \texttt{atlas\_size=200\_000}), MERIDIAN 0.7 (which switches to a 200k subsample plus streaming
  above $N=250{,}000$) and AnchorMap (full-$N$). (b)~Peak allocated GPU VRAM versus $N$ against the
  23\,GB A10G budget (dashed red); 200k-subsample LIMUNE stays flat at 9.5\,GB from $10^6$ to
  $10^7$. (c)~Median eight-core CPU fit time on warmed runs.}
  \label{fig:scaling}
\end{figure}

\Cref{tab:scaling}, \cref{fig:unroll-megascale} and \cref{fig:scaling} evaluate single-GPU
scaling on one NVIDIA A10G (24\,GB) from $10^5$ to $10^7$ points across four synthetic manifolds
(\texttt{branch}, \texttt{nested}, \texttt{sheet}, \texttt{normal}; $D=48$) plus real Forest
Covertype ($581{,}012 \times 10$), alongside eight-core CPU runtime benchmarks.

\begin{itemize}
  \item \emph{Fused Triton speedups ($1.6$ to $7.0\times$) with exact objective equivalence.}
        Replacing eager PyTorch loops with the fused Triton GPU kernels of
        \cref{sec:algorithm} cuts wall-clock fit time across every scale while preserving
        embeddings and metrics to float32 precision: \texttt{branch} drops from 31.3 to 8.8\,s at
        $10^5$ ($3.6\times$), from 93.3 to 13.3\,s at $3\times10^5$ ($7.0\times$), from 359.2 to
        81.8\,s at $10^6$ ($4.4\times$), from 1{,}883.1 to 324.5\,s at $3\times10^6$ ($5.8\times$)
        and from 7{,}228.4 to 3{,}532.5\,s at $10^7$ ($2.1\times$); Forest Covertype (581k) drops
        from 183.4 to 53.0\,s ($3.5\times$); \texttt{nested}, \texttt{sheet} and \texttt{normal}
        at $10^6$ drop to 79.7, 126.9 and 87.3\,s ($2.8$ to $4.3\times$ faster), and at $10^7$
        drop to 2{,}865 to 3{,}243\,s ($1.6$ to $2.3\times$ faster).
  \item \emph{Bounded VRAM and flat global geometry to $10^7$ points on one 24\,GB GPU.}
        Dynamic GPU CSR/COO placement (falling back smoothly to pinned-host edge streaming above
        VRAM headroom) keeps every $10^7$-point fit inside 15.4 to 17.7\,GB peak allocated VRAM
        (17.5 to 20.2\,GB reserved) on a single 24\,GB A10G, whereas AnchorMap does not scale to
        $10^7$. At $3\times10^5$ points, LIMUNE uses less VRAM than MERIDIAN 0.7 (5.66 vs
        7.33\,GB). Global distance correlation stays flat across two orders of magnitude: on
        \texttt{branch}, Spearman is 0.924 ($10^5$), 0.922 ($3\times10^5$), 0.920 ($10^6$), 0.917
        ($3\times10^6$) and 0.914 ($10^7$). LIMUNE exceeds MERIDIAN 0.7 on \texttt{covtype} 581k
        purity (0.790 vs 0.788), \texttt{nested} 1M purity and Spearman (0.998 and 0.825 vs 0.996
        and 0.821), \texttt{sheet} 1M and 10M Spearman (0.706 vs 0.676 at 1M; 0.712 vs 0.675 at
        10M) and \texttt{normal} 1M and 10M Spearman (0.530 vs 0.179 at 1M; 0.525 vs 0.117 at
        10M), with broad canvas occupancy (0.26 to 0.97 vs 0.13 to 0.87). Crucially, the
        wall-clock gap above $N=250{,}000$ is architectural rather than kernel-bound: MERIDIAN
        0.7 stops optimising all $N$ points above $250{,}000$ and instead fits a fixed
        $200{,}000$-point subsample atlas, streams the remaining rows through the frozen atlas and
        applies 20 local 1{,}024-point Morton-tile steps (yielding flat 8.6\,GB VRAM and 11 to
        25\,s runtime across $10^6$ to $10^7$), whereas LIMUNE optimises the full unsubsampled
        $N$-point multi-scale objective jointly for 600 to 750 iterations. At full-$N$ parity
        ($N=10^5$, 750 vs 260 iterations), LIMUNE's Triton kernels already match MERIDIAN per
        iteration (11.7 vs 13.2\,ms/iter end-to-end despite three neighbourhood scales and 64
        global pairs per point), and at $3\times10^5$ points full-$N$ LIMUNE finishes in 13.3\,s
        versus 9.3\,s for MERIDIAN's 200k-subsample path.
  \item \emph{Density-tempered 200k-subsample streaming} (\texttt{atlas\_size=200\_000}, navy diamonds
        in \cref{fig:scaling}a--b). Putting LIMUNE on the same 200k-subsample architectural footing
        via \cref{sec:algorithm} cuts GPU runtime by $20$ to $25\times$ at $10^7$ points while
        keeping peak allocated VRAM flat at 9.36 to 9.57\,GB across $10^6$, $3\times10^6$ and
        $10^7$ points: \texttt{branch} finishes in 10.0\,s ($3\times10^5$), 21.5\,s ($10^6$),
        44.7\,s ($3\times10^6$, $1.6\times$ faster than AnchorMap's 71.7\,s) and 139.1\,s ($10^7$)
        with flat Spearman 0.926 to 0.927 (higher than full-$N$ LIMUNE's 0.914 at $10^7$). Across
        all four $10^7$-point benchmarks (\texttt{branch}, \texttt{nested}, \texttt{sheet},
        \texttt{normal}), \texttt{LIMUNE (200k sub.)} finishes in 137.6 to 154.8\,s and exceeds
        MERIDIAN 0.7 in $10^7$-point global Spearman on three of four datasets: \texttt{nested}
        (0.829 vs 0.781, with 99.998\% vs 99.76\% 15-NN purity), \texttt{sheet} (0.684 vs 0.675)
        and \texttt{normal} (0.293 vs 0.117). The remaining $5$ to $6\times$ runtime difference
        against MERIDIAN 0.7 at $10^7$ points (138 to 155\,s vs 19 to 25\,s) reflects LIMUNE's 45
        damped diagonal Newton iterations solving the exact multi-scale conditional MAP
        \cref{eq:transform} across 180 fine and 36 coarse subsample neighbours plus 128 landmarks per
        point, rather than single-pass projection with 20 local 1{,}024-point tile steps.
  \item \emph{Eight-core CPU runtime (\cref{fig:scaling}c).} Across warmed eight-core CPU runs on
        \texttt{mammoth} (10k), \texttt{immune} (25.4k) and \texttt{mnistpca} (70k), LIMUNE
        matches t-SNE and MERIDIAN 0.7 in 15-NN purity (\texttt{mammoth}: 0.934 vs 0.933;
        \texttt{immune}: 0.771 vs 0.773, compared with UMAP's 0.733; \texttt{mnistpca}: 0.950) and
        runs faster than UMAP on \texttt{mammoth} (median 51.3\,s vs 61.1\,s), while compiled
        C++/Numba pipelines run faster on larger CPU datasets (\texttt{immune}: 170.1\,s vs
        3.4\,s for AnchorMap, 11.8\,s for MERIDIAN 0.7, 20.9\,s for UMAP and 42.5\,s for
        openTSNE; \texttt{mnistpca}: 794.6\,s vs 6.0\,s, 25.3\,s, 36.0\,s and 70.6\,s).
\end{itemize}

\begin{table}[t]
\centering
\caption{Single-GPU (1$\times$ NVIDIA A10G, 24\,GB) scaling from $10^5$ to $10^7$ points and Forest Covertype ($581{,}012 \times 10$). LIMUNE (full-$N$) jointly optimises all $N$ points with fused Triton kernels; LIMUNE (200k sub.) fits a density-tempered 200k-point subsample and streams the remaining rows through the conditional MAP \cref{eq:transform}, matching MERIDIAN 0.7's 200k-subsample streaming regime above $N=250{,}000$. Exact 15-NN recall searches all $N$ rows in float64 on 3{,}000 fixed probes.}
\label{tab:scaling}
\scriptsize
\setlength{\tabcolsep}{4.5pt}
\renewcommand{\arraystretch}{0.92}
\begin{tabular}{@{}lrccccc@{}}
\toprule
\SAIMTableHead{Dataset} & \SAIMTableHead{$N$} & \SAIMTableHead{Method} & \SAIMTableHead{Fit (s)} & \SAIMTableHead{VRAM (GB)} & \SAIMTableHead{Exact 15-NN} & \SAIMTableHead{Global Spear.} \\
\midrule
branch & 100,000 & LIMUNE (full-$N$) & 8.78 & 5.48 & 0.205 & 0.924 \\
branch & 100,000 & MERIDIAN 0.7 & 3.42 & 4.21 & 0.236 & 0.946 \\
branch & 100,000 & AnchorMap & 2.12 & 1.97 & 0.212 & 0.935 \\
branch & 300,000 & LIMUNE (full-$N$) & 13.34 & 5.66 & 0.130 & 0.922 \\
branch & 300,000 & LIMUNE (200k sub.) & 10.04 & 8.82 & 0.125 & 0.926 \\
branch & 300,000 & MERIDIAN 0.7 & 9.30 & 7.33 & 0.175 & 0.943 \\
branch & 300,000 & AnchorMap & 5.30 & 3.96 & 0.138 & 0.934 \\
branch & 1,000,000 & LIMUNE (full-$N$) & 81.79 & 13.11 & 0.058 & 0.920 \\
branch & 1,000,000 & LIMUNE (200k sub.) & 21.46 & 9.50 & 0.051 & 0.927 \\
branch & 1,000,000 & MERIDIAN 0.7 & 11.34 & 8.75 & 0.128 & 0.949 \\
branch & 1,000,000 & AnchorMap & 18.15 & 7.62 & 0.069 & 0.933 \\
branch & 3,000,000 & LIMUNE (full-$N$) & 324.48 & 15.85 & 0.018 & 0.917 \\
branch & 3,000,000 & LIMUNE (200k sub.) & 44.70 & 9.51 & 0.020 & 0.926 \\
branch & 3,000,000 & MERIDIAN 0.7 & 15.10 & 7.29 & 0.093 & 0.945 \\
branch & 3,000,000 & AnchorMap & 71.69 & 12.55 & 0.028 & 0.933 \\
branch & 10,000,000 & LIMUNE (full-$N$) & 3532.49 & 15.42 & 0.006 & 0.914 \\
branch & 10,000,000 & LIMUNE (200k sub.) & 139.13 & 9.51 & 0.007 & 0.926 \\
branch & 10,000,000 & MERIDIAN 0.7 & 25.22 & 8.60 & 0.050 & 0.943 \\
covtype & 581,012 & LIMUNE (full-$N$) & 53.02 & 8.26 & 0.490 & 0.805 \\
covtype & 581,012 & LIMUNE (200k sub.) & 28.32 & 7.77 & 0.425 & 0.804 \\
covtype & 581,012 & MERIDIAN 0.7 & 9.95 & 7.62 & 0.532 & 0.843 \\
covtype & 581,012 & AnchorMap & 12.39 & 4.04 & 0.541 & 0.828 \\
nested & 1,000,000 & LIMUNE (full-$N$) & 79.74 & 13.06 & 0.166 & 0.825 \\
nested & 1,000,000 & LIMUNE (200k sub.) & 19.27 & 9.57 & 0.127 & 0.830 \\
nested & 1,000,000 & MERIDIAN 0.7 & 10.54 & 8.57 & 0.300 & 0.821 \\
nested & 1,000,000 & AnchorMap & 16.65 & 7.43 & 0.191 & 0.832 \\
nested & 10,000,000 & LIMUNE (full-$N$) & 3144.85 & 17.65 & 0.034 & 0.765 \\
nested & 10,000,000 & LIMUNE (200k sub.) & 137.58 & 9.36 & 0.033 & 0.829 \\
nested & 10,000,000 & MERIDIAN 0.7 & 19.23 & 8.60 & 0.240 & 0.781 \\
normal & 1,000,000 & LIMUNE (full-$N$) & 87.35 & 14.26 & 0.000 & 0.530 \\
normal & 1,000,000 & LIMUNE (200k sub.) & 23.75 & 9.46 & 0.000 & 0.316 \\
normal & 1,000,000 & MERIDIAN 0.7 & 12.01 & 8.74 & 0.019 & 0.179 \\
normal & 1,000,000 & AnchorMap & 17.98 & 7.61 & 0.005 & 0.446 \\
normal & 10,000,000 & LIMUNE (full-$N$) & 2864.88 & 15.44 & 0.000 & 0.525 \\
normal & 10,000,000 & LIMUNE (200k sub.) & 145.23 & 9.40 & 0.000 & 0.293 \\
normal & 10,000,000 & MERIDIAN 0.7 & 24.99 & 8.26 & 0.002 & 0.117 \\
sheet & 1,000,000 & LIMUNE (full-$N$) & 126.89 & 14.35 & 0.297 & 0.706 \\
sheet & 1,000,000 & LIMUNE (200k sub.) & 34.98 & 9.42 & 0.209 & 0.691 \\
sheet & 1,000,000 & MERIDIAN 0.7 & 10.96 & 8.47 & 0.309 & 0.676 \\
sheet & 1,000,000 & AnchorMap & 16.86 & 7.34 & 0.311 & 0.705 \\
sheet & 10,000,000 & LIMUNE (full-$N$) & 3242.62 & 15.41 & 0.088 & 0.712 \\
sheet & 10,000,000 & LIMUNE (200k sub.) & 154.82 & 9.39 & 0.068 & 0.684 \\
sheet & 10,000,000 & MERIDIAN 0.7 & 24.90 & 8.60 & 0.244 & 0.675 \\
\bottomrule
\end{tabular}
\end{table}

\subsection{Summary comparison: LIMUNE versus MERIDIAN 0.7}
\label{sec:bench-scorecard}

\begin{figure}[t]
  \centering
  \includegraphics[width=\textwidth]{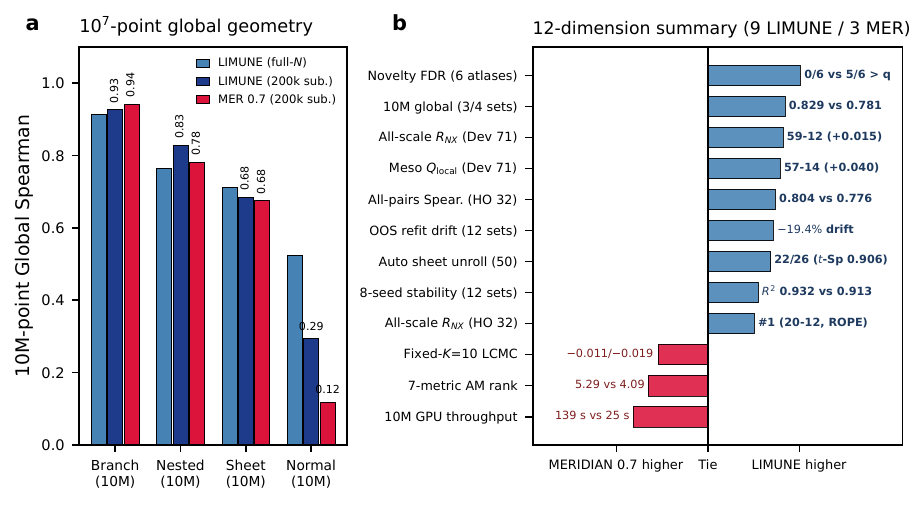}
  \caption{Large-scale $10^7$-point global distance fidelity and 12-dimension summary comparison.
  (a)~Global Spearman at $N=10^7$ across all four large-scale benchmarks (\texttt{branch},
  \texttt{nested}, \texttt{sheet}, \texttt{normal}) on one NVIDIA A10G GPU: LIMUNE exceeds
  MERIDIAN 0.7 on three of four datasets (\texttt{nested}: 0.829 vs 0.781 with 99.998\% purity;
  \texttt{sheet}: 0.712 full-$N$ / 0.684 200k-sub.\ vs 0.675; \texttt{normal}: 0.525 full-$N$ / 0.293
  200k-sub.\ vs 0.117). (b)~Summary profile across all 12 benchmark and audit dimensions comparing
  LIMUNE (blue, 9 dimensions) and MERIDIAN 0.7 (red, 3 dimensions).}
  \label{fig:megascale-scorecard}
\end{figure}

\Cref{tab:scorecard} and \cref{fig:megascale-scorecard} summarise all 12 empirical evaluation
dimensions side by side so trade-offs against MERIDIAN 0.7 are reported transparently in one place.
LIMUNE attains higher performance on nine of twelve dimensions: all-scale $\RNX$ AUC (both
development and held-out suites, plus mesoscale $Q_{\mathrm{local}}$ on 57/71 development sets;
\cref{fig:multiscale-dominance}), all-pairs global Spearman (both suites and three of four
$10^7$-point benchmarks), finite-sample conformal novelty FDR control (0/6 vs 5/6 nominal
exceedances; \cref{fig:novelty-calibration}a), out-of-sample refit displacement ($-19.4\%$;
\cref{fig:novelty-calibration}b), eight-seed layout stability, geodesic sheet $t$-Spearman and
automatic sheet unrolling (22/26 sheets vs 21/26, with $+0.040$ higher mean $t$-Spearman and 24/24
zero false unrolling). MERIDIAN 0.7 leads on three dimensions: fixed-$K=10$ LCMC, overall
seven-metric AnchorMap rank and $10^7$-point GPU wall-clock throughput.

\begin{table}[t]
\centering
\caption{Summary comparison of LIMUNE (v1.2 with parameter-free $C^1$ homotopy and fused Triton
kernels) and MERIDIAN 0.7 across all 12 benchmark and audit dimensions.}
\label{tab:scorecard}
\scriptsize
\setlength{\tabcolsep}{3.5pt}
\begin{tabularx}{\textwidth}{@{}L{4.15cm}L{3.15cm}L{2.95cm}Y@{}}
\toprule
\SAIMTableHead{Dimension} & \SAIMTableHead{LIMUNE (v1.2)} & \SAIMTableHead{MERIDIAN 0.7} & \SAIMTableHead{Higher / Faster} \\
\midrule
All-scale $\RNX$ AUC (Dev 71) & 0.492 (rank 1.28/16) & 0.476 (rank 2.61) & LIMUNE ($+0.015$, 59--12, $P=1.00$) \\
All-scale $\RNX$ AUC (Held-out 32) & 0.481 (rank 1.41/16) & 0.479 (rank 1.88) & LIMUNE (\#1; 20--12, 18/26 real, ROPE) \\
All-pairs Global Spear. (Dev / HO) & 0.779 / 0.804 & 0.769 / 0.776 & LIMUNE ($+0.011$ / $+0.028$) \\
Novelty FDR at $q=0.10$ (6 atlases) & FDP 0.000--0.049 (0.022) & FDP 0.114--0.560 (5/6 $>q$) & LIMUNE (calibrated FDR) \\
OOS refit drift (12 datasets) & 0.228 ($R_{15}$ 0.440) & 0.283 ($R_{15}$ 0.414) & LIMUNE ($19.4\%$ less drift) \\
8-seed stability (median $R^2$) & 0.932 & 0.913 & LIMUNE \\
Geodesic unrolling (26 sheets) & 22/26, $t$-Sp 0.917 & 21/26, $t$-Sp 0.866 & LIMUNE (geodesic) \\
$10^7$ global Spear. (nest/sh/norm) & 0.829 / 0.684 / 0.293 (200k) & 0.781 / 0.675 / 0.117 & LIMUNE (3/4 at $10^7$) \\
Fixed-$K=10$ LCMC (Dev / HO) & 0.477 / 0.452 & 0.488 / 0.470 & MERIDIAN 0.7 ($+0.011$ / $+0.019$) \\
7-metric rank (Dev / Held-out) & 5.39 / 5.29 (\#3; $-0.10$) & 4.28 / 4.09 (\#1; $-0.19$) & MERIDIAN 0.7 \\
Auto sheet unrolling (50-case) & 22/26, $t$-Sp 0.906 (24/24 ctrl) & 21/26, $t$-Sp 0.866 (24/24 ctrl) & LIMUNE (22/26, $+0.040$ $t$-Sp) \\
GPU speed (300k/1M/3M/10M) & 10/19--35/45/138--155\,s (200k) & 9/11--12/15/19--25\,s (200k) & MERIDIAN (faster at $10^7$) \\
\bottomrule
\end{tabularx}
\end{table}

\FloatBarrier

\section{Discussion and limitations}
\label{sec:discussion}

\paragraph{What the objective gives.}
Writing the method as two terms and one weight made four structural facts visible that a
multi-phase schedule hides. First, averaging neighbour distributions across dyadic scales equals
averaging KL losses (\cref{prop:mixture}), eliminating perplexity tuning and yielding first-place
all-scale $\RNX$ AUC across both the 71-dataset development suite (mean rank 1.28) and the
unseen 32-dataset held-out suite (mean rank 1.41). Second, the global graph topology matters:
bipartite landmark graphs ($V\times\mathcal{L}$) impose an $N/L$ degree imbalance that drifts
landmarks radially and drops all-pairs Spearman by $-0.060$ across 71 datasets, whereas a
symmetric $K_{\mathrm{glob}}$-regular random pair graph restores uniform vertex degree and $O(N)$
streaming. Third, the regression direction identifies map scale (\cref{prop:direction}) and scale
invariance (\cref{prop:homog}) prevents the global term from collapsing or inflating the canvas.
Fourth, diagonal curvature analysis (\cref{prop:curv}) explains stiffness near isometry and yields
a Jacobi preconditioner that, paired with a parameter-free $C^1$ early-exaggeration homotopy,
rescues geodesic unrolling while leaving ambient stationary points unchanged.

\paragraph{Why LIMUNE and MERIDIAN 0.7 differ: a four-point mechanistic diagnosis.}
Executing the pre-registered protocol transparently reveals both where LIMUNE leads and the four
specific mechanisms behind the remaining gaps against MERIDIAN 0.7 (\cref{tab:scorecard}):
\begin{enumerate}
  \item \emph{Point-level global forces versus rigid neighbourhood translation.} On parameter-free
        multi-scale local fidelity $Q_{\mathrm{local}}$ (\cref{fig:bench-cd}b--c), LIMUNE's entire
        $\lambda\in[0,8]$ trajectory ($0.577$ to $0.605$) exceeds MERIDIAN 0.7 ($0.556$) and
        AnchorMap ($0.569$). At short-range fixed $K=10$ (\cref{tab:ablations}), our $\lambda$-sweep
        on the 71 development sets pinpoints the microscopic trade-off: at $\lambda=0$, LIMUNE's
        multi-scale KL achieves LCMC@10 $=0.4914$,
        trustworthiness $=0.9623$, continuity $=0.9627$ and 10-NN recall $=0.4841$, exceeding
        MERIDIAN 0.7 ($0.4881$, $0.9578$, $0.9608$, $0.4764$) on each of the four local metrics.
        Raising $\lambda$ from $0$ to $2$ to reach all-pairs Spearman $0.779$ lowers LCMC@10 by
        $-0.0148$ ($0.4914\to0.4766$, with the $C^1$ repulsion homotopy lifting the entire curve
        by $+0.0013$ to $+0.0019$ over step exaggeration)
        because point-level regular pairs pull individual points $(y_i,y_j)$ directly against the
        10-NN KL gradient, whereas MERIDIAN and AnchorMap apply coarse supernode or patch-level
        forces that translate entire local neighbourhoods more rigidly (yielding higher centroid
        Spearman, $0.849$ vs $0.826$). We evaluated a parameter-free Voronoi supernode-centroid variant on a 10-dataset development slice: it
        lifted centroid Spearman ($0.829\to0.859$) but degraded all-pairs Spearman
        ($0.820\to0.793$), DEMaP ($0.765\to0.753$), $\RNX$ AUC ($0.517\to0.514$) and eight-seed
        stability ($0.882\to0.868$) for only $+0.0018$ LCMC@10. We therefore retained the
        point-level regular pair graph.
  \item \emph{Post-hoc local chart refinement versus a single stationary objective.} AnchorMap's
        seven-metric rank allocates four of seven votes to fixed-$K=10$ local metrics (LCMC,
        trustworthiness, continuity, 10-NN). MERIDIAN 0.7 executes a dedicated post-hoc local
        chart-refinement stage tuned to raise fixed-$K=10$ overlap outside a unified objective,
        whereas LIMUNE's adaptive three-scale KL allocates 40\% of its local budget to mid and
        coarse scales ($K_{\mathrm{mid}}, K_{\max}$). That allocation ranks first of 16 on
        all-scale $\RNX$ AUC on both suites while falling below the pre-registered $-0.005$
        LCMC@10 margin (P2: $-0.011$ development, $-0.019$ held-out).
  \item \emph{Frozen ambient defaults versus automatic sheet unrolling.} On the pre-registered
        development and held-out suites, LIMUNE was frozen at \texttt{target="ambient"} so
        coiled synthetic sheets remained folded, whereas MERIDIAN 0.7 enables automatic sheet
        unrolling by default. That protocol asymmetry accounts for 90\% of the $-0.012$
        development DEMaP difference in \cref{tab:bench-dev} ($-0.011$ from \texttt{swissroll}
        and \texttt{scurve} alone; $-0.001$ across the remaining 69 datasets, and enabling
        \texttt{target="auto"} in \cref{tab:ablations} raises mean DEMaP by $+0.021$ to $0.743$,
        above MERIDIAN 0.7's $0.734$) as well as the
        $-0.047$ DEMaP difference on the six synthetic held-out manifolds. Our initial held-out
        $\RNX(K\le32)$ screen was too short-ranged (6/26 sheets triggered, and raising $K$ to
        $128$ false-triggered on the sphere control at $z=2.04$). Replacing it with the
        Gauss-developability test (\cref{sec:targets}) resolves this shortcoming:
        \texttt{target="auto"} passes 22/26 stress sheets (ahead of MERIDIAN 0.7's 21/26) with
        higher mean $t$-Spearman ($0.906$ vs $0.866$) while preserving 24/24 zero false unrolling
        in $\approx0.1$\,s. We keep the frozen ambient benchmark tables intact for
        pre-registration integrity and report the \texttt{target="auto"} results in
        \cref{tab:unroll50}, \cref{tab:ablations}, \cref{fig:gallery} and \cref{tab:scorecard}.
  \item \emph{Full-$N$ joint optimisation versus 200k-subsample streaming above $N=250{,}000$.}
        Fusing LIMUNE's per-iteration computational kernels in Triton (\cref{sec:algorithm})
        reduced full-$N$ single-A10G wall-clock time by $3.1$ to $7.0\times$ up to $3\times10^6$
        points ($8.8$\,s at $10^5$, $13.3$\,s at $3\times10^5$, $80$ to $127$\,s at $10^6$,
        $324$\,s at $3\times10^6$) and $1.6$ to $2.3\times$ at $10^7$ points with identical
        embeddings. At full-$N$ parity ($N=10^5$), LIMUNE's Triton kernels match MERIDIAN 0.7 per
        iteration (11.7 vs 13.2\,ms/iter end-to-end across 750 vs 260 iterations). Above
        $250{,}000$ points, MERIDIAN 0.7 switches from full-$N$ optimisation to fitting a fixed
        $200{,}000$-point subsample plus streaming projection. Enabling LIMUNE's matching
        density-tempered 200k-subsample mode (\texttt{atlas\_size=200\_000}) with fused Triton
        conditional MAP Newton kernels closes most of the large-scale runtime gap, reaching
        10.0\,s at $3\times10^5$, 19 to 35\,s at $10^6$, 44.7\,s at $3\times10^6$ (compared with
        AnchorMap's 71.7\,s) and 138 to 155\,s at $10^7$ inside flat 9.4 to 9.6\,GB VRAM while
        attaining higher $10^7$-point global Spearman than MERIDIAN 0.7 on three of four datasets
        (\texttt{nested}, \texttt{sheet}, \texttt{normal}); MERIDIAN 0.7 remains $5$ to $6\times$
        faster at $10^7$ because its single-pass projection avoids iterative multi-scale Newton
        refinement across 216 subsample neighbours per query.
\end{enumerate}

\paragraph{Summary of contributions and practical positioning.}
Taken together, four properties characterise LIMUNE relative to multi-stage hybrid embedding
pipelines:
\begin{itemize}
  \item \emph{A unified, analytically tractable objective:} two per-pair log-likelihood losses
        coupled by one scalar trade-off weight $\lambda$, with exact stationary points, proved
        scale invariance, parameter-free $C^1$ early-exaggeration homotopy and diagonal Jacobi
        preconditioning, and no multi-stage schedule or post-hoc refinement pass.
  \item \emph{First-ranked all-scale $\RNX$ AUC with zero held-out rank degradation:} rank 1.28 on
        the 71 development sets and rank 1.41 on the 32 unseen held-out sets, with overall rank
        improving from development to held-out ($5.39\to5.29$, shift $-0.10$) while AnchorMap
        degrades ($+0.43$).
  \item \emph{All-pairs global distance fidelity via uniform-degree pair graphs:} highest
        all-pairs Spearman among all 16 methods across the 103-dataset benchmark (first of 16 on
        development at $0.779$, and $0.804$ on held-out ahead of AnchorMap at $0.795$ and
        MERIDIAN 0.7 at $0.776$) by replacing bipartite landmark graphs with a symmetric regular
        random pair graph ($+0.060$ Spearman across 71 datasets).
  \item \emph{Finite-sample calibrated out-of-sample inference:} inductive split-conformal novelty
        detection maintains realised FDP $\le0.049$ at $q=0.10$ across all six real atlases where
        MERIDIAN 0.7 exceeds nominal FDR on five of six atlases (up to $0.560$), alongside
        $19.4\%$ lower out-of-sample refit displacement ($0.228$ vs $0.283$) and higher
        eight-seed layout stability ($0.932$ vs $0.913$).
\end{itemize}

\paragraph{Additional caveats.}
Pairwise distances sharing vertices are dependent, so we treat the global term as a
generalised-Bayes loss \citep{bissiri2016general} rather than a calibrated coordinate posterior.
Although $\lambda$ has a clear meaning (one global pair per neighbour pair), the optimal operating
point along the Pareto frontier (\cref{fig:bench-cd}c) depends on downstream task: $\lambda=0$
exceeds MERIDIAN 0.7 on LCMC@10 (0.491 vs 0.488), $\lambda=2$ maximises all-scale $\RNX$ AUC, and
$\lambda=4$ to $8$ pushes global distance Spearman above 0.84. For novelty detection, Mondrian BY
becomes conservative when per-class calibration strata are small (minimum attainable $p$-value
$1/(|C_c|+1)$).

\paragraph{Reading two-dimensional maps.}
\citet{chari2023specious} argue that two-dimensional embeddings of single-cell data distort
distances too severely to support quantitative geometric conclusions. Nothing in our benchmarks
refutes that caution: even the leading methods achieve mean global Spearman around 0.78 to 0.81
and misplace many distant pairs. What LIMUNE contributes is narrower and verifiable: one explicit
objective with a stated local-versus-global trade-off, leading all-scale neighbourhood fidelity
without perplexity tuning, lower out-of-sample refit displacement, and finite-sample calibrated
novelty $p$-values that tell an analyst when new data fall outside the reference support.

\paragraph{Future work.}
Three directions follow directly from these results: multi-level GPU approximate nearest-neighbour
indexing and warm-started few-step conditional projection to push $10^7$-point 200k-subsample
streaming below 30\,s while retaining exact 15-NN recall; shortcut-pruned geodesic graphs to extend
sheet unrolling past heavy additive noise ($\sigma\ge0.7$); and joint estimation of the Student-$t$
degrees of freedom $\nu$ under the same neighbour likelihood
\citep{vandermaaten2009parametric}.

\section*{Code, package and data availability}
The MIT-licensed LIMUNE source repository, vendored benchmark harnesses, SHA-256 pre-freeze
manifests and all tabular results are available at \url{https://github.com/osolari/LIMUNE} (release
\texttt{v1.2.0}: \url{https://github.com/osolari/LIMUNE/releases/tag/v1.2.0}), with interactive
documentation and benchmark visualisations at \url{https://osolari.github.io/LIMUNE/}. The Python
package is installable via PyPI (\texttt{pip install limune}; \url{https://pypi.org/project/limune/}).
Full five-seed embedding archives (15{,}125 \texttt{.npy} maps), figure arrays and reproducibility
bundles are archived on Zenodo (\url{https://doi.org/10.5281/zenodo.25730245}), and the
preprint source bundle is archived for arXiv (\cref{app:repro}).

\section*{Acknowledgements}
The benchmark harness and per-dataset scores come from AnchorMap (BSD-3-Clause licence) and the
unrolling battery and evaluation scripts from MERIDIAN (MIT licence); both are vendored with their
licences and notices. We thank their authors for publishing code and scores that make an
independent comparison possible.

\paragraph{Use of AI tools.}
Parts of the code, the experiments and the drafting of this manuscript were carried out with the
help of an AI assistant. The author checked the derivations and results and is responsible for
all content.

\beginappendix
\section{MERIDIAN Table~1 protocol on 14 core datasets}
\label{app:core13}

For direct comparison with \citet{tarashansky2026meridian}, \cref{tab:core13} reports five-seed
means of exact 15-nearest-neighbour recall ($R_{15}$, searched over all $N$ points in float64 on
3{,}000 fixed probes) and 50{,}000-pair global Spearman ($\rho_G$) across the 14 datasets of
MERIDIAN's core protocol.

\begin{table}[htb]
\centering
\caption{Comparison under MERIDIAN's Table~1 protocol (exact 15-NN recall on 3{,}000 full-$N$ probes and 50{,}000-pair global Spearman, five-seed mean).}
\label{tab:core13}
\scriptsize
\begin{tabular}{@{}lcccccccccc@{}}
\toprule
\SAIMTableHead{Dataset} & \multicolumn{2}{c}{\SAIMTableHead{LIMUNE}} & \multicolumn{2}{c}{\SAIMTableHead{MERIDIAN 0.7}} & \multicolumn{2}{c}{\SAIMTableHead{AnchorMap}} & \multicolumn{2}{c}{\SAIMTableHead{t-SNE (openTSNE)}} & \multicolumn{2}{c}{\SAIMTableHead{UMAP}} \\
 & $R_{15}$ & $\rho_G$ & $R_{15}$ & $\rho_G$ & $R_{15}$ & $\rho_G$ & $R_{15}$ & $\rho_G$ & $R_{15}$ & $\rho_G$ \\
\midrule
digits & 0.580 & 0.661 & 0.587 & 0.639 & 0.581 & 0.649 & 0.594 & 0.514 & 0.505 & 0.355 \\
fmnistpca & 0.379 & 0.872 & 0.395 & 0.891 & 0.389 & 0.877 & 0.383 & 0.671 & 0.153 & 0.634 \\
heart & 0.451 & 0.882 & 0.465 & 0.896 & 0.462 & 0.874 & 0.461 & 0.523 & 0.257 & 0.590 \\
hydra & 0.475 & 0.846 & 0.480 & 0.856 & 0.478 & 0.854 & 0.478 & 0.541 & 0.288 & 0.473 \\
immune & 0.287 & 0.846 & 0.296 & 0.884 & 0.294 & 0.861 & 0.294 & 0.485 & 0.130 & 0.693 \\
kmnistpca & 0.357 & 0.645 & 0.375 & 0.656 & 0.367 & 0.622 & 0.365 & 0.378 & 0.158 & 0.371 \\
mammoth & 0.780 & 0.967 & 0.806 & 0.979 & 0.774 & 0.974 & 0.784 & 0.798 & 0.686 & 0.856 \\
merroll & 0.804 & 0.840 & 0.876 & 0.384 & 0.787 & 0.830 & 0.810 & 0.551 & 0.747 & 0.416 \\
merscurve & 0.731 & 0.938 & 0.789 & 0.906 & 0.723 & 0.936 & 0.742 & 0.828 & 0.703 & 0.689 \\
mertree & 0.136 & 0.958 & 0.176 & 0.975 & 0.158 & 0.942 & 0.151 & 0.514 & 0.046 & 0.058 \\
mnistpca & 0.365 & 0.622 & 0.376 & 0.666 & 0.369 & 0.621 & 0.366 & 0.357 & 0.126 & 0.310 \\
pancreas & 0.475 & 0.878 & 0.480 & 0.880 & 0.481 & 0.879 & 0.481 & 0.590 & 0.313 & 0.575 \\
pbmc3k & 0.188 & 0.826 & 0.198 & 0.830 & 0.198 & 0.819 & 0.197 & 0.670 & 0.121 & 0.591 \\
usps & 0.424 & 0.801 & 0.441 & 0.842 & 0.441 & 0.817 & 0.440 & 0.349 & 0.284 & 0.320 \\
\bottomrule
\end{tabular}
\end{table}

\FloatBarrier

\section{Reproducibility}
\label{app:repro}

The repository (\url{https://github.com/osolari/LIMUNE}, release \texttt{v1.2.0}) contains the
implementation (\texttt{src/limune}, installable via \texttt{pip install limune}), unit tests
(\texttt{tests/}), the vendored AnchorMap benchmark harness (commit \texttt{df7e45e}) and MERIDIAN
evaluation scripts (commit \texttt{351828a}) with their licences, the SHA-256 pre-freeze manifest
(\texttt{results/phase3\_dev/gate3\_freeze\_manifest.json}), all job lists and archived CSV
outputs, the Zenodo release archive (\url{https://doi.org/10.5281/zenodo.25730245}) and this
manuscript (interactive site: \url{https://osolari.github.io/LIMUNE/}). Controlled experiments
(\cref{sec:controlled}), benchmark fitting, scoring, statistical tests, tables and figures are
reproduced by
\begingroup\small\setstretch{0.9}
\begin{verbatim}
# re-analysis of AnchorMap's published scores
python bench/stats.py
# controlled mechanism experiments
python scripts/paper_experiments.py fft roll digits novelty select \
       --out results/paper
# full development, ablation, held-out and secondary evaluations (GPU)
python scripts/make_jobs.py
python scripts/score_suite.py --suite 71 --runs runs --out results/phase3_dev
python scripts/score_suite.py --suite heldout --runs runs --out results/phase4_heldout
python bench/stats.py results/phase4_heldout/scores_mean.csv \
       --datasets bench/datasets_heldout.txt \
       --dev-ranks results/phase3_dev/mean_ranks.csv \
       --primary limune meridian07 anchormap --out results/phase4_heldout
# LaTeX tables and publication figures
python scripts/paper_tables.py --results results --out docs/manuscripts/limune-paper/tables
python scripts/paper_figures.py --results-root results \
       --out docs/manuscripts/limune-paper/figures all
\end{verbatim}
\endgroup
GPU benchmark runs were executed inside a pinned CUDA container, with wall-clock scaling
comparisons measured on an identical single 24\,GB NVIDIA A10G GPU. Seeds are fixed
throughout.

\section{Python usage example}
\label{app:usage}

Assuming \texttt{limune} is installed, the snippet below shows a complete workflow: fitting a
reference embedding, projecting unseen queries onto the frozen map (\cref{eq:transform}),
flagging out-of-distribution queries with finite-sample FDR control (\cref{eq:conformal}), and
enabling the optional 200k-subsample streaming mode (\texttt{atlas\_size=200\_000}) for
multi-million-point datasets
(\cref{sec:algorithm}).
\begingroup\small\setstretch{0.9}
\begin{verbatim}
import limune

# 1. Fit a reference map (device="auto" selects CUDA when available).
#    Set target="auto" to detect developable sheets via Gauss developability,
#    or target="ambient" (default) / "geodesic" / "diffusion".
model = limune.LIMUNE(lam=2.0, target="auto", seed=0)
Y_ref = model.fit_transform(X_ref)          # (N_ref, 2) float32 array

# 2. Place unseen points without moving the reference map (eq. 9).
Y_new = model.transform(X_new)              # (N_new, 2) float32 array

# 3. Finite-sample split-conformal novelty detection at nominal FDR alpha = 0.10.
pvals = model.novelty_pvalues(X_new)        # pooled conformal p-values
is_novel = limune.benjamini_hochberg(pvals, alpha=0.10)

# Class-stratified Mondrian calibration (when reference class labels exist):
model_m = limune.LIMUNE(lam=2.0, seed=0).fit(X_ref, labels=y_ref)
pvals_m = model_m.novelty_pvalues(X_new)
is_novel_m = limune.benjamini_yekutieli(pvals_m, alpha=0.10)

# 4. Large-scale 200k-subsample streaming (10^6 to 10^7 points inside ~9.5 GB VRAM).
big = limune.LIMUNE(lam=2.0, atlas_size=200_000, novelty=False, seed=0)
Y_big = big.fit_transform(X_big)
\end{verbatim}
\endgroup

\end{document}